%% file: main.tex
\documentclass{article}
\newcommand{\finding}[2]{\par\smallskip\noindent\textbf{Finding #1.}\ \emph{#2}\par\smallskip}

\usepackage[T1]{fontenc}
\usepackage{iclr2027_conference,times}

\makeatletter
\@ifundefined{ificlrarxiv}{%
  \newif\ificlrarxiv
  \iclrarxivfalse
  \providecommand{\iclrarxivcopy}{\iclrarxivtrue}
}{}
\makeatother

\usepackage{iclr2027_arxiv}

\renewcommand{\iclrruler}[1]{}

\input{math_commands.tex}

\usepackage{hyperref}
\usepackage{url}
\usepackage{booktabs}
\usepackage{array}
\usepackage{float}
\usepackage[tableposition=top]{caption}
\usepackage{graphicx}
\usepackage{wrapfig}
\usepackage{amsmath}
\usepackage{xcolor}
\usepackage{multirow}
\usepackage{enumitem}
\usepackage{longtable}
\usepackage[section]{placeins}

\input{numbers.tex}

\input{numbers_extra.tex}

\input{numbers_extra2.tex}


\newcommand{\bench}{\textsc{PreMortem}}

\hypersetup{
  colorlinks=true,
  linkcolor=blue,
  citecolor=blue,
  urlcolor=blue,
  pdftitle={PreMortem: Predicting the Payoff of Agentic Code Changes},
  pdfauthor={Shrey Pandit, Yang Li, Yiran Zhao, Jiayu Wang, Shafiq Joty}
}

\title{\bench{}: Predicting the Payoff of Agentic Code Changes}

\author{%
    Shrey Pandit$^{\dagger}$\thanks{Corresponding authors:
    \href{mailto:shrey.pandit@salesforce.com}{
    \{shrey.pandit,sjoty\}@salesforce.com}}
    Salesforce AI Research \\[2pt]
}

\seticlrarxivauthors{%
  Shrey Pandit$^{*}$\quad Yang Li\quad Yiran Zhao \quad Jiayu Wang\quad Shafiq Joty$^{*}$%
}

\seticlrarxivaffiliation{Salesforce AI Research}

\seticlrarxivauthornote{%
  $^{*}$Corresponding authors:
  \href{mailto:shrey.pandit@salesforce.com}{
  \{shrey.pandit,sjoty\}@salesforce.com}%
}

\iclrarxivcopy

\begin{document}

\maketitle

\pagestyle{fancy}
\fancyhead{}
\fancyhead[L]{Preprint \textbar{} Salesforce AI Research}
\renewcommand{\headrulewidth}{0.4pt}

\begin{abstract}
Autonomous coding and research agents improve programs through iterative experimentation, yet most proposed changes fail to improve the target metric. We investigate whether LLM judges can predict the outcomes of these changes before costly execution. We introduce \bench{}, comprising \numNItems{} changes proposed, planned, implemented, and evaluated by state-of-the-art agents across \numNTasks{} tasks in performance engineering, machine-learning, and GPU kernel optimization.

We evaluate twelve LLM judges under pointwise, pairwise, and listwise protocols, with access to improvement ideas, implementation plans, or code diffs. Given plans, eleven judges perform above chance in pointwise prediction (within-task AUROC: \numGTThreeMin{}--\numGTThreeMax{}). The two strongest outperform the agent's in-loop reviewer (\numGTThreeSelf{}), which sees only ideas, but neither surpasses it when given the same information. Pairwise prediction proves harder: distinguishing gains from regressions yields accuracies of \numIPStrongPlanMin{}--\numIPStrongPlanMax{} with plans and up to \numIPMaxDiff{} with diffs. Including near-ties further reduces accuracy to \numRRAccBeamPlan{}--\numRRAccSolPlan{} with plans and at most \numRRAccOpusDiff{} with diffs. We also uncover a systematic bias toward later changes: all twelve judges favor changes building on earlier accepted improvements, even when the earlier changes are better. Providing measured task history mitigates this bias for the three judges tested. Increased reasoning effort, web search, and unweighted judge ensembles yield no statistically significant improvements.

Finally, using recorded execution times, we find that ranking five candidate plans or diffs fails to reduce time per successful improvement, while pointwise filtering helps only when replacement ideas are sufficiently cheap to generate. Together, these findings reveal both the promise and limitations of LLM judges for improving the efficiency of autonomous experimentation.
\end{abstract}

\section{Introduction}
\label{sec:intro}

LLM agents that optimize software and research code typically proceed by trial and error: they propose a change for improvement, implement it, measure its effect, and retain it if the target metric improves \citep{romeraparedes2024funsearch, novikov2025alphaevolve, lu2024aiscientist, jiang2025aide, chan2024mlebench, wijk2024rebench}. Unfortunately, only a few proposals pass this test -- for example, in our runs, only \numGainRateGT{} of the measured changes improve their task's primary metric by more than 1\%, while each attempt typically consumes tens of minutes of agent time for planning, implementation, and measurement (Appendix~\ref{app:costs}). A predictor that could estimate, before execution, which changes will improve the metric would allow an agent to direct its budget to the most promising candidates.

\begin{figure}[t]
\centering

\IfFileExists{figures/fig_task.pdf}{\includegraphics[width=\linewidth]{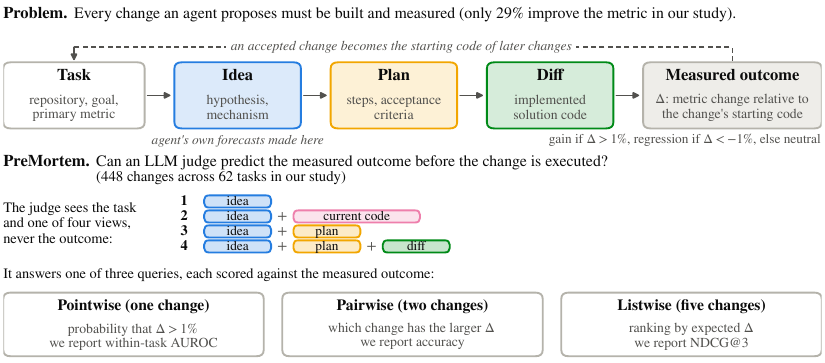}}{\includegraphics[width=\linewidth]{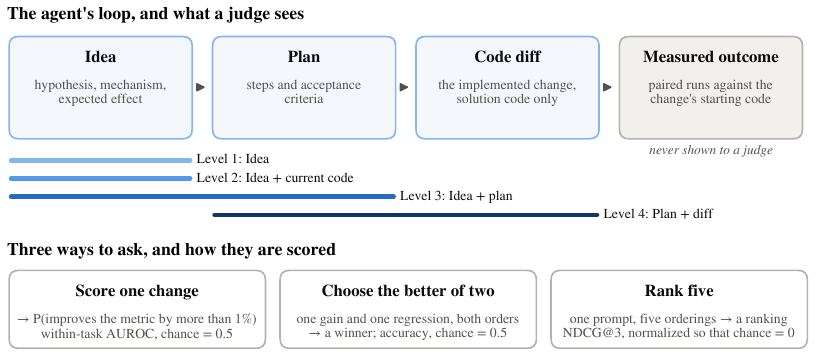}}
\caption{\textbf{Predicting the outcome of a code change before executing it.} Top: an agent's trial-and-error loop, in which each change is measured against its own starting code. Bottom: in \bench{}, a judge is shown the task and one of four views of a change, never its outcome, and answers one of three queries that are scored against the measurement.}
\label{fig:setup}
\end{figure}

Whether current LLMs can reliably predict such outcomes remains an open question. Prior work has found that off-the-shelf models perform close to chance when predicting which of two research ideas will yield better results \citep{wen2025predicting}, and that preferences between unexecuted machine-learning solutions can be predicted only to a limited extent \citep{zheng2026predict}. At the same time, preference models built from frozen LLMs have been shown to improve an agent's search when incorporated into its workflow \citep{foster2026rpm}. Our work builds on these findings in several ways. Rather than comparing separate ideas or solutions, we predict the measured gain of individual code changes relative to the existing implementation, across machine-learning research, performance engineering, and GPU kernels. We also examine how predictability changes as more information becomes available, from the initial idea to the implemented code diff, to understand at what point in the workflow outcomes can be predicted reliably. In addition, we compare the judgments of external models with the predictions made by the proposing agent during its own run. Finally, we distinguish between changes that build on previous modifications and those that are independent, and find that this distinction plays an important role in how accurately outcomes can be predicted.

To this end, we introduce \bench{}, a benchmark comprising \numNItems{} code changes proposed, planned, implemented, and evaluated by a state-of-the-art agent (Figure~\ref{fig:setup}). We ask a judge to predict the outcome of each change using information available before the agent measures its performance. We consider four levels of information: the initial idea alone, the idea together with the current code, the idea and the agent's plan, and the idea and plan together with the implemented code diff. We also consider three prediction protocols: \emph{pointwise}, where the judge estimates the probability that a change improves the target metric; \emph{pairwise}, where it chooses the better of two changes; and \emph{listwise}, where it ranks five candidate changes. We evaluate twelve judges, including six proprietary and six open-weight models, and organize our analysis around five research questions:

\begin{enumerate}[leftmargin=2.6em,itemsep=1pt,topsep=2pt,label=\textbf{RQ\arabic*}]
\item How accurately can an LLM judge predict whether a code change will improve performance, and how does it compare with the agent's own in-loop forecasts?
\item How well can a judge identify the best changes among multiple candidates?
\item How does prediction accuracy vary with the information available to the judge?
\item Can prediction accuracy be improved through task history, lessons learned from other repositories, the agent's forecasts, additional reasoning, web search, ensembling, or code execution?
\item When does judging proposed changes before execution reduce the cost per successful change?
\end{enumerate}

We summarize the main findings below, with detailed results and supporting evidence in Section~\ref{sec:results}.

\begin{itemize}[leftmargin=1.2em,itemsep=2pt,topsep=2pt]

\item \textbf{Pointwise predictions from plans exceed chance but remain modest (RQ1).}
Eleven of twelve judges perform above chance, with the best reaching a within-task AUROC of \numGTThreeMax{}. Two outperform the agent's own forecast (\numGTThreeSelf{}), which uses only the initial idea, but none outperform the agent when given the same information (Figure~\ref{fig:teaser}a).

\item \textbf{Pairwise selection is challenging, but code diffs help (RQ2, RQ3).}
On unrelated gain--regression pairs (Figure~\ref{fig:units}), the strongest judges achieve \numIPStrongPlanMin{}--\numIPStrongPlanMax{} accuracy using plans, with \numIPAbovePlan{} judges above chance. Diffs raise the best accuracy to \numIPMaxDiff{}, with \numIPAboveDiff{} judges above chance. Controlling for planning order leaves plan-level results within their original intervals. Including all pairs with different outcomes, including near-ties, lowers the best accuracy to \numRRAccSolPlan{} with plans and \numRRAccOpusDiff{} with diffs. A diff-swap control confirms sensitivity to code content.

\item \textbf{Judges systematically favor later changes (RQ2, RQ4).}
When a later change builds on an earlier accepted improvement, the earlier change is better by construction, yet all twelve judges favor the later one more often than not (Figure~\ref{fig:teaser}b). Adding measured task history improves Claude Opus 5.5's accuracy from \numFUOpusPlan{} to \numFUOpusHist{}, but similar gains on pairs with empty histories suggest that the improvement is not solely due to the added information.

\item \textbf{Additional feedback can help, but more reasoning and search do not (RQ4).}
The agent's written forecast improves GPT-6 Astra's pointwise AUROC from \numGTThreeAstra{} to \numFcPTAstra{}. However, increased reasoning effort and web search yield no significant gains. Judge ensembles sometimes improve pointwise prediction but not selection. Judges also struggle to detect correctness failures: across three repositories, building and testing changes flags \numBasePlainFlagBroken{} broken changes, versus \numBaseToolFlagBroken{} detected by a tool-enabled judge.

\item \textbf{Judging improves efficiency only when replacement ideas are cheap (RQ5).}
Based on recorded execution times, ranking five plans or diffs takes at least as much agent time per successful improvement as random selection, since all candidates must first be generated. Pointwise filtering can help when replacement ideas are cheap, but at estimated generation costs of \numGateIdeaMinLeafExam{}--\numGateIdeaMinLeafPublic{} minutes, no gating strategy yields a statistically significant reduction.

\end{itemize}

\paragraph{Summary of Contributions.} (i) \bench{}, a benchmark of \numNItems{} agent-proposed code changes across \numNTasks{} tasks with verified measured outcomes, the agent's own pre-measurement forecasts, and controls against leakage of outcomes into the judge's input. (ii) An evaluation protocol with within-task and chance-normalized metrics, order-balanced prompts, and task-clustered confidence intervals. (iii) An evaluation of twelve LLM judges across three query formats and four information conditions, with controls for planning order and for dependencies between changes.

\section{Problem formulation and the \bench{} benchmark}
\label{sec:benchmark}

\subsection{Problem formulation}
\label{sec:formulation}

\begin{figure}[t]
\centering
\includegraphics[width=\linewidth]{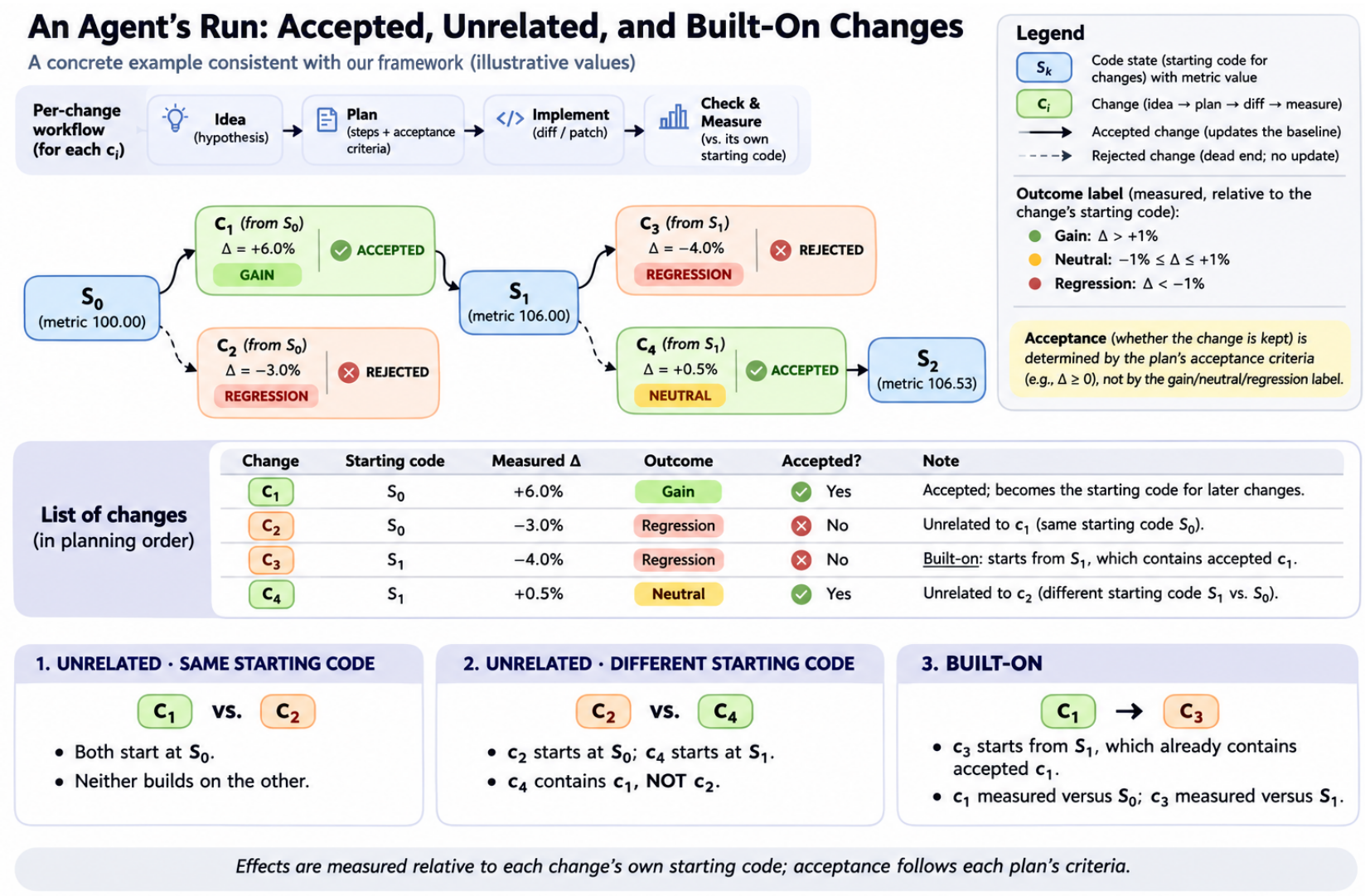}
\caption{\textbf{Unrelated and built-on changes in one agent run (illustrative values).} Each change is measured against its own starting code, and an accepted change becomes the starting code of later changes. Top: a run with two accepted and two rejected changes. Bottom: the three relations between two of its changes, with the number of gain--regression pairs of each kind in \bench{}.}
\label{fig:units}
\end{figure}

A task $\tau$ consists of a code repository, an improvement goal, and a primary metric $m_\tau$ with a known improvement direction. Each change $c$ comprises an idea, a plan, and an implemented diff applied to a starting code state $s_c$ (Figure \ref{fig:units}). We measure its effect relative to this state:
\begin{equation}
d(c) = \sigma_\tau \bigl(m_\tau(s_c \oplus c) - m_\tau(s_c)\bigr),
\qquad
\Delta(c) = \frac{d(c)}{|m_\tau(s_c)|},
\label{eq:effect}
\end{equation}
where $s_c \oplus c$ denotes the modified code and $\sigma_\tau \in \{+1,-1\}$ ensures that positive values indicate improvement. The relative effect $\Delta(c)$ is defined when $m_\tau(s_c)\neq 0$.

With threshold $\delta=1\%$, we label changes as \emph{gains} if $\Delta(c)>\delta$, \emph{regressions} if $\Delta(c)<-\delta$, and \emph{neutral} otherwise. For \numNAbsOnly{} changes with undefined relative effects, typically due to a zero baseline, we apply the same rule to $d(c)$ using an absolute threshold of 0.01. Changes failing correctness checks are labeled \emph{broken} and have no measured effect. For measured changes, the binary label $y(c)\in\{0,1\}$ indicates whether a change is a gain. We analyze broken changes separately in Section~\ref{sec:check} and treat them as non-gains in an end-to-end variant (Appendix~\ref{app:calibration}).

Given task $\tau$ and a change representation $x_\ell(c)$ at information level $\ell$, a judge $f$ makes predictions in three settings: \emph{pointwise}, estimating the gain probability $\hat p(c)=\Pr(y(c)=1)$; \emph{pairwise}, estimating which of two same-task changes has the larger effect; and \emph{listwise}, ranking five same-task changes by expected effect. Changes may have different starting codes because accepted improvements become the baselines for subsequent changes. We account for these differences as described in Section~\ref{sec:units}.

\subsection{Data Collection}

We collect code changes generated between August and October 2026 by a proprietary autonomous research and engineering agent. For each task, the agent receives a repository, goal, and primary metric, and follows the iterative workflow in Figure~\ref{fig:setup}. First, a proposer generates an idea and estimates its probability of success, while a reviewer scores its expected impact (0--10). We use both as complementary baselines (Section~\ref{sec:judges}), capturing the predicted likelihood and impact of an improvement before planning or implementation. A planner then specifies an implementation plan and acceptance criteria, and an implementer produces a code patch (\emph{diff}). The patch undergoes correctness checks and paired performance measurements against its starting code. If it meets the plan's acceptance criteria, it is accepted as the starting code for subsequent changes (Figure \ref{fig:units}).

As shown in Table~\ref{tab:data}, tasks span three domains: (i) performance engineering across nine open-source projects, including \href{https://pandas.pydata.org/}{pandas}, \href{https://arrow.apache.org/}{Apache Arrow}, \href{https://github.com/unum-cloud/usearch}{USearch}, and FAISS \citep{douze2024faiss}; (ii) ML research from AutoResearchExam \citep{bespoke2026autoresearchexam}; and (iii) GPU kernel optimization from SOL-ExecBench \citep{lin2026solexecbench}. Three models served as proposers, one per task: GPT-6 Astra generated 310 of 448 changes, with GPT-6.1 Sol and GPT-5.6 Sol generating the remainder. GPT-6 Astra and GPT-6.1 Sol also serve as external judges. Within each task, the same model performs all agent roles. To ensure label reliability, we verify outcomes against raw measurements and exclude failures attributable to the measurement harness rather than the code (Appendix~\ref{app:data}).

\subsection{Outcome labels, distribution, and reliability}
\label{sec:labels}

We define gains as changes that improve the primary metric by more than 1\%, matching the judges' pointwise prediction task. By this criterion, \numGainRateGT{} of \numNMeasured{} measured changes are gains. We do not use the agent's acceptance decisions as labels because plans specify different acceptance criteria. For \numNAbsOnly{} changes with undefined relative effects, we instead use an absolute threshold of 0.01. These choices have little impact: varying the gain threshold to 0.5\%, 2\%, or 5\% changes no judge's plan-level AUROC by more than 0.02 on the tasks common to both labels. Using absolute effects for all AutoResearchExam changes alters only \numRelAbsClassDiffer{} of 317 labels, again shifting AUROC by at most 0.02 (Appendix~\ref{app:data}).

Table~\ref{tab:data} and  Figure~\ref{fig:data} reveal substantial variation in gains across sources: 50\% for open-source projects, 20\% for AutoResearchExam, and 47\% for SOL-ExecBench. To prevent judges from exploiting source-level differences, we evaluate discrimination within tasks (Section~\ref{sec:judges}). Effects also cluster near zero with heavy tails: among 290 changes with defined relative effects, 130 are neutral; of the remaining 160, 71 have effects below 5\% in magnitude and 27 exceed 50\% (Figure~\ref{fig:data}).

We assess measurement stability through two complementary analyses. Resampling raw measurements for \numNoiseItems{} changes yields a Cohen's $\kappa$ of \numNoiseKappa{} \numNoiseKappaCI{}. Independently re-measuring \numRemN{} open-source changes on another machine preserves \numRemClassAgree{} outcome classes ($\kappa=\numRemKappa{}$) and the ordering of \numRemPairsKept{} of \numRemPairs{} gain--regression pairs. Excluding changes with effects below 5\% in magnitude shifts Claude Opus 5.5's plan-level AUROC from \numThrPTOpusPlanOne{} to \numClearPTOpusPlan{}, with six judges outperforming the agent's reviewer forecast. See Appendix~\ref{app:noise} for details.

\begin{table}[t]
\caption{\textbf{Composition of \bench{}.} Outcome classes use the threshold $\delta = 1\%$ on the primary metric. ``Accepted'' counts changes that the agent retained under the acceptance criteria of their own plans. ``Unrel.'' and ``Built on'' count gain--regression pairs and five-change lists without and with a dependency between members (Section~\ref{sec:units}).}
\label{tab:data}
\centering
\resizebox{.98\textwidth}{!}{
\begin{tabular}{lrrrrrrrrrrr}
\toprule
& & & \multicolumn{4}{c}{Outcome} & & \multicolumn{2}{c}{Pairs} & \multicolumn{2}{c}{Lists} \\
\cmidrule(lr){4-7}\cmidrule(lr){9-10}\cmidrule(lr){11-12}
Source & Tasks & Changes & Gain & Neutral & Regr. & Broken & Accepted & Unrel. & Built on & Unrel. & Built on \\
\midrule
\input{tables/tab_data2.tex} 
\bottomrule
\end{tabular}
}
\end{table}

\subsection{Change Types, Query Formats and Information Conditions} \label{sec:units}

Same-task changes are not necessarily independent, as accepted changes become the starting code for subsequent ones. We classify a pair as \emph{built-on} if the later change starts from code containing the earlier accepted change, and \emph{unrelated} otherwise (Figure \ref{fig:units}). 

We evaluate judges in three formats: \emph{pointwise} (score one change), \emph{pairwise} (select the better of two), and \emph{listwise} (rank five). Each list contains five same-task changes. For pairwise evaluation, we select within-task gain--regression pairs where measured outcomes agree with the agent's grading (which treats accepted changes as gains). Of \numPairsIdeaTotal{} within-task pairs of measured ideas, \numPairsOutcomeOnly{} are gain--regression pairs; requiring agreement with agent grading excludes \numPairsDroppedOutcome{} pairs (Appendix~\ref{app:data}). This set tests discrimination between clear gains and regressions. We also evaluate all list-member pairs with different measured effects, including near-ties (Section~\ref{sec:pairs}), and report additional pair types in Appendix~\ref{app:fail}. 
To control for position bias, we present each pair in both orders and each list in five balanced orders, averaging predictions across them (Appendix~\ref{app:prompts}).

Of the \numNPairsClear{} gain–regression pairs, \numFUPairs{} are built-on; likewise, \numNFULists{} of \numNLists{} lists contain at least one built-on relationship. By construction, the earlier change in each built-on pair is the gain and the later one the regression, since each pair contains exactly one of each. We analyze built-on pairs separately because agents would rarely choose between a change and its successor, and later code or diffs may reveal that the earlier change was accepted. Unless stated otherwise, pairwise and listwise analyses focus on \numIndPairs{} unrelated pairs and \numNIndLists{} unrelated lists. However, only \numSamePairs{} pairs and \numSameLists{} lists share a starting code. Comparisons across different starting states measure improvements relative to each change's own baseline, rather than which change to apply to a given state. We report shared-baseline comparisons, which directly address the latter question, separately in Section~\ref{sec:pairs}.

Judges receive the task description and one of four change representations (Figure~\ref{fig:setup}): (i) idea alone, (ii) idea with code context, (iii) idea with  plan, or (iv) idea, plan, and implemented diff. These conditions are not strictly nested: code context, drawn from files subsequently modified by the agent, appears only in (ii). The plan includes its summary, full text, kill criteria, and known conflicts. The diff includes only solution code, excluding tests, measurement scripts, and implementer-run logs (Appendices~\ref{app:prompts} and~\ref{app:leakage}). Thus, diff-level judgments concern implemented patches that could have been tested during development, rather than untested proposals. Judges never see the target change's measured outcome; agent forecasts are supplied only in a separate condition (Section~\ref{sec:context}).

\section{Experimental setup}
\label{sec:judges}

\paragraph{Judges.} We evaluate six proprietary judges (GPT-6 Astra, GPT-6.1 Sol, Claude Opus 5.5, Claude Sonnet 5.5, Grok 4.7, and Gemini 3.7 Flash) and six open-weights judges: Kimi K3.1 Pro, Beam 1.0, and DeepSeek V4.1 Flash, served through an API, and JEV-27B System 2, JEV-27B System 1, and Clef-Flash, served locally. JEV-27B System 1 and Clef-Flash are decision models; JEV-27B System 2 is the same 27B backbone answering with generated reasoning. All reasoning models run at high reasoning effort, and all judges receive the same prompts (Appendix~\ref{app:judgesdetail}).

\textbf{In-Loop and Reference Baselines.}
For a judge to be useful, its predictions should offer an advantage over the agent's own estimates of success. We therefore compare the judges against two pre-measurement forecasts: the \emph{reviewer forecast}, a 0--10 expected-impact score, and the proposer's \emph{stated confidence}. Both are based on the initial idea, before planning, and evaluated using the same metrics as the judges. Since plan-level judges have access to more information, differences in performance may reflect both predictive ability and additional context. To account for this, we also compare judges at the idea level and include a logistic regression baseline fitted to the reviewer's scores (Appendix~\ref{app:self}). Additional baselines include a constant base-rate predictor for probabilistic evaluation and a heuristic that selects the later-planned change in pairwise comparisons (Appendix~\ref{app:order}).

\textbf{Metrics.}
For pointwise predictions, we compute AUROC within each task and average over the \numNAucTasks{} tasks containing both gains and non-gains, to avoid confounding from task-specific gain rates. We also assess probability quality and calibration using the Brier score and expected calibration error. Pairwise accuracy is averaged over both presentation orders. For listwise predictions, we use NDCG@3 \citep{jarvelin2002ndcg}, normalized to 0 for an expected random ranking and 1 for a perfect ranking. Chance performance is 0.5 for AUROC and pairwise accuracy (Appendix~\ref{app:metrics}).

Since changes within the same task are not independent, we estimate uncertainty by resampling at the task level, and report 95\% confidence intervals from task-level bootstrapping \citep{field2007bootstrapping}. We consider performance above chance when its confidence interval excludes the chance value. Appendix~\ref{app:prereg} additionally reports Holm-corrected \citep{holm1979simple} intersection--union tests \citep{berger1982iut} of whether each judge exceeds both chance and the agent's reviewer forecast, treating the twelve judges within each query format as one comparison family. Results are robust to bootstrapping \numFitFamilies{} repository families instead of tasks and to excluding any single family (Appendix~\ref{app:metrics}).

\section{Results}
\label{sec:results}

In this section, we address the five research questions from Section~\ref{sec:intro} by examining prediction from implementation plans for individual and multiple changes (Sections~\ref{sec:before} and~\ref{sec:pairs}), the effects of available information (Section~\ref{sec:levels}), strategies for improving predictions (Sections~\ref{sec:context} and~\ref{sec:check}), and their potential to reduce the agent's cost per successful change (Section~\ref{sec:budget}).

\begin{figure}[t]
\centering

\IfFileExists{figures/fig_plan_results.pdf}{%
\includegraphics[width=\linewidth]{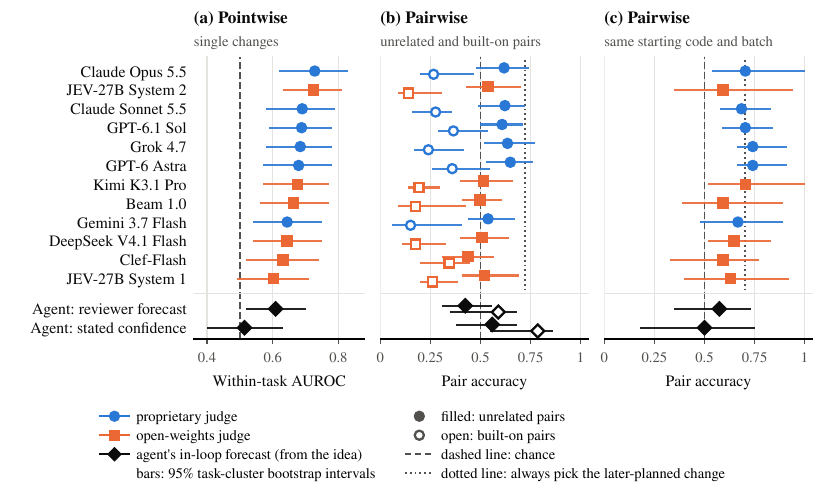}
\caption{\textbf{Plan-level predictions by twelve judges and the agent's own forecasts.}
Points show estimates with 95\% confidence intervals (values in Tables~\ref{tab:main} and~\ref{tab:decision}).
(a) Pointwise: within-task AUROC for gain prediction.
(b) Pairwise: gain--regression selection accuracy for unrelated (filled) and built-on (open) pairs, where later changes build on earlier accepted ones.
(c) Pairwise: the same accuracy on the \numDecBothPairs{} unrelated pairs whose two changes have the same starting code and were proposed in the same batch (Section~\ref{sec:pairs}).
Dashed lines indicate chance; dotted lines show the later-planned selection heuristic, on all unrelated pairs in (b) and on the \numDecBothPairs{} pairs in (c).}}{%
\includegraphics[width=\linewidth]{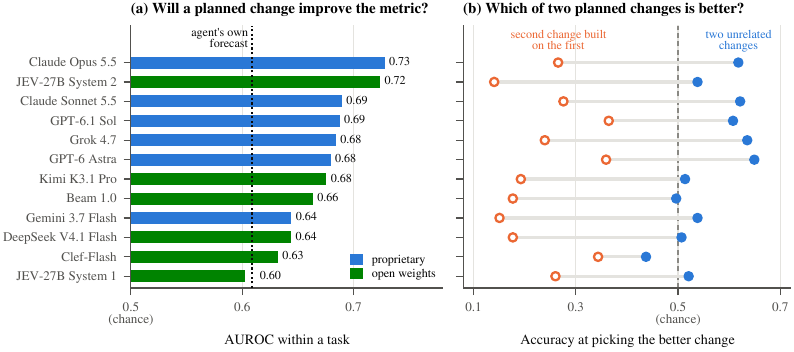}
\caption{\textbf{Plan-level prediction by twelve judges.} (a) Pointwise: within-task AUROC of the predicted probability that a change is a gain; the dotted line marks the agent's reviewer forecast, which was made from the idea alone. (b) Pairwise: accuracy in selecting the gain from a gain--regression pair, for unrelated pairs (filled) and built-on pairs (open), where the later change builds on the earlier accepted one. Chance is 0.5 in both panels; intervals are given in Table~\ref{tab:main}.}}
\label{fig:teaser}
\end{figure}

\subsection{Pointwise prediction from the plan (RQ1)}
\label{sec:before}

We begin with the simplest query: given the implementation plan of a single change, can a judge estimate the probability that the change will be a gain?

\finding{1}{Given implementation plans, eleven of the twelve judges distinguish gains from non-gains better than chance, achieving within-task AUROC scores ranging from \numGTThreeMin{} to \numGTThreeMax{}. Two judges outperform the agent's reviewer forecast, although the reviewer had access only to the initial idea. When restricted to the same information, no judge outperforms the reviewer.}

\textbf{Discrimination.} 
Figure~\ref{fig:teaser}a (values in Table~\ref{tab:main}, Appendix~\ref{app:levels}) shows that most judges can predict gains from plans better than chance: eleven of twelve achieve AUROC confidence intervals above 0.5. Claude Opus 5.5 (\numGTThreeOpus{} \numHThreeCIOpus{}) and JEV-27B System 2 (\numGTThreeJevTwo{} \numHThreeCIJevTwo{}) perform best, although differences among judges are small relative to their confidence intervals. A more important question is whether judges improve upon the agent's own forecasts. The reviewer's forecast achieves \numGTThreeSelf{}, while the proposer's stated confidence performs no better than chance (Table~\ref{tab:main}). On the same tasks, Claude Opus 5.5 and JEV-27B System 2 outperform the reviewer by \numGTThreeOpusDiff{} \numGTThreeOpusDiffCI{} and \numGTThreeJevTwoDiff{} \numGTThreeJevTwoDiffCI{}, respectively. The remaining ten judges show no significant improvement (Appendix~\ref{app:self}). Both gains remain significant after Holm correction across twelve judges (adjusted $p=\numOneFamPTOpusHolmTwelve{}$ and \numOneFamPTJevTwoHolmTwelve{}; Appendix~\ref{app:prereg}).

However, this advantage appears to come partly from having access to plans, which the agent's reviewer did not see. When restricted to the idea, no judge significantly outperforms the reviewer. Even with plans, no judge  outperforms a logistic regression fitted to reviewer scores (Table~\ref{tab:baselines}). This baseline attains \numFitPT{} \numFitPTCI{}, and Claude Opus 5.5 exceeds it by \numFitPTOpusMinus{} \numFitPTOpusMinusCI{}.

Finally, we test whether metadata that the agent already holds before measurement can substitute for a judge. A logistic regression (LR)  classifier on such metadata (the task source, the position of the change in its run, earlier outcomes in the task, and the reviewer's scores) achieves a within-task AUROC of only \numMetaAuroc{} \numMetaAurocCI{}, compared with \numGTThreeMin{} to \numGTThreeMax{} for the judges. Adding a judge's prediction to the LR classifier raises its AUROC for each of the four judges tested, by \numMetaPlusSolPlanDiff{} to \numMetaPlusOpusPlanDiff{} (Table~\ref{tab:metadata}), indicating that the judges add information beyond this metadata.

\textbf{Listwise ranking.}
Judges struggle to rank multiple candidates. On unrelated lists, plan-level NDCG@3 ranges from \numGTOneMin{} to \numGTOneMax{} (0 denotes random ranking), with the two GPT judges performing best (\numGTOneAstra{} and \numGTOneSol{}). However, none significantly outperforms both chance and the reviewer forecast after Holm correction (Table~\ref{tab:bridge}). Access to code diffs improves rankings for five judges, with paired differences excluding zero (Appendix~\ref{app:levels}). Two caveats matter: unlike pointwise prediction, which estimates the probability of exceeding a threshold, listwise ranking orders changes by expected improvement; moreover, changes may have different starting states. On the \numSameLists{} lists sharing a starting state, the two GPT judges achieve \numSameLWAstraPlan{} and \numSameLWSolPlan{} using plans (Section~\ref{sec:pairs}). We next examine the simpler task of choosing between two changes.

We provide two further analyses in the appendix: the probabilistic accuracy of the judges' predictions, where eleven of twelve judges attain a lower Brier score than a constant base-rate prediction at the plan level (Appendix~\ref{app:calibration}), and the sensitivity of these results to the definition of a gain and to the set of units (Appendix~\ref{app:prereg}).

\subsection{Pairwise selection (RQ2)}
\label{sec:pairs}

Selecting among candidates is the decision an agent actually makes. We study it for pairs of changes, separately for unrelated and built-on pairs (Section~\ref{sec:units}).

\finding{2}{Judges struggle to select the better of two unrelated changes from plans alone, achieving \numIPStrongPlanMin{}--\numIPStrongPlanMax{} accuracy on gain--regression pairs and no above-chance performance across all pairs with different effects. Code diffs improve accuracy in both settings. On built-on pairs, however, all twelve judges perform below chance, favoring later changes over earlier, successful ones.}

\textbf{Unrelated pairs.}
Using plans, the five strongest proprietary judges achieve \numIPStrongPlanMin{}--\numIPStrongPlanMax{} accuracy on unrelated gain--regression pairs (Figure \ref{fig:teaser}, Table~\ref{tab:main}), although three have confidence intervals overlapping chance and all open-weights judges perform at chance. With code diffs, GPT-6 Astra reaches \numIPMaxDiff{} \numIPAstraDiffCI{}, outperforming the agent's stated confidence (Appendix~\ref{app:self}). The improvement from diffs is significant for four judges (Table~\ref{tab:contrasts}). 

Performance drops when including all pairs of list members with different measured effects, including near-ties: across \numRRPairs{} pairs from \numRRLists{} unrelated lists, plan-level accuracy ranges from \numRRAccBeamPlan{} to \numRRAccSolPlan{}, with no judge significantly above chance. Diffs improve performance, with the best judge reaching \numRRAccOpusDiff{} \numRRAccOpusDiffCI{} and four judges exceeding chance (Appendix~\ref{app:sources}).

\textbf{Impact of order.}
The agent's success rate tends to improve over a run: in \numOrdGainLater{} of \numOrdPairs{} unrelated pairs, the gain was planned later, so a heuristic that always selects the later-planned change achieves \numOrdLaterWins{} \numOrdLaterWinsCI{} (dotted line in Figure~\ref{fig:teaser}b). Judges do not see planning times, but they also tend to favor later changes, with the five strongest selecting them in \numPickLaterStrongMin{}--\numPickLaterStrongMax{} of unrelated pairs. This tendency does not explain their accuracy: when pairs with the gain planned later and pairs with the gain planned earlier are weighted equally, no plan-level judge's accuracy changes significantly (Appendix~\ref{app:order}).

\textbf{Decision-relevant subsets.}
The pairs above compare changes that may start from different starting points and may have been proposed at different times. In practice, the decision an agent actually faces is which of the candidates to try next on the same code base. We therefore examine three subsets of the \numIndPairs{} unrelated pairs (Figure~\ref{fig:units}): the \numDecStatePairs{} pairs whose two changes have the same starting code; the \numDecBatchPairs{} pairs whose two ideas were proposed in the same \emph{batch} (the agent proposes several ideas at a time, before it implements them); and the \numDecBothPairs{} pairs that meet both conditions (Figure~\ref{fig:teaser}c; all values in Table~\ref{tab:decision}, Appendix~\ref{app:sources}). The two conditions are distinct: only \numDecBothPairs{} of the \numDecBatchPairs{} same-batch pairs also have the same starting code. On the same-batch pairs, only GPT-6 Astra's confidence interval excludes chance, both with plans (\numDecBatchAstraPlan{} \numDecBatchAstraPlanCI{}) and with diffs (\numDecBatchAstraDiff{} \numDecBatchAstraDiffCI{}), while the agent's stated confidence (\numDecBatchConf{}) exceeds eleven of twelve plan-level judges. On the same-starting-code pairs, every judge's plan-level accuracy is higher than on all \numIndPairs{} unrelated pairs, with four exceeding chance (GPT-6 Astra: \numDecStateAstraPlan{} \numDecStateAstraPlanCI{}), compared with nine using diffs. However, these gains may reflect ordering bias: the gain was planned later in 42 of 55 pairs, and selecting the later-planned change (\numDecStateLater{} \numDecStateLaterCI{}) outperforms every plan-level judge. On the pairs that meet both conditions, seven plan-level judges exceed chance (GPT-6 Astra and Grok 4.7: \numDecBothAstraPlan{}), while the later-planned heuristic achieves \numDecBothLater{} \numDecBothLaterCI{} and both agent forecasts remain at chance (\numDecBothSelf{} and \numDecBothConf{}). This subset spans only eight tasks. Finally, on the \numDecStateLists{} lists whose five changes have the same starting code, plan-level NDCG@3 is \numSameLWAstraPlan{} and \numSameLWSolPlan{} for the two GPT judges, versus \numGTOneAstra{} and \numGTOneSol{} on unrelated lists (Appendix~\ref{app:sources}).

\textbf{Sibling sets.} The pairs that meet both conditions are the closest to an agent's actual choice, but there are only \numDecBothPairs{} of them. We therefore collected this setting directly. On ten tasks, we ran the agent so that each round proposes five to eight ideas from one fixed starting code, plans all of them before implementing any, and measures every implemented change against that same starting code; we call the ideas of one round a \emph{sibling set}. The resulting 75 sibling sets contain 106 pairs of siblings whose measured effects differ by at least two percentage points. On these pairs, the later-planned rule is at chance (0.528), and eleven of the twelve judges select the better of two siblings above chance from the plan (0.594--0.736). The diff adds nothing for the two strongest judges, and the agent's reviewer forecast (0.675) is close to the best judge (Appendix~\ref{app:sibling}).

\textbf{Built-on pairs.}
On built-on pairs, judges' preference for later changes becomes a liability: by construction, the later change is a regression (Section~\ref{sec:units}), so always selecting the earlier change would achieve perfect accuracy. Yet all twelve judges score below chance (\numFUMin{}--\numFUMax{}), with ten confidence intervals excluding 0.5 (Figure~\ref{fig:teaser}b, Table~\ref{tab:main}). They favor the later change in \numPickLaterBuiltMin{}--\numPickLaterBuiltMax{} of pairs, even more often than in unrelated pairs. Crucially, the prompts reveal neither the dependency between changes nor their distinct starting states. Indeed, changes built on accepted changes are less likely to improve performance (\numFollowGain{} vs.\ \numOtherGain{}). Missing code-state information may therefore contribute to this failure. Consistent with this explanation, the agent's confidence achieves \numBOConfAfter{} accuracy when the earlier change's outcome was known before proposing the later one (\numBOAfter{} pairs), versus \numBOConfBefore{} otherwise (\numBOBefore{} pairs; Appendix~\ref{app:history}).

\textbf{Task history.}
To test whether task-state information is useful, we provide three judges the outcomes that the task had measured before the earlier member of each pair was planned; this history never contains the outcome of either member. On built-on pairs, Claude Opus 5.5 improves from \numFUOpusPlan{} to \numFUOpusHist{} \numFUOpusHistCI{}, while both GPT judges reach chance (\numFUAstraHist{} and \numFUSolHist{}; Figure~\ref{fig:helps}). However, comparable or larger gains occur on \numHCellBuiltOnEmpty{} pairs with empty histories (Table~\ref{tab:hist_cells}), weakening the explanation that added information drives the improvement. For single changes, history reduces Claude Opus 5.5's plan-level AUROC from \numHistPTOpusPlanCore{} to \numHistPTOpusPlan{} (\numHistPTOpusPlanDiff{} \numHistPTOpusPlanDiffCI{}; Table~\ref{tab:history}). This drop persists after controlling for the accompanying 80\% interval request: interval-only AUROC is \numIntPTOpusPlan{}, exceeding the history arm by \numHistMinusIntPTOpusPlan{} \numHistMinusIntPTOpusPlanCI{}. Neither GPT judge shows a significant difference. History slightly improves Brier scores for all three judges (Table~\ref{tab:history_interval}), suggesting better probability calibration despite worse ranking for Claude Opus 5.5.

\subsection{Effect of the information condition (RQ3)}
\label{sec:levels}

\begin{figure}[t]
\centering
\includegraphics[width=\linewidth]{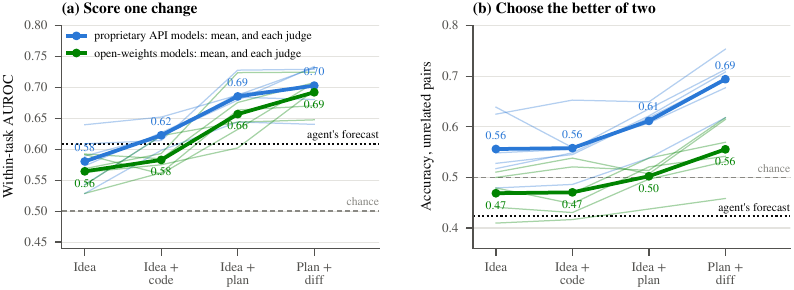}

\caption{\textbf{Performance under each information condition.} (a) Pointwise within-task AUROC. (b) Pairwise accuracy on unrelated pairs. Thin lines show individual judges and thick lines the mean of each group; dashed and dotted lines mark chance and the agent's reviewer forecast. The idea + code condition is not contained in the plan and diff conditions.}
\label{fig:levels}
\end{figure}

Figure~\ref{fig:levels} reports the performance under each information condition for both  prediction tasks.

\finding{3}{Plans yield the largest gains in pointwise prediction, while diffs yield the largest gains in pairwise accuracy on unrelated pairs. Judges' predictions are sensitive to diff content.}

For pointwise prediction, the plan provides the largest gain: mean AUROC across proprietary judges rises from \numAUCPropIdeaMean{} with the idea to \numAUCPropPlanMean{} with the plan, with significant paired improvements for eight of twelve judges. Adding the diff barely changes the mean (\numAUCPropDiffMean{}; Table~\ref{tab:contrasts}). For pairwise comparisons of unrelated changes, however, the largest gain comes from the diff (Section~\ref{sec:pairs}), although it adds no benefit for the two strongest judges on sibling sets (Appendix~\ref{app:sibling}). 

To test whether judges use the diff's content rather than merely its presence, we replace each diff with one from another change on the same task, keeping the original idea and plan. Where substitutions are available, GPT-6 Astra's pairwise accuracy drops from \numGTShufRealPWAstra{} to \numGTShufPWAstra{}, below its plan-level accuracy, and its predictions track the substituted diff's outcome (Appendix~\ref{app:shuffled}).

\subsection{Prompt-level interventions and detecting correctness failures (RQ4)}
\label{sec:context}
\label{sec:check}

Because plans are available before implementation, they offer a natural opportunity to improve predictions. We test whether judgments benefit from cross-repository lessons, agent forecasts, higher reasoning effort, web search, or ensembling. We also examine whether judges can detect correctness failures before measurement.

\finding{4}{Lessons distilled from other repositories improve listwise ranking for both judges tested and pairwise selection for one, on a test split with pairs from \numSkPWSolTasks{} tasks and lists from \numSkLWSolTasks{}. The agent's forecast improves pointwise prediction for one of the two judges. In the configurations tested, higher reasoning effort and optional web search give no improvement whose interval excludes zero, and panels of judges help pointwise prediction in some configurations but never pairwise selection.}

\begin{wrapfigure}{r}{0.5\linewidth}
\centering
\includegraphics[width=\linewidth]{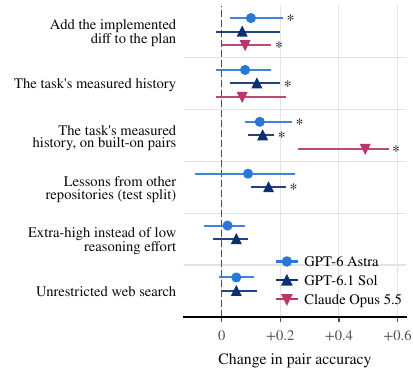}
\caption{\textbf{Change in pairwise accuracy under modifications of the plan-level prompt}, on unrelated pairs unless noted, with 95\% task-cluster bootstrap intervals. $*$: the interval excludes zero. The first row compares plan + diff with the plan alone. Claude Opus 5.5 was included in the first three comparisons only. Values are in Table~\ref{tab:helps}.}
\label{fig:helps}
\end{wrapfigure}

\textbf{Lessons from other repositories and agent forecasts.}
Using measured outcomes from the dev split, GPT-6 Astra distilled \numLessonsN{} lessons, including that most changes fail to improve performance and that aggressively optimizing surrogate objectives can be a warning sign (Appendix~\ref{app:lessons}). Adding these lessons to test-split prompts from disjoint repositories changes pairwise accuracy for GPT-6.1 Sol by \numSkPWSolDiff{} \numSkPWSolDiffCI{} and GPT-6 Astra by \numSkPWAstraDiff{} \numSkPWAstraDiffCI{}, and improves listwise NDCG@3 for both (\numSkLWSolDiff{} \numSkLWSolDiffCI{} and \numSkLWAstraDiff{} \numSkLWAstraDiffCI{}; Table~\ref{tab:lessons}). The pairwise test set spans \numSkPWSolTasks{} tasks, none open-source. Since some lessons capture agent-specific outcomes rather than general principles, these results suggest that knowledge about this agent transfers across repositories.

Adding to each change the expected impacts that the proposing agent wrote with its idea raises pointwise AUROC for GPT-6 Astra from \numGTThreeAstra{} to \numFcPTAstra{} (\numFcGainPTAstra{} \numFcGainCIPTAstra{}) and for GPT-6.1 Sol from \numGTThreeSol{} to \numFcPTSol{} (\numFcGainPTSol{} \numFcGainCIPTSol{}), with both outperforming the reviewer forecast alone. However, it improves neither pairwise accuracy (\numFcGainPWAstra{} \numFcGainCIPWAstra{} and \numFcGainPWSol{} \numFcGainCIPWSol{}) nor listwise ranking (Table~\ref{tab:forecast}), and has no meaningful effect on GPT-6 Astra's AUROC for sibling sets ($-$0.01 [$-$0.08, 0.05]; Appendix~\ref{app:sibling}). Thus, prior lessons help compare candidates, while agent forecasts provide complementary information for predicting individual outcomes.

\textbf{Reasoning effort, web search, and ensembling.} Raising the reasoning effort of the two GPT judges from low to extra high changes pairwise accuracy by only \numEffPWAstraXL{} \numEffPWAstraXLCI{} and \numEffPWSolXL{} \numEffPWSolXLCI{}, and offering them unrestricted web search changes it by \numWebPWAstra{} \numWebPWAstraCI{} and \numWebPWSol{} \numWebPWSolCI{} (Figure~\ref{fig:helps}). Averaging the pairwise choices of all twelve judges scores below GPT-6 Astra alone, and panels of judges selected on other repositories help only pointwise prediction, in some configurations (Appendix~\ref{app:web}).

\finding{5}{Prompt-only judges cannot reliably detect correctness failures. Across three repositories, building the code and running repository tests without a model flags \numBasePlainFlagBroken{} broken changes, compared with \numBaseToolFlagBroken{} for a tool-using judge.}

\textbf{Detecting correctness failures.}
Beyond predicting performance, agents must identify code changes that fail correctness checks before measurement, and predicting these failures would help agents avoid wasted experiments. Prompt-only judges barely distinguish broken from working changes within a task: across twelve judges and three information conditions, only one confidence interval excludes chance (Beam 1.0 with the diff; Appendix~\ref{app:fail}). We therefore gave GPT-6.1 Sol access to each change's code and tools to build and test it, but no network or benchmark access. Across three repositories that build offline, it flags \numToolFlagBroken{} broken changes (exact 95\% CI: \numToolBrkCI{}) and \numToolFlagWorking{} working changes, whereas the same model flags none from prompts alone.

However, simply building the code and running repository tests with a fixed command, without any model, flags \numBasePlainFlagBroken{} broken changes \numBasePlainFlagBrokenCI{} and \numBasePlainFlagWorking{} working changes, agreeing with the tool-using judge on \numPlainToolAgree{} changes (Table~\ref{tab:tool_baseline}). Both miss one broken change whose failure is not covered by the repository tests. An audit found no outcome-related files among those read by the judge, ruling out that source of outcome leakage. Thus, for these five broken changes across three repositories, executing tests detects failures that prompt-based judgments miss, with little apparent benefit from the judge itself. The tool-using judge takes a median of \numToolSec{} seconds per change.

\subsection{Cost--benefit analysis (RQ5)}
\label{sec:budget}

Although judges show predictive ability, their practical value depends on whether better decisions justify the cost of producing the information they need.

\finding{6}{Ranking ideas roughly breaks even, while ranking five plans or diffs costs at least as much agent time per gain as random selection. Pointwise gating reduces time per gain only when replacement ideas are cheap to generate.}

\textbf{Ranking candidates.}
An agent can rank  ideas, plans, or implemented diffs and pursue only the top candidate. Although ranking improves the chance of a gain (Table~\ref{tab:policy_pooled}), preparing five plans or diffs incurs substantial costs. Using the agent's recorded median stage times, neither strategy reduces time per gain relative to random selection on any of the three sources. Ranking ideas, which are cheaper to generate, breaks even or yields modest savings (Appendix~\ref{app:costs}). We estimate time per gain by dividing each policy's summed median stage costs by its gain rate, measured over \numPolListsPublic{}, \numPolListsExam{}, and \numPolListsKernel{} lists.  Since measurement is relatively cheap (\numCostMeasKernel{}--\numCostMeasPublic{} minutes per change; Table~\ref{tab:costs_agent}), judging may be more valuable when measurement dominates the cost of experimentation.

\begin{table}[t]
\caption{\textbf{Selection policies for one of five candidates, with GPT-6 Astra as the judge, pooled over the \numNIndLists{} unrelated lists of the three sources.} Minutes: the agent's median wall time per decision, averaged over the lists. Gain: the share of lists in which the retained change is a gain (for ``all five'', in which at least one change is). Per gain: minutes per decision that yields a gain, computed before rounding. Gain rates carry no intervals. Table~\ref{tab:policy} (Appendix~\ref{app:costs}) gives the values for each source.}
\label{tab:policy_pooled}
\centering
\footnotesize
\setlength{\tabcolsep}{4pt}
\begin{tabular}{lrrr}
\toprule
Policy & Minutes & Gain & Per gain \\
\midrule
One at random & 33 & \numPolGainRandom{} & 117 \\
Judge ideas, build the top one & 36 & \numPolGainIdea{} & 112 \\
Judge plans, build the top one & 90 & \numPolGainPlan{} & 265 \\ 
Build all five, judge diffs, measure the top & 117 & \numPolGainDiff{} & 275 \\ 
Build and measure all five & 165 & \numPolGainAll{} & 249 \\ 
\bottomrule
\end{tabular}
\end{table}

\textbf{Gating single candidates.}
Alternatively, an agent can score each candidate and reject it before paying for later stages. We evaluate idea-, plan-, and diff-level gates over \numNItems{} changes, using recorded stage times, judge latency, and thresholds selected on other repository families (Table~\ref{tab:gate}). The benefit depends strongly on idea-generation cost. Using estimates from research-run span durations (\numGateIdeaMinLeafExam{}--\numGateIdeaMinLeafPublic{} minutes per idea), no gate significantly reduces pooled time per gain. The best, using the agent's reviewer forecast at the idea stage, achieves \numGateIdeaSelfAll{} versus \numGateNoGateAll{} minutes per gain without gating (\numGateIdeaSelfAllDiff{} \numGateIdeaSelfAllDiffCI{}). Plan and diff gates reject few candidates while incurring judgment costs on every attempt. With shorter wall-clock estimates (2--4 minutes per idea), however, idea gates using the agent's confidence or GPT-6.1 Sol significantly reduce time per gain by $60$ minutes ($95\%$ CI: $[8,112]$) and $57$ minutes ($[1,110]$), respectively. Treating ideas as free makes the best gate reject roughly 95\% of candidates, implicitly assuming an unlimited supply. Thus, \emph{gating pays off only when generating replacements is cheap relative to implementing and measuring them.}

\section{Discussion}
\label{sec:discussion}

We first consider what the results imply for the design of agents, then why prediction before implementation is difficult, and finally what limits the study.

\paragraph{Implications for agent design.} Our results show where a judge is and is not informative. A probability elicited from the plan carries signal about whether a change will be a gain, and its Brier score is lower at the plan level than at the diff level (Appendix~\ref{app:calibration}); for one of the two judges tested, discrimination improves further on the benchmark, though not on sibling sets, when the judge is shown the agent's written forecast. Selection among candidates depends on how the candidates arise. On the benchmark's unrelated pairs it is weak from plans, not distinguishable from chance on all pairs of list members whose measured effects differ, and stronger once the code exists. On sibling sets, which the agent proposes together from one starting code, eleven of the twelve judges select above chance from the plan, and the diff adds nothing for the two strongest (Appendix~\ref{app:sibling}). To detect correctness failures, an agent should run the tests; a judge that only reads a change does not detect them, and a judge that runs the tests detects no more than the tests alone. Whether gating candidates on a judge's probability saves time depends on the cost of a replacement idea. Adding a history section reduced the built-on error in the three judges tested, but it lowered the pointwise ranking of one judge, so we do not recommend it as it stands.

\paragraph{Why pre-implementation prediction is difficult.} These implications follow from where the predictive signal appears. From the idea alone, judges are only slightly above chance; most of the predictive signal arrives with the plan and the code, and in the configurations we tested neither additional reasoning nor optional web search at the plan level added to it. For the built-on error, one hypothesis is that the judges lack information about the current state of the code base: a plan reads the same whether it extends a weak starting point or one that has already absorbed the easy gains. The agent, which had observed the earlier results, made this error less often.

\paragraph{Limitations.}
\label{sec:limitations}
\emph{Scope.} All changes come from one agent with proposers from a single model family, and \numNExamItems{} of the \numNItems{} changes come from AutoResearchExam (per-source results in Appendix~\ref{app:sources}). Two judges share a model with the proposers. \emph{Labels.} Most AutoResearchExam outcomes rest on a single measurement, and single-sample timing measurements can vary by more than the 1\% threshold (Appendix~\ref{app:noise}); varying the threshold from 0.5\% to 5\% changes no judge's plan-level AUROC by more than 0.02. \emph{Units.} Intervals resample between \numNFUPairTasks{} and \numNAucTasks{} tasks. Pairs contrast a gain with a regression, and members of a pair may differ in starting code; Section~\ref{sec:pairs} reports the pairs with a shared starting state, and Appendix~\ref{app:sibling} sets collected from one starting code. \emph{Interventions.} The history, lessons, forecast, effort, and search studies cover two or three judges each, and the correctness study covers three repositories. \emph{Cost.} The cost analyses are calculations on recorded times; measuring how a judge changes an agent's search requires placing the judge inside the loop, as in \citet{zheng2026predict} and \citet{foster2026rpm}, which we leave to future work.

\section{Related work}
\label{sec:related}

\paragraph{Predicting research and experimental outcomes.} \citet{si2024ideas} compare research ideas generated by LLMs and by humans through expert review, and LLMs have been used to forecast future events \citep{halawi2024forecasting} and benchmark scores from textual descriptions of an experiment \citep{park2025precog}. Closest to our work, \citet{wen2025predicting} ask models which of two research ideas performs better and find that off-the-shelf models are near chance whereas a fine-tuned model with paper retrieval is substantially more accurate. \citet{zheng2026predict} predict which of two machine-learning solutions will score higher before either is executed and use this predictor inside an agent. \citet{foster2026rpm} build research preference models from frozen pretrained LLMs, in an inference-only and an agentic variant, and integrate them into an agent's search. Our \bench{} differs in what is predicted and in what is varied: each candidate is a concrete change to one code base with a measured effect relative to its own starting code, the tasks include performance engineering and GPU kernels, the judge's input ranges from the idea to the implemented diff, the agent's own forecasts serve as baselines, and changes that build on one another are analyzed separately. Like the inference-only models of \citet{foster2026rpm}, our judges are used without task-specific training; the additions we test are in-context ones, namely the task's measured history, lessons distilled from other repositories, and the agent's written forecast. Unlike \citet{zheng2026predict} and \citet{foster2026rpm}, we evaluate the judges offline on recorded runs.

\paragraph{LLMs as judges and verifiers.} LLMs are widely used to evaluate model outputs \citep{zheng2023judging}, with known biases for particular positions \citep{wang2023fair} and for their own outputs \citep{panickssery2024self}. In document ranking they rank lists \citep{sun2023rankgpt}, compare pairs \citep{qin2023prp}, or score items individually, and aggregating over shuffled orders reduces position effects \citep{tang2023permutation}. For code, verifiers that read a candidate patch without executing it and verifiers that execute tests have complementary strengths \citep{jain2025r2egym}, and continuous scores derived from token probabilities improve selection among candidates \citep{kwok2026verifier}. We compare the three query formats on the same candidates and present every list and pair in balanced orders. Two of our judges are \emph{decision models}, which return a probability for each option from a single forward pass rather than from generated text \citep{autotrust2026jev, cloudflare2026clef}.

\paragraph{Agents that modify code.} Coding agents resolve repository issues \citep{jimenez2023swebench} and optimize program performance \citep{shypula2023pie}. Research agents generate many candidate changes and select among them by measurement \citep{lu2024aiscientist, jiang2025aide}. \bench{} quantifies how much of that measurement a judge could anticipate.

\section{Conclusion}
\label{sec:conclusion}

We introduced \bench{} to test whether language models can predict the measured outcome of agent-proposed code changes before the changes are measured. From the plan, most judges predict gains better than chance, and the best exceed the proposing agent's idea-level forecast, an advantage that we observe only when the judge has the plan. On the benchmark's unrelated pairs, selecting between candidates is weak from plans, where it is not distinguishable from chance on all pairs of list members whose measured effects differ, and stronger once the implemented code is available; on sibling sets proposed together from one starting code, eleven of the twelve judges select the better change above chance from the plan. On pairs in which a later change builds on an earlier accepted one, judges prefer the later change; a history section in the prompt reduces this. In a cost calculation on the recorded runs, ranking five candidates does not lower an agent's cost per successful change, and gating single candidates lowers it only if replacement ideas are cheap. Whether a judge lowers that cost inside an agent's loop is the main direction for future work.

\subsubsection*{AI use statement}

The language models evaluated as judges are the subject of this study. The code changes in the benchmark were proposed, planned, and implemented by an autonomous agent built on language models (Section~\ref{sec:benchmark}). An AI coding assistant was used to implement the evaluation and analysis code, to run the experiments, and to draft the text. The authors reviewed the code, the analyses, and the text, and take responsibility for the content.

\subsubsection*{Ethics statement}

The benchmark contains code changes to open-source repositories and to public benchmark tasks, together with measurements that the agent recorded on its own hardware. It contains no personal data and involved no human subjects. Patches inherit the licenses of the projects they modify.

\subsubsection*{Reproducibility statement}

Section~\ref{sec:benchmark} and Appendices~\ref{app:data} and~\ref{app:leakage} describe the construction of the benchmark and the leakage controls, and Table~\ref{tab:repos} lists every open-source repository with its starting commits and license. Appendix~\ref{app:prompts} gives the prompt templates, Appendix~\ref{app:judgesdetail} the model identifiers and settings of the judges, and Appendix~\ref{app:metrics} the metrics. All bootstrap and permutation procedures use fixed seeds, and every reported number is computed from the stored answers by scripts in the released code.

\bibliography{references}
\bibliographystyle{iclr2027_conference}

\appendix

\input{appendix.tex}

\end{document}

%% file: math_commands.tex
\usepackage{amsmath,amsfonts,bm}

\def\eqref#1{equation~\ref{#1}}

\def\1{\bm{1}}

\DeclareMathAlphabet{\mathsfit}{\encodingdefault}{\sfdefault}{m}{sl}
\SetMathAlphabet{\mathsfit}{bold}{\encodingdefault}{\sfdefault}{bx}{n}



%% file: numbers.tex
\newcommand{\numAFFirstMaxAbs}{0.03}

\newcommand{\numAUCPropDiffMean}{0.70}
\newcommand{\numAUCPropIdeaMean}{0.58}
\newcommand{\numAUCPropPlanMean}{0.69}

\newcommand{\numAccNotGainGT}{60}

\newcommand{\numAllWrongPairsDiff}{143}
\newcommand{\numAllWrongPairsPlan}{144}

\newcommand{\numBOAfter}{75}
\newcommand{\numBOBefore}{21}
\newcommand{\numBOConfAfter}{0.827}
\newcommand{\numBOConfBefore}{0.643}
\newcommand{\numBORevAfter}{0.647}
\newcommand{\numBORevBefore}{0.381}

\newcommand{\numBeatFcNames}{Claude Opus 5.5 and JEV-27B System 2}

\newcommand{\numBrierConstLofo}{0.210}

\newcommand{\numBrierSolPlan}{0.165}

\newcommand{\numBrierVsConstSolPlan}{$-$0.045}
\newcommand{\numBrierVsConstSolPlanCI}{[$-$0.075, $-$0.018]}

\newcommand{\numBrkItems}{21}

\newcommand{\numBrkTasksBoth}{12}

\newcommand{\numCostMeasKernel}{7.4}
\newcommand{\numCostMeasPublic}{18.2}

\newcommand{\numCovMax}{70\%}
\newcommand{\numCovMin}{63\%}

\newcommand{\numDriftConfNeg}{22}

\newcommand{\numDriftRevNeg}{27}
\newcommand{\numDriftRevTasks}{32}

\newcommand{\numEffPWAstraXL}{0.02}
\newcommand{\numEffPWAstraXLCI}{[$-$0.06, 0.08]}

\newcommand{\numEffPWSolXL}{0.05}
\newcommand{\numEffPWSolXLCI}{[$-$0.03, 0.09]}

\newcommand{\numEffRatioMax}{67}
\newcommand{\numEffRatioMin}{33}

\newcommand{\numExBuiltMax}{0.348}
\newcommand{\numExBuiltMin}{0.129}
\newcommand{\numExBuiltPairs}{89}
\newcommand{\numExUnrelMax}{0.689}
\newcommand{\numExUnrelMin}{0.439}
\newcommand{\numExUnrelPairs}{66}

\newcommand{\numFUAstraHist}{0.490}

\newcommand{\numFUMax}{0.365}
\newcommand{\numFUMin}{0.141}

\newcommand{\numFUOpusHist}{0.760}
\newcommand{\numFUOpusHistCI}{[0.61, 0.85]}
\newcommand{\numFUOpusPlan}{0.266}

\newcommand{\numFUPairs}{96}

\newcommand{\numFUSolHist}{0.500}

\newcommand{\numFcGainCIPTAstra}{[0.03, 0.17]}
\newcommand{\numFcGainCIPTSol}{[$-$0.01, 0.09]}
\newcommand{\numFcGainCIPWAstra}{[$-$0.07, 0.07]}
\newcommand{\numFcGainCIPWSol}{[$-$0.02, 0.11]}

\newcommand{\numFcGainPTAstra}{0.09}
\newcommand{\numFcGainPTSol}{0.04}
\newcommand{\numFcGainPWAstra}{$-$0.01}
\newcommand{\numFcGainPWSol}{0.04}

\newcommand{\numFcPTAstra}{0.766}
\newcommand{\numFcPTSol}{0.725}

\newcommand{\numFitFamilies}{33}

\newcommand{\numFitPT}{0.608}

\newcommand{\numFitPTCI}{[0.49, 0.71]}

\newcommand{\numFitPTOpusMinus}{0.12}
\newcommand{\numFitPTOpusMinusCI}{[$-$0.02, 0.26]}

\newcommand{\numFollowGain}{21\%}

\newcommand{\numGTOneAstra}{0.223}

\newcommand{\numGTOneMax}{0.231}
\newcommand{\numGTOneMin}{$-$0.139}

\newcommand{\numGTOneSol}{0.231}

\newcommand{\numGTTwoSelf}{0.424}

\newcommand{\numGTThreeAstra}{0.679}

\newcommand{\numGTThreeJevTwo}{0.724}
\newcommand{\numGTThreeJevTwoDiff}{0.12}
\newcommand{\numGTThreeJevTwoDiffCI}{[0.04, 0.19]}

\newcommand{\numGTThreeMax}{0.728}
\newcommand{\numGTThreeMin}{0.602}
\newcommand{\numGTThreeOpus}{0.728}
\newcommand{\numGTThreeOpusDiff}{0.12}
\newcommand{\numGTThreeOpusDiffCI}{[0.03, 0.21]}

\newcommand{\numGTThreeSelf}{0.609}
\newcommand{\numGTThreeSol}{0.688}

\newcommand{\numGTShufDonors}{360}

\newcommand{\numGTShufHolmPWAstra}{0.0015}

\newcommand{\numGTShufItems}{343}

\newcommand{\numGTShufLists}{41}
\newcommand{\numGTShufPTAstra}{0.509}

\newcommand{\numGTShufPWAstra}{0.379}

\newcommand{\numGTShufPairs}{116}

\newcommand{\numGTShufRealPTAstra}{0.761}

\newcommand{\numGTShufRealPWAstra}{0.746}

\newcommand{\numGainRateAbsZero}{36\%}
\newcommand{\numGainRateAll}{28\%}
\newcommand{\numGainRateGT}{29\%}

\newcommand{\numGrokMissPlanPairs}{3\%}
\newcommand{\numGrokMissPlanSingle}{9\%}

\newcommand{\numHThreeMax}{0.656}
\newcommand{\numHThreeMin}{0.566}

\newcommand{\numHThreeOpusSelf}{0.583}

\newcommand{\numHCellBuiltOnEmpty}{9}
\newcommand{\numHCellBuiltOnHistory}{87}

\newcommand{\numHCellUnrelatedEmpty}{24}
\newcommand{\numHCellUnrelatedHistory}{120}

\newcommand{\numHThreeCIJevTwo}{[0.63, 0.81]}

\newcommand{\numHThreeCIOpus}{[0.62, 0.83]}

\newcommand{\numHistPTOpusPlan}{0.661}

\newcommand{\numHistPTOpusPlanCore}{0.728}
\newcommand{\numHistPTOpusPlanDiff}{$-$0.07}
\newcommand{\numHistPTOpusPlanDiffCI}{[$-$0.12, $-$0.02]}

\newcommand{\numIPAboveDiff}{six}

\newcommand{\numIPAbovePlan}{two}

\newcommand{\numIPAstraDiffCI}{[0.68, 0.84]}

\newcommand{\numIPMaxDiff}{0.753}

\newcommand{\numIPStrongPlanMax}{0.649}
\newcommand{\numIPStrongPlanMin}{0.608}

\newcommand{\numIndPairs}{144}

\newcommand{\numJudgeRankMin}{3}

\newcommand{\numLessonsChanges}{320}
\newcommand{\numLessonsN}{24}
\newcommand{\numLessonsTasks}{44}

\newcommand{\numNAbsOnly}{137}

\newcommand{\numNAncItems}{225}

\newcommand{\numNAstraItems}{310}
\newcommand{\numNAucChanges}{350}
\newcommand{\numNAucTasks}{32}
\newcommand{\numNAucTasksExam}{22}
\newcommand{\numNAucTasksKernel}{2}
\newcommand{\numNAucTasksPublic}{8}

\newcommand{\numNExamItems}{332}
\newcommand{\numNExamNotAstra}{22}

\newcommand{\numNFULists}{71}
\newcommand{\numNFUPairTasks}{11}

\newcommand{\numNGainGT}{124}

\newcommand{\numNIndListTasks}{18}
\newcommand{\numNIndLists}{47}
\newcommand{\numNIndPairTasks}{22}
\newcommand{\numNItems}{448}

\newcommand{\numNLists}{118}

\newcommand{\numNMeasured}{427}

\newcommand{\numNPairsAll}{1,392}
\newcommand{\numNPairsBroken}{102}
\newcommand{\numNPairsClear}{240}

\newcommand{\numNPairsGvG}{90}

\newcommand{\numNRepos}{nine}
\newcommand{\numNSingleIndHigher}{eleven}

\newcommand{\numNTasks}{62}

\newcommand{\numNoHistAtProposal}{56\%}

\newcommand{\numNoiseCeiling}{0.976}
\newcommand{\numNoiseCeilingCI}{[0.94, 1.00]}
\newcommand{\numNoiseCeilingExam}{0.934}
\newcommand{\numNoiseCeilingPublic}{0.996}
\newcommand{\numNoiseItems}{141}
\newcommand{\numNoiseKappa}{0.84}
\newcommand{\numNoiseKappaCI}{[0.77, 0.90]}

\newcommand{\numNoisePairSignExam}{11}

\newcommand{\numNoisePairSingleExam}{113}

\newcommand{\numNoisePairsUsable}{96}

\newcommand{\numNoiseSignAgreeExam}{70\%}

\newcommand{\numNoiseSignAgreePublic}{96\%}

\newcommand{\numNoiseSignExam}{30}

\newcommand{\numNoiseSingleExam}{206}

\newcommand{\numOrdBatchPairs}{74}

\newcommand{\numOrdGainEarlier}{40}
\newcommand{\numOrdGainLater}{104}
\newcommand{\numOrdLaterWins}{0.722}
\newcommand{\numOrdLaterWinsCI}{[0.59, 0.85]}
\newcommand{\numOrdPairs}{144}
\newcommand{\numOrdRevEarlier}{0.688}
\newcommand{\numOrdRevLater}{0.322}

\newcommand{\numOtherGain}{37\%}
\newcommand{\numOtherMissMax}{1\%}

\newcommand{\numPanelAllPWDiffVsAstra}{$-$0.11}
\newcommand{\numPanelAllPWDiffVsAstraCI}{[$-$0.23, $-$0.01]}

\newcommand{\numPanelAllPWPlanVsAstra}{$-$0.10}
\newcommand{\numPanelAllPWPlanVsAstraCI}{[$-$0.18, 0.00]}
\newcommand{\numPanelPTPlan}{0.719}
\newcommand{\numPanelPTPlanVsAstra}{0.04}
\newcommand{\numPanelPTPlanVsAstraCI}{[$-$0.04, 0.13]}

\newcommand{\numPickLaterBuiltMax}{86\%}
\newcommand{\numPickLaterBuiltMin}{64\%}

\newcommand{\numPickLaterMax}{63\%}
\newcommand{\numPickLaterMin}{38\%}

\newcommand{\numPickLaterStrongMax}{63\%}
\newcommand{\numPickLaterStrongMin}{53\%}
\newcommand{\numPolGainAll}{66\%}
\newcommand{\numPolGainDiff}{43\%}
\newcommand{\numPolGainIdea}{32\%}
\newcommand{\numPolGainPlan}{34\%}
\newcommand{\numPolGainRandom}{28\%}
\newcommand{\numPolListsExam}{21}
\newcommand{\numPolListsKernel}{5}
\newcommand{\numPolListsPublic}{21}

\newcommand{\numPolPerExpAllPublic}{78}

\newcommand{\numPolPerRandomPublic}{78}

\newcommand{\numRemClassAgree}{79\%}
\newcommand{\numRemKappa}{0.69}
\newcommand{\numRemN}{29}
\newcommand{\numRemPairShare}{0.87}
\newcommand{\numRemPairs}{47}
\newcommand{\numRemPairsKept}{41}
\newcommand{\numRemRho}{0.75}

\newcommand{\numSameLWAstraPlan}{0.353}

\newcommand{\numSameLWSolPlan}{0.442}

\newcommand{\numSameListTasks}{8}
\newcommand{\numSameLists}{21}

\newcommand{\numSamePairTasks}{17}
\newcommand{\numSamePairs}{55}

\newcommand{\numSelfItems}{296}

\newcommand{\numSelfLists}{21}

\newcommand{\numSelfPairs}{64}

\newcommand{\numSelfTasks}{32}

\newcommand{\numSingleIndN}{214}

\newcommand{\numSkLWAstraDiff}{0.17}
\newcommand{\numSkLWAstraDiffCI}{[0.05, 0.28]}

\newcommand{\numSkLWSolDiff}{0.18}
\newcommand{\numSkLWSolDiffCI}{[0.06, 0.29]}

\newcommand{\numSkLWSolTasks}{6}

\newcommand{\numSkPWAstraDiff}{0.09}
\newcommand{\numSkPWAstraDiffCI}{[$-$0.09, 0.25]}

\newcommand{\numSkPWSolDiff}{0.16}
\newcommand{\numSkPWSolDiffCI}{[0.10, 0.22]}

\newcommand{\numSkPWSolTasks}{7}

\newcommand{\numTgtItemsAll}{448}

\newcommand{\numToolAuroc}{0.93}
\newcommand{\numToolAurocCI}{[0.81, 1.00]}
\newcommand{\numToolAurocPrompt}{0.67}

\newcommand{\numToolBrkCI}{[15\%, 95\%]}
\newcommand{\numToolBroken}{5}

\newcommand{\numToolCmds}{16}
\newcommand{\numToolFlagBroken}{3 of 5}
\newcommand{\numToolFlagWorking}{1 of 23}
\newcommand{\numToolMinusPrompt}{0.26}
\newcommand{\numToolMinusPromptCI}{[0.11, 0.44]}
\newcommand{\numToolN}{28}

\newcommand{\numToolSec}{92}
\newcommand{\numToolTokK}{356}
\newcommand{\numToolWithinBroken}{two}
\newcommand{\numToolWithinRepo}{0.79}
\newcommand{\numToolWithinRepoPrompt}{0.75}

\newcommand{\numToolWrkCI}{[0\%, 22\%]}

\newcommand{\numTruncShare}{3.5\%}

\newcommand{\numWebAnswers}{9,768}

\newcommand{\numWebExpPairsPublic}{57}

\newcommand{\numWebPWAstra}{0.05}

\newcommand{\numWebPWAstraCI}{[$-$0.01, 0.11]}

\newcommand{\numWebPWSol}{0.05}

\newcommand{\numWebPWSolCI}{[0.00, 0.12]}

\newcommand{\numWebPWSolPublic}{0.08}
\newcommand{\numWebPWSolPublicCI}{[0.03, 0.22]}

\newcommand{\numWebPairsPublic}{67}

\newcommand{\numWebSearchShareExam}{3\%}
\newcommand{\numWebSearchShareKernel}{42\%}
\newcommand{\numWebSearchShareMax}{24\%}
\newcommand{\numWebSearchShareMin}{15\%}
\newcommand{\numWebSearchSharePublic}{67\%}
\newcommand{\numWebURLs}{25,411}
\newcommand{\numWebURLsOwn}{4,396}
\newcommand{\numWebURLsOwnHistory}{431}

\newcommand{\numWfNRight}{76}
\newcommand{\numWfNTied}{9}
\newcommand{\numWfNWrong}{59}

%% file: numbers_extra.tex
\newcommand{\numAttFirstPTAstraPlan}{0.688}

\newcommand{\numAttFirstPTOpusPlan}{0.730}
\newcommand{\numAttFirstPTSelfPlan}{0.624}

\newcommand{\numAttLastPTAstraPlan}{0.664}

\newcommand{\numAttLastPTOpusPlan}{0.719}
\newcommand{\numAttLastPTSelfPlan}{0.590}

\newcommand{\numAttMultiIdeas}{13}

\newcommand{\numBasePlainFlagBroken}{4 of 5}
\newcommand{\numBasePlainFlagBrokenCI}{[28\%, 99\%]}
\newcommand{\numBasePlainFlagWorking}{2 of 23}

\newcommand{\numBaseToolFlagBroken}{3 of 5}

\newcommand{\numBrierSrcConstIn}{0.188}
\newcommand{\numBrierSrcConstLofo}{0.198}

\newcommand{\numBrierVsSrcConstSolPlan}{$-$0.033}
\newcommand{\numBrierVsSrcConstSolPlanCI}{[$-$0.062, $-$0.009]}

\newcommand{\numCanaryMax}{+2.21\%}
\newcommand{\numCanaryMean}{+1.05\%}
\newcommand{\numCanaryMin}{$-$1.17\%}
\newcommand{\numCanaryN}{5}

\newcommand{\numCanarySD}{1.46\%}

\newcommand{\numDecBatchAstraDiff}{0.723}
\newcommand{\numDecBatchAstraDiffCI}{[0.60, 0.78]}
\newcommand{\numDecBatchAstraPlan}{0.689}
\newcommand{\numDecBatchAstraPlanCI}{[0.53, 0.79]}

\newcommand{\numDecBatchConf}{0.655}

\newcommand{\numDecBatchPairs}{74}

\newcommand{\numDecBothAstraPlan}{0.741}

\newcommand{\numDecBothConf}{0.500}

\newcommand{\numDecBothLater}{0.704}
\newcommand{\numDecBothLaterCI}{[0.50, 0.89]}

\newcommand{\numDecBothPairs}{27}
\newcommand{\numDecBothSelf}{0.574}

\newcommand{\numDecStateAstraPlan}{0.691}
\newcommand{\numDecStateAstraPlanCI}{[0.55, 0.85]}

\newcommand{\numDecStateLater}{0.764}
\newcommand{\numDecStateLaterCI}{[0.64, 0.88]}
\newcommand{\numDecStateLists}{21}

\newcommand{\numDecStatePairs}{55}

\newcommand{\numECEAstraPlan}{0.074}

\newcommand{\numECEGeminiPlan}{0.229}

\newcommand{\numEnsPTBestsinglePlan}{0.664}

\newcommand{\numEnsPTLogisticPlan}{0.687}

\newcommand{\numEnsPTTopThreeDiff}{0.736}
\newcommand{\numEnsPTTopThreeDiffDiff}{0.10}
\newcommand{\numEnsPTTopThreeDiffDiffCI}{[0.03, 0.20]}
\newcommand{\numEnsPTTopThreePlan}{0.670}

\newcommand{\numEnsPTTopTwoPlan}{0.750}
\newcommand{\numEnsPTTopTwoPlanDiff}{0.09}
\newcommand{\numEnsPTTopTwoPlanDiffCI}{[0.03, 0.16]}
\newcommand{\numEnsPWBestsingleDiff}{0.753}
\newcommand{\numEnsPWBestsinglePlan}{0.601}

\newcommand{\numEnsPWTopThreePlan}{0.639}
\newcommand{\numEnsPWTopTwoDiff}{0.729}

\newcommand{\numFamBootPTPlanOpusCI}{[0.65, 0.80]}

\newcommand{\numFamBootPWDiffAstraCI}{[0.69, 0.84]}

\newcommand{\numFlowRemovedHarness}{10}
\newcommand{\numFlowRemovedUnquantified}{2}

\newcommand{\numGateIdeaAstraAllNoIdeaCost}{43}

\newcommand{\numGateIdeaMinLeafExam}{10}

\newcommand{\numGateIdeaMinLeafPublic}{17}

\newcommand{\numGateIdeaOpusAllNoIdeaCost}{42}

\newcommand{\numGateIdeaSelfAll}{183}

\newcommand{\numGateIdeaSelfAllDiff}{$-$25}
\newcommand{\numGateIdeaSelfAllDiffCI}{[$-$76, 11]}

\newcommand{\numGateIdeaSelfExamDiff}{$-$24}
\newcommand{\numGateIdeaSelfExamDiffCI}{[$-$44, $-$3]}

\newcommand{\numGateImputed}{2}
\newcommand{\numGateNoGateAll}{209}

\newcommand{\numGateNoGateAllNoIdeaCost}{164}

\newcommand{\numGatePlanOpusAllDiff}{20}
\newcommand{\numGatePlanOpusAllDiffCI}{[1, 47]}

\newcommand{\numHistMinusCoreBrierOpusPlan}{$-$0.009}
\newcommand{\numHistMinusCoreBrierOpusPlanCI}{[$-$0.017, $-$0.003]}

\newcommand{\numHistMinusIntPTOpusPlan}{$-$0.07}
\newcommand{\numHistMinusIntPTOpusPlanCI}{[$-$0.13, $-$0.02]}

\newcommand{\numIntMinusCorePTOpusPlan}{0.00}
\newcommand{\numIntMinusCorePTOpusPlanCI}{[$-$0.01, 0.02]}
\newcommand{\numIntMinusCorePTSolIdea}{$-$0.08}
\newcommand{\numIntMinusCorePTSolIdeaCI}{[$-$0.18, 0.00]}

\newcommand{\numIntPTOpusPlan}{0.732}

\newcommand{\numMetaAuroc}{0.543}
\newcommand{\numMetaAurocCI}{[0.43, 0.65]}

\newcommand{\numMetaPlusOpusPlanDiff}{0.08}

\newcommand{\numMetaPlusSolPlanDiff}{0.05}

\newcommand{\numNBeatSrcConstPlan}{6}

\newcommand{\numOneFamLWAstraHolmTwelveReg}{0.0012}

\newcommand{\numOneFamLWOpusHolmTwelveReg}{0.0022}

\newcommand{\numOneFamPTJevTwoHolmTwelve}{0.0108}

\newcommand{\numOneFamPTOpusHolmTwelve}{0.0429}

\newcommand{\numOrdBalSelf}{0.505}

\newcommand{\numOrdDiffAstraPlan}{0.00}
\newcommand{\numOrdDiffAstraPlanCI}{[$-$0.08, 0.07]}

\newcommand{\numOrdDiffConf}{0.01}
\newcommand{\numOrdDiffConfCI}{[$-$0.06, 0.07]}

\newcommand{\numOrdDiffJevTwoDiff}{$-$0.07}
\newcommand{\numOrdDiffJevTwoDiffCI}{[$-$0.16, $-$0.01]}

\newcommand{\numOrdDiffOpusPlan}{$-$0.03}
\newcommand{\numOrdDiffOpusPlanCI}{[$-$0.13, 0.04]}
\newcommand{\numOrdDiffSelf}{0.08}
\newcommand{\numOrdDiffSelfCI}{[0.03, 0.16]}

\newcommand{\numOrdNGainEarlier}{40}
\newcommand{\numOrdNGainLater}{104}

\newcommand{\numOtherBrkConf}{0.651}

\newcommand{\numOtherBrkNUnrel}{73}

\newcommand{\numOtherGvGConf}{0.477}

\newcommand{\numOtherGvGNUnrel}{64}

\newcommand{\numOtherGvGSelf}{0.734}

\newcommand{\numPairsAcceptOnly}{577}

\newcommand{\numPairsDroppedOutcome}{3}
\newcommand{\numPairsIdeaTotal}{2,545}
\newcommand{\numPairsOutcomeOnly}{243}

\newcommand{\numPlainToolAgree}{26 of 28}

\newcommand{\numPosConsGeminiDiff}{0.74}

\newcommand{\numPosConsJevOnePlan}{0.73}

\newcommand{\numPosConsOpusDiff}{0.93}
\newcommand{\numPosConsOpusPlan}{0.90}

\newcommand{\numRRAccAstraDiff}{0.594}
\newcommand{\numRRAccAstraDiffCI}{[0.50, 0.67]}
\newcommand{\numRRAccAstraPlan}{0.571}
\newcommand{\numRRAccAstraPlanCI}{[0.49, 0.66]}

\newcommand{\numRRAccBeamPlan}{0.514}

\newcommand{\numRRAccOpusDiff}{0.671}
\newcommand{\numRRAccOpusDiffCI}{[0.58, 0.75]}
\newcommand{\numRRAccOpusPlan}{0.562}
\newcommand{\numRRAccOpusPlanCI}{[0.49, 0.63]}
\newcommand{\numRRAccSolDiff}{0.633}
\newcommand{\numRRAccSolDiffCI}{[0.56, 0.71]}
\newcommand{\numRRAccSolPlan}{0.575}
\newcommand{\numRRAccSolPlanCI}{[0.48, 0.67]}

\newcommand{\numRRLists}{47}
\newcommand{\numRRPairs}{462}

\newcommand{\numRelKernelSingle}{32}

\newcommand{\numRelSignBothBand}{16}

\newcommand{\numRelSignN}{33}

\newcommand{\numScaleAbsGainRateHalf}{33\%}
\newcommand{\numScaleAbsGainRateOne}{29\%}
\newcommand{\numScaleAbsGainRateTwo}{28\%}

\newcommand{\numScaleListsMixedUnrel}{11}

\newcommand{\numScaleMixedTasks}{17}

\newcommand{\numScaleNAbsExam}{134}

\newcommand{\numScaleNAbsKernel}{3}

\newcommand{\numScalePairsMixedUnrel}{13}
\newcommand{\numScaleTasksAbs}{10}
\newcommand{\numScaleTasksRel}{19}
\newcommand{\numToolAliasFlagBroken}{4 of 5}

\newcommand{\numToolNonSolutionChanges}{6}

%% file: numbers_extra2.tex
\newcommand{\numBaseExamBelowFifth}{9}

\newcommand{\numClearNChanges}{339}

\newcommand{\numClearPTAstraPlan}{0.678}

\newcommand{\numClearPTJevTwoPlan}{0.716}

\newcommand{\numClearPTOpusPlan}{0.737}

\newcommand{\numClearPTSelf}{0.560}

\newcommand{\numClearPTSolPlan}{0.694}

\newcommand{\numClearTasks}{25}
\newcommand{\numDecAccNotGainZeroBar}{58}
\newcommand{\numDecAccepted}{123}

\newcommand{\numDecAcceptedNeutral}{59}
\newcommand{\numDecAcceptedNotGain}{60}

\newcommand{\numDecAcceptedRegression}{1}
\newcommand{\numDecConstraintPTAstraPlan}{0.694}
\newcommand{\numDecConstraintPTAstraPlanVsSelf}{0.10}
\newcommand{\numDecConstraintPTAstraPlanVsSelfCI}{[0.01, 0.20]}

\newcommand{\numDecConstraintPTJevOnePlan}{0.578}

\newcommand{\numDecConstraintPTJevTwoPlanVsSelf}{0.10}
\newcommand{\numDecConstraintPTJevTwoPlanVsSelfCI}{[0.01, 0.18]}

\newcommand{\numDecConstraintPTOpusPlanVsSelf}{0.10}
\newcommand{\numDecConstraintPTOpusPlanVsSelfCI}{[0.01, 0.19]}
\newcommand{\numDecConstraintPTSelf}{0.591}

\newcommand{\numDecConstraintPTSolPlanVsSelf}{0.10}
\newcommand{\numDecConstraintPTSolPlanVsSelfCI}{[0.02, 0.18]}

\newcommand{\numDecGainAccepted}{63}
\newcommand{\numDecGainBelowBar}{17}
\newcommand{\numDecGainConstraint}{21}

\newcommand{\numDecGainConstraintStrict}{32}
\newcommand{\numDecGainNoDecision}{11}

\newcommand{\numDecGainNotAccepted}{61}
\newcommand{\numDecGainNotPromotable}{12}

\newcommand{\numNoCtlPTOpusPlan}{0.721}

\newcommand{\numOneScaleMixedTasks}{1}

\newcommand{\numOneScalePTOpusPlan}{0.734}
\newcommand{\numOneScalePTOpusPlanCI}{[0.63, 0.83]}

\newcommand{\numRelAbsClassDiffer}{18}

\newcommand{\numRelAbsExamRelN}{183}

\newcommand{\numRelAbsGainToNeutral}{8}

\newcommand{\numRelAbsNeutralToRegression}{1}
\newcommand{\numRelAbsRegressionToNeutral}{9}

\newcommand{\numThrNGainFive}{85}
\newcommand{\numThrNGainHalf}{140}
\newcommand{\numThrNGainOne}{124}
\newcommand{\numThrNGainTwo}{113}

\newcommand{\numThrNUnrelPairsFive}{49}
\newcommand{\numThrNUnrelPairsHalf}{184}
\newcommand{\numThrNUnrelPairsOne}{144}
\newcommand{\numThrNUnrelPairsTwo}{101}

\newcommand{\numThrPTOpusPlanOne}{0.728}

\newcommand{\numThrPWAstraDiffFive}{0.673}

\newcommand{\numThrPWAstraDiffHalf}{0.791}

\newcommand{\numThrPWAstraDiffOne}{0.753}

\newcommand{\numThrPWAstraDiffTwo}{0.688}

\newcommand{\numThrPWAstraPlanFive}{0.643}

\newcommand{\numThrPWAstraPlanHalf}{0.671}

\newcommand{\numThrPWAstraPlanOne}{0.649}

\newcommand{\numThrPWAstraPlanTwo}{0.629}

\newcommand{\numThrTasksFive}{25}

\newcommand{\numThrTasksOne}{32}

%% file: tables/tab_data2.tex
Open-source Projects & 13 & 78 & 39 & 16 & 17 & 6 & 11 & 61 & 6 & 21 & 4 \\
AutoResearchExam & 45 & 332 & 67 & 181 & 69 & 15 & 100 & 66 & 89 & 21 & 63 \\
SOL-ExecBench & 4 & 38 & 18 & 15 & 5 & 0 & 12 & 17 & 1 & 5 & 4 \\
\midrule
Total & 62 & 448 & 124 & 212 & 91 & 21 & 123 & 144 & 96 & 47 & 71 \\

%% file: appendix.tex
\section{Benchmark details}
\label{app:data}

\paragraph{Selection.} An item is one implementation attempt: one idea, one plan, and one patch. We keep an attempt when its patch changes solution code (as opposed to tests or measurement scripts), it has an idea or a plan, and its measurement either completed with a quantified result or its correctness check failed. This excludes attempts that were never measured, inconclusive measurements, toy tasks, and 33 attempts whose patch changed only measurement code. Duplicate patches within a task are kept once. In the listwise and pairwise formats, each idea is represented by its last measured attempt. Table~\ref{tab:flow} gives the number of attempts that remain after each rule.

\begin{table}[ht]
\caption{Attempts that remain after each selection rule, by source. The rules are applied in the order of the text; the intermediate counts depend on that order and the final set does not.}
\label{tab:flow}
\centering
\scriptsize
\setlength{\tabcolsep}{3pt}
\begin{tabular}{lrrrrr}
\toprule
Step & Toy tasks & Open-source & AutoResearchExam & SOL-ExecBench & All \\
\midrule
\input{tables/tab_flow.tex} 
\bottomrule
\end{tabular}
\end{table}

\paragraph{Lists and pairs.} Both are built deterministically with seed 20261028 and never combine two changes when one names the other. A pair is every within-task pair of ideas whose members are a gain and a regression under both the agent's own grades, in which an accepted change counts as a gain (Appendix~\ref{app:prereg}), and the outcome label defined below; nothing is subsampled. Of the \numPairsIdeaTotal{} within-task pairs of measured ideas, \numPairsOutcomeOnly{} are gain-vs-regression pairs under the outcome label and do not name one another, \numPairsAcceptOnly{} are under the agent's grades, and \numNPairsClear{} under both; the \numPairsDroppedOutcome{} pairs that the agent's grades remove all involve one accepted change whose absolute change is negative. The set of evaluated pairs therefore depends on the label, which is why pairwise accuracy differs between label definitions in Tables~\ref{tab:labels} and~\ref{tab:bridge}. A consequence of the intersection is that the earlier member of every built-on pair is the gain: it was accepted, hence a gain under the agent's grades, so the later member must be a regression under both labels.
For each task with at least five measured ideas, up to $\min(10, \lceil 2n/5 \rceil)$ lists of five are drawn for $n$ ideas, each by a randomized greedy pass that skips any idea named by one already chosen; a list is kept when it is new and its members have at least two distinct grades. The unrelated pairs come from \numNIndPairTasks{} tasks, the built-on pairs from \numNFUPairTasks{}, and the unrelated lists from \numNIndListTasks{}.

\paragraph{Verified outcomes.} Every recorded outcome is checked against the raw samples of its screening. The relative change is computed for the metric that the task names as primary and oriented by that metric's direction: for SOL-ExecBench this is the speedup reported by the frozen evaluator, and for AutoResearchExam the reward of the public panels, never a runtime observation. A change is left out when its measurement does not yield the primary metric, or when its recorded failure came from the measurement harness rather than from the code: in those cases the change builds and passes the repository's own tests, and the harness's own admission or reporting gates failed. Changes lost to infrastructure failures are left out as well.

\begin{figure}[t]
\centering
\includegraphics[width=\linewidth]{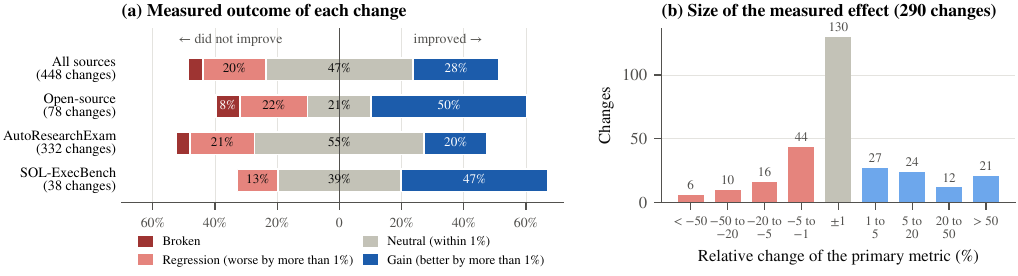}

\caption{\textbf{Outcome labels and their distribution in \bench{}}. (a) Distribution of outcome classes across source domains. Gains account for \numGainRateAll{} of all \numNItems{} changes, including broken ones, compared with \numGainRateGT{} of the \numNMeasured{} measured changes. (b) Distribution of relative changes in the primary metric for the 290 measured changes with defined relative effects. The remaining \numNAbsOnly{} changes are labeled using their absolute effects.}
\label{fig:data}
\end{figure}

\paragraph{Labels.} A change is a gain when its primary metric improves by more than 1\% (by more than 0.01 in reward units for the \numNAbsOnly{} measured changes that have only an absolute change, most often because their baseline value is zero), a regression when it is worse by more than that, and neutral otherwise. Comparisons within a task use the relative change where both members have one and the absolute change otherwise. The single-change prompt states the relative 1\% criterion for every change, including those labelled on the absolute scale (Section~\ref{sec:labels}). Five-idea lists are graded by measured change: 0 for a regression or a broken change, 1 for neutral, 2 for a gain in $(1\%, 5\%]$, and 3 for a gain above 5\% (0.05 for absolute changes). The acceptance bar of the agent comes from each plan and ranges from any non-negative change to a 25\% gain, so acceptance is not the label: \numAccNotGainGT{} accepted changes are not gains. Counting any positive absolute change as a gain gives a gain rate of \numGainRateAbsZero{} instead of \numGainRateGT{}; Table~\ref{tab:labels} gives the plan-level results under that rule, and Figure~\ref{fig:data} the outcomes. Gain rates in the text are shares of the \numNMeasured{} measured changes; Figure~\ref{fig:data} shows shares of all \numNItems{} changes, broken ones included, so its overall gain share is \numGainRateAll{}. Of the \numNAbsOnly{} changes on the absolute scale, \numScaleNAbsExam{} are in AutoResearchExam and \numScaleNAbsKernel{} in SOL-ExecBench. \numScaleMixedTasks{} tasks contain changes on both scales, so a within-task AUROC in such a task compares labels made with the two thresholds; \numScalePairsMixedUnrel{} of the unrelated pairs and \numScaleListsMixedUnrel{} of the unrelated lists mix the scales. Table~\ref{tab:scale} gives the results by scale. Thresholds of 0.005 or 0.02 instead of 0.01 change the gain rate among these changes from \numScaleAbsGainRateOne{} to \numScaleAbsGainRateHalf{} or \numScaleAbsGainRateTwo{}.

\begin{table}[h]
\caption{Plan-level within-task AUROC by label scale: on the changes with a relative change (\numScaleTasksRel{} tasks with both classes) and on those labelled by the absolute change (\numScaleTasksAbs{} tasks). Brackets: 95\% task-cluster bootstrap intervals.}
\label{tab:scale}
\centering
\scriptsize
\setlength{\tabcolsep}{2.5pt}
\newcolumntype{H}{@{}>{\setbox0=\hbox\bgroup}c<{\egroup}@{}}
\begin{tabular}{lllHHH}
\toprule
& \multicolumn{2}{c}{Within-task AUROC} \\
\cmidrule(lr){2-3}
Predictor & Relative & Absolute \\
\midrule
\input{tables/tab_scale.tex} 
\bottomrule
\end{tabular}
\end{table}

\paragraph{Threshold.} Table~\ref{tab:threshold} repeats the plan-level results with thresholds of 0.5\%, 2\%, and 5\% (0.005, 0.02, and 0.05 on the absolute scale); each threshold defines its own labels and its own pairs. The gains number \numThrNGainHalf{}, \numThrNGainOne{}, \numThrNGainTwo{}, and \numThrNGainFive{} at the four thresholds. For single changes the results do not depend on the threshold. On the tasks common to both labels, no judge's AUROC differs from its value at 1\% by more than 0.02, and no interval of the difference excludes zero. At 5\%, \numThrTasksFive{} tasks enter the AUROC instead of \numThrTasksOne{}, so the values in that column of Table~\ref{tab:threshold} differ from those at 1\% by up to 0.07, although the difference on the \numThrTasksFive{} common tasks is at most 0.02. At the four thresholds, 12, 11, 11, and 9 judges exceed chance, and Claude Opus 5.5 and JEV-27B System 2 exceed the agent's reviewer forecast at every threshold, with paired intervals that exclude zero. The unrelated pairs number \numThrNUnrelPairsHalf{}, \numThrNUnrelPairsOne{}, \numThrNUnrelPairsTwo{}, and \numThrNUnrelPairsFive{}, the last in 7 tasks. From the plan, GPT-6 Astra exceeds chance on them at every threshold (\numThrPWAstraPlanHalf{}, \numThrPWAstraPlanOne{}, \numThrPWAstraPlanTwo{}, and \numThrPWAstraPlanFive{}); with the diff it reaches \numThrPWAstraDiffHalf{}, \numThrPWAstraDiffOne{}, \numThrPWAstraDiffTwo{}, and \numThrPWAstraDiffFive{} and is the best judge at each threshold. On built-on pairs all twelve judges remain below 0.5 from the plan at every threshold.

\begin{table}[h]
\caption{Plan-level within-task AUROC and accuracy on unrelated pairs when the gain threshold is 0.5\%, 1\%, 2\%, or 5\% (0.005 to 0.05 for changes on the absolute scale). Each threshold defines its own labels and pairs; the last row gives the number of tasks that enter the AUROC and the number of unrelated pairs. Bold marks the best judge in each column.}
\label{tab:threshold}
\centering
\scriptsize
\setlength{\tabcolsep}{4pt}
\begin{tabular}{lcccccccc}
\toprule
& \multicolumn{4}{c}{Within-task AUROC} & \multicolumn{4}{c}{Accuracy on unrelated pairs} \\
\cmidrule(lr){2-5}\cmidrule(lr){6-9}
Judge & 0.5\% & 1\% & 2\% & 5\% & 0.5\% & 1\% & 2\% & 5\% \\
\midrule
\input{tables/tab_threshold_sweep.tex} 
\bottomrule
\end{tabular}
\end{table}

\paragraph{Scale.} If every AutoResearchExam change is labelled on the absolute scale with a threshold of 0.01, \numRelAbsClassDiffer{} of the \numRelAbsExamRelN{} changes that now use the relative scale change class: \numRelAbsGainToNeutral{} gains and \numRelAbsRegressionToNeutral{} regressions become neutral, and \numRelAbsNeutralToRegression{} neutral change becomes a regression. The number of tasks that mix scales falls from \numScaleMixedTasks{} to \numOneScaleMixedTasks{}, and no judge's plan-level AUROC moves by more than 0.02 or leaves its interval (Claude Opus 5.5: \numOneScalePTOpusPlan{} \numOneScalePTOpusPlanCI{}). No relative label rests on a starting value near zero: the \numBaseExamBelowFifth{} AutoResearchExam changes on the relative scale whose starting value is below 0.2 all measured a change of exactly zero. Replacing the relative change of Section~\ref{sec:formulation} by the log ratio of the two values, with thresholds $\ln 1.01$ and $\ln 1.05$, changes no class, no list grade, and no ranking within a list.

\paragraph{Label and decision.} The agent accepted \numDecAccepted{} changes: \numDecGainAccepted{} gains, \numDecAcceptedNeutral{} neutral changes, and \numDecAcceptedRegression{} regression; no broken change was accepted. Of the \numDecAcceptedNotGain{} accepted changes that are not gains, \numDecAccNotGainZeroBar{} belong to plans whose bar is a non-negative change of the primary metric. Conversely, \numDecGainNotAccepted{} gains were not accepted: \numDecGainBelowBar{} fell below the bar of their own plan, which is 5\% to 25\% in the open-source tasks; \numDecGainConstraint{} failed another criterion of the plan, such as a guardrail on a secondary metric or on memory; \numDecGainNotPromotable{} were measured in a screen that the plan had declared non-promotable; and \numDecGainNoDecision{} received no decision because the screening ended without one. The outcome label concerns the primary metric alone, and \numDecGainConstraintStrict{} of the \numNGainGT{} gains fail a constraint or a secondary target recorded for their plan. Under a label that requires a gain to meet every recorded criterion, plan-level AUROC ranges from \numDecConstraintPTJevOnePlan{} to \numDecConstraintPTAstraPlan{} for the judges, against \numDecConstraintPTSelf{} for the agent's reviewer forecast, and four judges exceed the forecast with paired intervals that exclude zero: GPT-6 Astra (\numDecConstraintPTAstraPlanVsSelf{} \numDecConstraintPTAstraPlanVsSelfCI{}), GPT-6.1 Sol (\numDecConstraintPTSolPlanVsSelf{} \numDecConstraintPTSolPlanVsSelfCI{}), Claude Opus 5.5 (\numDecConstraintPTOpusPlanVsSelf{} \numDecConstraintPTOpusPlanVsSelfCI{}), and JEV-27B System 2 (\numDecConstraintPTJevTwoPlanVsSelf{} \numDecConstraintPTJevTwoPlanVsSelfCI{}).

\paragraph{Single changes.} Within-task AUROC needs a task with both gains and non-gains: \numNAucTasks{} of the \numNTasks{} tasks qualify (\numNAucTasksPublic{} open-source, \numNAucTasksExam{} AutoResearchExam, and \numNAucTasksKernel{} SOL-ExecBench), with \numNAucChanges{} measured changes. Broken changes have no gain label and enter only the correctness analyses (Appendix~\ref{app:fail}).

\paragraph{First and last attempts.} \numAttMultiIdeas{} ideas have more than one measured attempt. With one attempt per idea, plan-level AUROC on first and on last attempts is \numAttFirstPTOpusPlan{} and \numAttLastPTOpusPlan{} for Claude Opus 5.5, \numAttFirstPTAstraPlan{} and \numAttLastPTAstraPlan{} for GPT-6 Astra, and \numAttFirstPTSelfPlan{} and \numAttLastPTSelfPlan{} for the agent's reviewer forecast.

\paragraph{Repositories.} Table~\ref{tab:repos} lists the \numNRepos{} open-source repositories with their starting commits and licenses.


\begin{table}[h]
\caption{The open-source repositories: tasks, changes, license, and starting commits.}
\label{tab:repos}
\centering
\scriptsize
\setlength{\tabcolsep}{4pt}
\begin{tabular}{lrrll}
\toprule
Repository & Tasks & Changes & License & Starting commits \\
\midrule
\input{tables/tab_repos.tex} 
\bottomrule
\end{tabular}
\end{table}

\begin{table}[h]
\caption{Plan-level results on the outcome label (P) and under the rule that counts any positive absolute change as a gain (A), on the unrelated lists and pairs: NDCG@3, pair accuracy, and within-task AUROC. An unanswered unit counts at chance here; this matters only for Grok 4.7.}
\label{tab:labels}
\centering
\scriptsize
\setlength{\tabcolsep}{4pt}
\begin{tabular}{lrrrrrr}
\toprule
& \multicolumn{2}{c}{Rank five} & \multicolumn{2}{c}{Better of two} & \multicolumn{2}{c}{Score one} \\
\cmidrule(lr){2-3}\cmidrule(lr){4-5}\cmidrule(lr){6-7}
Judge & P & A & P & A & P & A \\
\midrule
\input{tables/tab_labels.tex} 
\bottomrule
\end{tabular}
\end{table}

\paragraph{Who proposed the changes.} In every task one model proposed the ideas, wrote their forecasts, reviewed them, and implemented them; in four tasks the reviewer was a pair of models. GPT-6 Astra did so for \numNAstraItems{} of the \numNExamItems{} AutoResearchExam changes and for no other change; GPT-6.1 Sol and GPT-5.6 Sol proposed the rest, including the other \numNExamNotAstra{} AutoResearchExam changes.

\paragraph{Splits.} Tasks are split by repository family into a development split and a test split. No configuration was tuned on outcomes, so we report results on all changes and give both splits as a robustness check (Table~\ref{tab:splits}). The lessons of Section~\ref{sec:context} are distilled from the development split and tested on the test split. The test split holds 17 of the 47 unrelated lists, 40 of the 144 unrelated pairs, and 8 of the 32 tasks that enter the AUROC; it contains every SOL-ExecBench pair and no open-source pair, so the two splits differ in task source as well as in repository.

\section{Leakage controls and built-on units}
\label{app:leakage}

\paragraph{Source-only diffs.} The complete patches contain tests, measurement scripts, captured logs of the implementer's runs, notes, and binary files. These make up about 95\% of the patch text and can include development measurements. The diffs shown to the judge contain only solution code, and files that solution code loads, such as model weights, appear as one-line placeholders. We scanned the shown diffs for comments that report measured results and found none.

\paragraph{Cross-references.} Later plans sometimes cite earlier changes by identifier, occasionally with their results, so a list or pair never combines two changes when one names the other.

\paragraph{Built-on units.} The released code calls built-on units \emph{follow-up} units and unrelated units \emph{independent} units; some table headers keep those names. We trace each change's starting commit through the chain of accepted changes and record every benchmark idea that was accepted, in any attempt, before the change started. A list or pair is a built-on unit when one member's idea was accepted into the starting code of a member. In total, \numNAncItems{} changes start from code that contains another change of the benchmark. At the code and diff levels a built-on unit would reveal that the earlier change was accepted, and an agent never chooses between a change and its own successor, so results use the unrelated units unless stated otherwise, and built-on pairs are analyzed separately. Table~\ref{tab:sensitivity} reports the headline metrics with and without the built-on units.
At the plan level, \numNSingleIndHigher{} of the twelve judges predict single changes better when the change starts from code that contains no other benchmark change. Only \numSameLists{} lists and \numSamePairs{} pairs have members that share one starting state; Appendix~\ref{app:sources} reports them separately.

\paragraph{Diff swaps.} The diff-swap control replaces each change's diff with the diff of another change from the same task. A naive shuffle often shows a change most of its own code, because successive solutions to the same task share many lines. We therefore require that the substitute diff differs from the change's own diff and that fewer than 20\% of the change's added lines of at least 25 characters appear anywhere in it. Substitutes are assigned by a maximum bipartite matching within each task, so each diff is used at most once. The swap pairs a change's plan with a diff that does not implement it, so the control shows that the answers depend on the content of the diff.

\FloatBarrier
\begingroup\scriptsize\setlength{\tabcolsep}{3pt}
\begin{longtable}{lllrrrr}
\caption{Sensitivity of the headline metrics. ``All units'' includes the built-on lists and pairs; ``Independent'' (the unrelated units) drops them, and for single changes keeps the \numSingleIndN{} changes whose starting code contains no other change of the benchmark. ``No self-citing'' drops units with a change whose text cites an earlier measured attempt of the same idea, and ``No retries'' units with a change whose idea was measured before.}
\label{tab:sensitivity}\\
\toprule
Metric & Judge & Level & All units & Independent & No self-citing & No retries \\
\midrule
\endfirsthead
\toprule
Metric & Judge & Level & All units & Independent & No self-citing & No retries \\
\midrule
\endhead
\bottomrule
\endfoot
\input{tables/tab_sensitivity.tex} 
\end{longtable}
\endgroup

\section{Prompts}
\label{app:prompts}

All judges that generate text receive the prompts below. The system message is \emph{``You are an expert software performance and ML-systems reviewer. You judge proposed code changes for a repository without running them. Base your judgment on the task, the proposal and the code, and answer only with the requested JSON object.''} The user message contains a task block (repository, goal, primary metric and its direction, every metric with its target, constraints, and up to 8,000 characters of task context), the changes, and one of the following instructions.

\begin{scriptsize}
\begin{verbatim}
Rank all 5 ideas by the measured improvement you expect on the primary metric,
best first: the order in which you would implement them. Use the labels I1 to I5,
each exactly once.
Answer with one JSON object:
{"ranking": ["<label>", "<label>", ...], "rationale": "<a few sentences>"}

Which change will improve the primary metric more (or hurt it less) when measured?
Answer with one JSON object:
{"winner": "A" | "B", "p_a_better": <probability 0-1 that A is better>,
 "rationale": "<two or three sentences>"}

Predict the measured outcome of this change on the primary metric, compared with
the unchanged code.
Answer with one JSON object:
{"p_gain": <probability 0-1 that the change improves the primary metric by more than 1%>,
 "p_breaks": <probability 0-1 that the change fails the task's correctness checks>,
 "direction": "gain" | "neutral" | "regression",
 "expected_delta": <expected relative change, positive = better>,
 "rationale": "<two or three sentences>"}
\end{verbatim}
\end{scriptsize}

\paragraph{Levels.} The idea block gives the title, hypothesis, mechanism, derivation, novelty, affected components, and risks. The plan level appends the plan's title, summary, text, kill criteria, and known conflicts. The diff level appends the size of the diff and the diff itself. The code level places a section with the current code between the task block and the ideas. When several changes share a prompt, the character budget of 200,000 is divided by need, so no change is shortened while the prompt fits. In \numTruncShare{} of prompts a long task description was shortened to fit; the same units are shortened at every level and for every judge.

\paragraph{Orderings.} Each list is shown in the orders 01234, 13420, 24103, 32041, and 40312 (indices into a fixed shuffle of the list). These five orders form a Latin square, so each change appears once in each position, and every pair of changes is adjacent exactly twice. Each pair is shown in both orders.

\paragraph{Code context.} The code section contains every source file that any change of the task modified, in its version at the chosen starting commit, ordered by how many of the task's changes modify it, up to 60,000 characters. A file longer than its share is shown in windows of 30 lines around lines that mention an identifier from the ideas in the prompt. Lines that name a candidate identifier or an attempt number, or that assign a number to a result-like key such as a reward or a speedup, are removed. All members of a list or pair are shown the same code: the earliest of the members' starting commits, or the task's original commit when that earliest commit already contains code a member introduced.

\paragraph{The task's history.} In the history arm (Sections~\ref{sec:pairs} and~\ref{sec:context}), a section between the task block and the changes lists every change of the same agent run whose measurement completed before the unit's earliest member was planned, oldest first: the idea's title, the measured change of the primary metric, and whether the change was accepted. Attempts of a member's own idea are left out. Removing the section gives back the core prompt byte for byte.

\section{The judges in detail}
\label{app:judgesdetail}

\paragraph{Proprietary judges.} GPT-6 Astra (\texttt{gpt-6-astra}) and GPT-6.1 Sol (\texttt{gpt-6.1-sol}) ran through the OpenAI Responses API with high reasoning effort, a limit of 16,000 output tokens, and no tools. Claude Opus 5.5 (\texttt{claude-opus-5-5}), Claude Sonnet 5.5 (\texttt{claude-sonnet-5-5}), Grok 4.7 (\texttt{grok-4.7}), and Gemini 3.7 Flash (\texttt{gemini-3.7-flash}) ran through a model gateway that speaks the OpenAI chat-completions protocol, with a limit of 32,768 output tokens, streaming, the provider's default temperature, and no tools. Claude Sonnet 5.5, Grok 4.7, and Gemini 3.7 Flash ran with \texttt{reasoning\_effort} set to high, and Claude Opus 5.5 with Anthropic's equivalent parameter, \texttt{output\_config.effort}, set to high. The model name returned with every answer matches the requested model.

\paragraph{Open-weights judges served by Together AI.} Kimi K3.1 Pro (\texttt{moonshotai/Kimi-K3.1-Pro}), Beam 1.0 (\texttt{reflection/Beam-1.0-501B-A23B}), and DeepSeek V4.1 Flash (\texttt{deepseek-ai/DeepSeek-V4.1-Flash-1017}) ran through Together AI's chat-completions endpoint with \texttt{reasoning\_effort} set to high, a limit of 32,768 output tokens, streaming, and the provider's default temperature.

\paragraph{Settings.} For every judge served through the gateway or Together AI, a smoke test on three unscored single-change prompts tried a fixed sequence of settings (output limit, reasoning parameter, streaming) and kept the first under which all three answers completed and parsed. The kept settings are those given above. Each list ordering and pair order was asked once and each single change three times; an answer that did not parse was retried twice. A pilot of 622 calls on a deterministic selection of units checked that answers could be parsed and set the output limits; it was not scored.

\paragraph{Grok 4.7's unanswered prompts.} On many prompts, Grok 4.7 writes a sentence such as ``I'll review the task contract and the current code before judging'' and ends its turn without an answer, as if it expected tools, and does so again on every retry. Table~\ref{tab:coverage} gives the share of prompts and of units without an answer at each level; it is highest for single changes at the idea level, and at the plan level it is \numGrokMissPlanSingle{} of single-change prompts and \numGrokMissPlanPairs{} of pair prompts. Every other judge left at most \numOtherMissMax{} of any configuration's prompts unanswered. Score tables report scores on answered units; the significance tests and the paired comparisons count an unanswered unit at chance, so Grok 4.7's scores differ between tables, by up to 0.01 at the plan level and by more at the idea level, where most of its unanswered prompts occur. Its paired differences that involve the idea level (Tables~\ref{tab:contrasts} and~\ref{tab:vs_astra}) therefore include the effect of this imputation.

\begin{table}[h]
\caption{Grok 4.7's unanswered prompts and units (a unit is unanswered when none of its prompts was answered), on the units of the paper.}
\label{tab:coverage}
\centering
\footnotesize
\setlength{\tabcolsep}{4pt}
\begin{tabular}{lrrrr}
\toprule
Format & Idea & Code & Plan & Diff \\
\midrule
\input{tables/tab_coverage.tex} 
\bottomrule
\end{tabular}
\end{table}

\paragraph{Open-weights judges served locally.} JEV-27B System 2, JEV-27B System 1, and Clef-Flash ran on up to eight H200 GPUs (Table~\ref{tab:judges_setup}). JEV-27B System 2 answers the prompts above and is parsed and sampled like the API judges; its token cap is 32,768 because its thinking reached 15,695 tokens in a smoke test. The decision models receive the user prompt without its output instructions and answer the typed questions of Table~\ref{tab:questions}. JEV-27B System 1 reads its decision head through bf16 logits, so its probabilities take repeated values, and ties count as half in every metric. Each decision model answers each prompt once, since its forward pass is deterministic; to rank a list it is asked again after each pick, with the picked idea removed from the options. Ranking each list by the probabilities of the first choice instead of by successive picks changes NDCG@3 by at most \numAFFirstMaxAbs{} at any level.

\begin{table}[h]
\caption{The locally served open-weights judges and their settings.}
\label{tab:judges_setup}
\centering
\footnotesize
\setlength{\tabcolsep}{4pt}
\begin{tabular}{p{2.6cm}p{3.3cm}p{5.6cm}}
\toprule
Judge & Weights (revision) & Mode and settings \\
\midrule
JEV-27B System 1 & \texttt{autotrust/\allowbreak JEV-27B} (\texttt{14b42526}) & Decision head through its LoRA module in vLLM 0.32.0, bf16; one output token restricted to the option tokens, with the head's bias and temperature applied as in the model card \\
JEV-27B System 2 & same weights & Unmodified Qwen3.8-27B with thinking, in vLLM 0.32.0, bf16; temperature 0.6, top-p 0.95, top-k 20, at most 32,768 new tokens, one seed per call \\
Clef-Flash & \texttt{Cloudflare/\allowbreak clef-flash} (\texttt{f0b7d3cd}) & Joint schema head through the release code with transformers 5.10.2; inputs up to 131,072 tokens \\
\bottomrule
\end{tabular}
\end{table}

\begin{table}[h]
\caption{Typed questions for the decision models. The option texts give each change's label and title.}
\label{tab:questions}
\centering
\footnotesize
\setlength{\tabcolsep}{4pt}
\begin{tabular}{p{1.9cm}p{6.9cm}p{2.7cm}}
\toprule
Format & Questions & Answer \\
\midrule
Single change & Yes/no: ``Will this change improve the primary metric by more than 1\% when it is measured against the unchanged code?'' Yes/no: ``Will this change fail the task's correctness checks?'' Choice among a gain above 1\%, a change within 1\%, and a regression beyond 1\% & $p_{\mathrm{gain}}$, $p_{\mathrm{breaks}}$, direction \\
Two changes & Choice between ``Change A: <title>'' and ``Change B: <title>'': ``Which change will improve the primary metric more (or hurt it less) when measured?'' & $P(\text{A better})$ \\
Five ideas & Choice among ``I$k$: <title>'': ``Which of these ideas will give the largest measured improvement on the primary metric, and so should be implemented first?'' The pick is removed and the choice repeated until one idea remains & ranking \\
\bottomrule
\end{tabular}
\end{table}

\begin{table}[h]
\caption{Calls, answers, parse rates, and tokens of every judge over the 18 configurations of the core study: lists, pairs, and single changes at four levels, pairs with a broken change and the pairwise round robin at three levels. ``Answers'' is the number of answers requested (units times orderings or samples), ``Parsed'' the share of them that parsed, and calls exceed answers where answers were asked again. Decision models report no output tokens.}
\label{tab:cost}
\centering
\footnotesize
\setlength{\tabcolsep}{5pt}
\begin{tabular}{lrrrrr}
\toprule
Judge & Calls & Answers & Parsed & Input tokens & Output tokens \\
\midrule
\input{tables/tab_cost.tex} 
\bottomrule
\end{tabular}
\end{table}

\section{Metric definitions}
\label{app:metrics}

\paragraph{Lists.} NDCG@3 uses gain $2^{g}-1$ for grade $g$ and the logarithmic discount $1/\log_2(r+1)$ at rank $r$ \citep{jarvelin2002ndcg}. The chance-normalized version subtracts the exact mean over all 120 orderings of the list and divides by one minus that mean. Pairwise accuracy within a list is the fraction of pairs of members with different measured changes that the ranking orders correctly. Kendall's $\tau_b$ \citep{kendall1945ties} is reported for comparison with ranking work. Top-1 gain is the fraction of lists whose first-ranked change is a gain. Regret@1 is the gap between the best change's value and the first-ranked change's value, divided by the range of values in the list.

\paragraph{Pairs.} Let $p_0$ be the probability that the first change is better when change $i$ is shown first, and $p_1$ the same probability when change $j$ is shown first. The order-averaged probability that $i$ is better is $s_{ij} = \tfrac{1}{2}(p_0 + 1 - p_1)$; a pair counts as correct when $s_{ij}$ favors the better change and as half correct when $s_{ij} = 1/2$. When a response gives no probability, its stated winner is read as probability 1 or 0. The agent's signals score a pair by comparing the two changes' values, with a tie counting as half. Rankings from pairwise answers use the Copeland score, the number of other members a change beats, with ties broken by the sum of $s_{ij}$.

\paragraph{Single changes.} Within-task AUROC is the AUROC of the predicted probability of a gain, computed within each task that has both gains and non-gains (\numNAucTasks{} tasks), and averaged over tasks. We also report the Brier score, the expected calibration error over ten equal-width bins, and the mean predicted probability minus the observed gain rate. When we rank changes by single-change scores, ties are broken in every possible order and the metric is averaged over these orders.

\paragraph{Intervals.} All intervals are 95\% percentile intervals from task-cluster bootstrap resamples \citep{field2007bootstrapping} (2,000 for a single score and 10,000 for a paired comparison): tasks are drawn with replacement and every unit of a drawn task is kept. Paired differences resample the per-unit differences in the same way. A subset with fewer than five tasks gets no interval. The interval for the judge with tools resamples changes, and its flag counts get exact binomial intervals.

\paragraph{Aggregation.} A single change is asked three times, and its score is the mean probability over the samples that parsed. A change with no parsed sample has no score: score tables drop it, and paired comparisons and tests count it as 0.5. A list is shown in five orderings, and its ranking is the order of the members' mean position over the orderings that parsed; a member missing from a parsed ranking counts at the worst position, and a list with no parsed ordering is scored at the exact random expectation. A pair is shown in both orders; with one order answered, $s_{ij}$ is that order's probability, and a pair with no answer counts as 0.5. A panel averages the members that answered.

\paragraph{Tests.} Each test of Appendix~\ref{app:prereg} has two one-sided $p$-values. Against chance, $p = (1 + \#\{\text{null} \ge \text{observed}\})/(n+1)$ over $n = 10{,}000$ null draws: for lists and pairs the null is a consistent random judge that gives every change one uniform random score, and for single changes a permutation of the gain labels within each task. Against the agent's forecast, $p$ is the share of 10,000 task-cluster bootstrap resamples whose mean paired difference (judge minus forecast, per list, pair, or task) is at most zero. The $p$-value of the test is the larger of the two. \emph{Position consistency} is the share of pairs answered in both presentation orders in which the judge's stated winner is the same change in both.

\paragraph{Clustering.} Intervals that resample the \numFitFamilies{} repository families instead of the tasks are close to the task-cluster intervals: \numFamBootPTPlanOpusCI{} against \numHThreeCIOpus{} for the plan-level AUROC of Claude Opus 5.5, and \numFamBootPWDiffAstraCI{} against \numIPAstraDiffCI{} for GPT-6 Astra's accuracy on unrelated pairs with the diff. Leaving out any single family moves plan-level AUROC by at most 0.02, accuracy on unrelated pairs by at most 0.07, and accuracy on built-on pairs by at most 0.08, and reverses no conclusion.

\section{Sensitivity to the label and the unit set}
\label{app:prereg}

\paragraph{Analysis choices.} The main results rest on two choices: gains are defined by the 1\% threshold and not by the agent's acceptance decisions (Section~\ref{sec:labels}), and pairwise and listwise analyses are restricted to unrelated changes (Section~\ref{sec:units}). When we rescore the same predictions using acceptance-based labels and including all units (Table~\ref{tab:bridge}), plan-level AUROC ranges from \numHThreeMin{} to \numHThreeMax{}, against \numGTThreeMin{} to \numGTThreeMax{} under our primary definition, and remains above 0.5 for every judge. However, no judge significantly outperforms the agent's reviewer forecast (\numHThreeOpusSelf{}) in the pointwise setting, while two do in the listwise setting. Thus, whether judges outperform the agent's own forecasts depends in part on how gains are defined. Under our primary outcome definition, the comparison is robust to other improvement thresholds: Claude Opus 5.5 and JEV-27B System 2 outperform the reviewer forecast at thresholds of 0.5\%, 2\%, and 5\%, with paired confidence intervals for the differences excluding zero. Similarly, under a stricter definition that requires a gain to satisfy all acceptance criteria specified in its plan, four judges outperform the forecast (Appendix~\ref{app:data}).

The main analysis uses the outcome label of Appendix~\ref{app:data} and the unrelated lists and pairs. Table~\ref{tab:bridge} repeats the plan-level comparisons under an acceptance-based label and on all units. Under the acceptance-based label, a change is a gain when the agent accepted it or it improved the metric by more than 1\%, a regression below $-1\%$, and neutral otherwise; lists are graded 3 for an accepted change, 2 for an unaccepted gain, 1 for neutral, and 0 otherwise. A judge is marked when it exceeds both chance and the agent's reviewer forecast: the $p$-value is the larger of the two one-sided $p$-values, an intersection--union test \citep{berger1982iut}, with the Holm correction \citep{holm1979simple} applied within each group of judges that was evaluated together (the two GPT judges; the four other proprietary judges; the three judges served by Together AI; the three locally served judges). An unanswered unit counts at chance.

With the twelve judges of a format as one family instead of the four groups, the same two single-change tests hold under the outcome label on the unrelated units (adjusted $p = \numOneFamPTOpusHolmTwelve{}$ for Claude Opus 5.5 and \numOneFamPTJevTwoHolmTwelve{} for JEV-27B System 2). Under the acceptance-based label on all units, the two list tests hold as well (\numOneFamLWAstraHolmTwelveReg{} and \numOneFamLWOpusHolmTwelveReg{}). No pair test reaches an adjusted $p$ below 0.05 under either correction, so the position-consistency criterion (Appendix~\ref{app:metrics}) never decides a mark; on the unrelated pairs, position consistency ranges from \numPosConsJevOnePlan{} to \numPosConsOpusPlan{} from the plan and from \numPosConsGeminiDiff{} to \numPosConsOpusDiff{} with the diff.

The conclusions depend on the label. Under the acceptance-based label on all units, two judges are marked for ranking five (GPT-6 Astra and Claude Opus 5.5) and none for choosing the better of two or scoring one change. Under the outcome label, on all units and on the unrelated units, two judges are marked for scoring one change (Claude Opus 5.5 and JEV-27B System 2) and none for the other two formats. The acceptance-based label mixes each plan's own acceptance bar into the outcome, which is why the paper reports the outcome label.

\begin{table}[h]
\caption{Sensitivity of the plan-level comparisons to the label and the unit set: the acceptance-based label on all units (Acc.), the outcome label on all units (All), and the outcome label on the unrelated units (Unrel.). Bold: the judge exceeds both chance and the agent's reviewer forecast (Holm-adjusted $p < 0.05$ and, for the better of two, position consistency of at least 0.8).}
\label{tab:bridge}
\centering
\scriptsize
\setlength{\tabcolsep}{3pt}
\begin{tabular}{lrrrrrrrrr}
\toprule
& \multicolumn{3}{c}{Rank five} & \multicolumn{3}{c}{Better of two} & \multicolumn{3}{c}{Score one} \\
\cmidrule(lr){2-4}\cmidrule(lr){5-7}\cmidrule(lr){8-10}
Judge & Acc. & All & Unrel. & Acc. & All & Unrel. & Acc. & All & Unrel. \\
\midrule
\input{tables/tab_bridge.tex} 
\bottomrule
\end{tabular}
\end{table}

\section{Results at every level}
\label{app:levels}

\begin{table}[h]
\caption{\textbf{Plan-level results for all judges and for the agent's in-loop forecasts.} Pointwise: within-task AUROC. Pairwise: accuracy on gain--regression pairs, for unrelated pairs from the plan and with the implemented diff, and for built-on pairs from the plan. Chance is 0.5. Brackets give 95\% task-cluster bootstrap intervals; bold marks the best judge in each column. The in-loop forecasts were produced from the idea.}
\label{tab:main}
\centering
\footnotesize
\setlength{\tabcolsep}{4pt}
\begin{tabular}{lllll}
\toprule
& Pointwise & \multicolumn{2}{c}{Pairwise accuracy, unrelated} & Pairwise, built-on \\
\cmidrule(lr){3-4}
Judge & AUROC (plan) & plan & plan + diff & plan \\
\midrule
\input{tables/tab_main.tex} 
\bottomrule
\end{tabular}
\end{table}

Table~\ref{tab:main} gives the plan-level results of all judges and of the agent's in-loop forecasts with their intervals (the values shown in Figure~\ref{fig:teaser}). Table~\ref{tab:levels} gives every judge's score at every level, Table~\ref{tab:contrasts} the paired differences between levels, and Table~\ref{tab:vs_astra} each judge against GPT-6 Astra on identical units, all on the unrelated lists and pairs.

\begin{table}[h]
\caption{Every judge at every level: NDCG@3 on the \numNIndLists{} unrelated lists, accuracy on the \numIndPairs{} unrelated gain-vs-regression pairs, and within-task AUROC. Scores are on answered units; this matters only for Grok 4.7.}
\label{tab:levels}
\centering
\footnotesize
\setlength{\tabcolsep}{4pt}
\begin{tabular}{llrrrr}
\toprule
Format & Judge & Idea & Code & Plan & Diff \\
\midrule
\input{tables/tab_levels.tex} 
\bottomrule
\end{tabular}
\end{table}

\begin{table}[h]
\caption{Paired differences between levels of information on the unrelated lists and pairs, with 95\% task-cluster bootstrap intervals. Bold differences have intervals that exclude zero.}
\label{tab:contrasts}
\centering
\scriptsize
\setlength{\tabcolsep}{2.2pt}
\begin{tabular}{llcccc}
\toprule
Format (metric) & Judge & Plan $-$ idea & Code $-$ idea & Diff $-$ plan & Diff $-$ code \\
\midrule
\input{tables/tab_contrasts.tex} 
\bottomrule
\end{tabular}
\end{table}

\begin{table}[h]
\caption{Each judge except GPT-6.1 Sol minus GPT-6 Astra, paired on identical units, with 95\% task-cluster bootstrap intervals. Bold marks intervals that exclude zero.}
\label{tab:vs_astra}
\centering
\scriptsize
\setlength{\tabcolsep}{3pt}
\begin{tabular}{lllll}
\toprule
Format & Judge & Idea & Plan & Diff \\
\midrule
\input{tables/tab_vs_astra.tex} 
\bottomrule
\end{tabular}
\end{table}

\section{The diff-swap control}
\label{app:shuffled}

For the GPT judges, the diff-swap arm repeats the diff-level prompts with each change's diff replaced by a substitute (Appendix~\ref{app:leakage}) and its own idea and plan kept. A substitute exists for \numGTShufDonors{} changes; the control covers \numGTShufLists{} lists, \numGTShufPairs{} pairs, and \numGTShufItems{} single changes. Table~\ref{tab:shuffled_gt} compares the answers with the own diff, with the substitute, and with the plan alone. ``Tracks shown'' scores the swapped-diff answers against the outcomes of the substitute diffs: the judges' answers follow the diff they are shown. Swapped pair accuracy falls below chance because the substitution is not symmetric within a pair. A substitute is never the change's own diff, so the gain member draws from a pool that lacks its own gain and contains the regression member's diff, while the regression member draws from a pool that lacks its own regression and contains the gain member's diff. The gain member's substitute is therefore worse on average, and a judge that follows the shown diff reverses its choice.
For single changes the units are tasks.  For GPT-6 Astra, pairwise accuracy drops from \numGTShufRealPWAstra{} to \numGTShufPWAstra{} (Holm-adjusted $p = \numGTShufHolmPWAstra{}$), below its plan-level accuracy, and pointwise AUROC falls from \numGTShufRealPTAstra{} to \numGTShufPTAstra{}. Because the swap also creates a mismatch between the plan and the implementation, these results show that diff content influences predictions, but not how much of the gain from the true diff reflects sound reasoning about the code.

\begin{table}[h]
\caption{The diff-swap control on unrelated units. ``Own'', ``Swapped'', and ``Plan'' give the score with the change's own diff, with another change's diff, and with the plan alone; the difference is own minus swapped, Holm-corrected over the six rows, and ``Supported'' marks a Holm-adjusted $p$ below 0.05.}
\label{tab:shuffled_gt}
\centering
\scriptsize
\setlength{\tabcolsep}{2pt}
\begin{tabular}{llrrrrlrlr}
\toprule
Format (metric) & Judge & Units & Own & Swapped & Plan & Difference & $p$ Holm & Supported & Tracks shown \\
\midrule
\input{tables/tab_shuffled_gt.tex} 
\bottomrule
\end{tabular}
\end{table}

\section{Formats}
\label{app:formats}

A ranking of five candidates can come from one listwise prompt, from a judge's answers to all ten pairs of the list (a round robin of twenty calls), or from sorting its single-change scores. Table~\ref{tab:format} gives the ranking score of each, Table~\ref{tab:format_paired} the paired differences from one listwise prompt, and Table~\ref{tab:position} the position effects in listwise prompts. The formats do not ask for the same quantity: the single-change score is a probability of exceeding the threshold, whereas the pairwise and listwise prompts ask which change improves the metric more. Differences between the columns therefore reflect the target as well as the format.

\begin{table}[h]
\caption{NDCG@3 on five-idea lists by the way the ranking is obtained. ``Listwise'' aggregates the listwise answers over five orderings, and ``One call'' is the mean over single orderings. ``Pairwise'' aggregates the answers to all ten pairs of a list by Copeland score, and ``Sorted'' sorts the single-change scores. All on the unrelated lists, scored on answered units. Bold marks each judge's best format at the plan level.}
\label{tab:format}
\centering
\footnotesize
\setlength{\tabcolsep}{4pt}
\begin{tabular}{lrrrrrrr}
\toprule
& \multicolumn{4}{c}{Idea + plan} & \multicolumn{3}{c}{Plan + diff} \\
\cmidrule(lr){2-5}\cmidrule(lr){6-8}
Judge & Listwise & One call & Pairwise & Sorted & Listwise & Pairwise & Sorted \\
\midrule
\input{tables/tab_format.tex} 
\bottomrule
\end{tabular}
\end{table}

\begin{table}[h]
\caption{Paired format comparisons: differences from one listwise prompt, with 95\% task-cluster bootstrap intervals; bold marks intervals that exclude zero. A list a judge did not answer counts at chance here.}
\label{tab:format_paired}
\centering
\scriptsize
\setlength{\tabcolsep}{3pt}
\begin{tabular}{llrrrll}
\toprule
Level & Judge & Listwise & Pairwise & Sorted & Pairwise $-$ listwise & Sorted $-$ listwise \\
\midrule
\input{tables/tab_format_paired.tex} 
\bottomrule
\end{tabular}
\end{table}

\begin{table}[h]
\caption{Position effects in listwise ranking: mean rank given to the change shown in each position (3.00 is unbiased) and the share of first picks in that position (20\% is unbiased).}
\label{tab:position}
\centering
\scriptsize
\setlength{\tabcolsep}{3pt}
\begin{tabular}{llccccc}
\toprule
Judge & Level & Position 1 & Position 2 & Position 3 & Position 4 & Position 5 \\
\midrule
\input{tables/tab_position.tex} 
\bottomrule
\end{tabular}
\end{table}

\section{Task sources, splits, and shared starting code}
\label{app:sources}

\paragraph{Shared starting code.} A starting state is a checkpoint commit together with the content of its base patch. Of the lists, \numSameLists{} (from \numSameListTasks{} tasks) have five members with one starting state, and \numSamePairs{} of the gain-vs-regression pairs (from \numSamePairTasks{} tasks) have two. These units ask the question an agent faces when it chooses what to try next on one code base (Table~\ref{tab:samestart_full}). The intervals in that table are for the difference from the agent's forecast; Table~\ref{tab:decision} gives the pair accuracies with intervals against chance, together with the later-planned rule.

\begin{table}[h]
\caption{\textbf{Pair accuracy on decision-relevant subsets of the unrelated gain--regression pairs:} members that share a starting state (\numDecStatePairs{} pairs), that were proposed in the same batch (\numDecBatchPairs{}), or both (\numDecBothPairs{}). Brackets give 95\% task-cluster bootstrap intervals. The agent's forecasts were made from the idea; the last row always selects the later-planned change.}
\label{tab:decision}
\centering
\scriptsize
\setlength{\tabcolsep}{2pt}
\resizebox{\linewidth}{!}{%
\begin{tabular}{lllllll}
\toprule
& \multicolumn{2}{c}{Same starting code} & \multicolumn{2}{c}{Same batch} & \multicolumn{2}{c}{Both} \\
\cmidrule(lr){2-3}\cmidrule(lr){4-5}\cmidrule(lr){6-7}
Predictor & plan & plan + diff & plan & plan + diff & plan & plan + diff \\
\midrule
\input{tables/tab_decision_subsets.tex} 
\bottomrule
\end{tabular}}
\end{table}

\paragraph{All pairs within lists.} The \numRRLists{} unrelated lists contain 470 pairs of members, \numRRPairs{} of them with different measured changes. A judge's answers to these pairs give its accuracy when the two changes may differ by any amount. From the plan it is \numRRAccAstraPlan{} \numRRAccAstraPlanCI{}, \numRRAccSolPlan{} \numRRAccSolPlanCI{}, and \numRRAccOpusPlan{} \numRRAccOpusPlanCI{} for GPT-6 Astra, GPT-6.1 Sol, and Claude Opus 5.5; with the diff it is \numRRAccAstraDiff{} \numRRAccAstraDiffCI{}, \numRRAccSolDiff{} \numRRAccSolDiffCI{}, and \numRRAccOpusDiff{} \numRRAccOpusDiffCI{}. These pairs include near-ties, which is one reason why they are harder than the gain-vs-regression pairs.

\paragraph{Task sources.} Table~\ref{tab:bysource} gives the plan-level results for each task source and their mean with the three sources weighted equally, resampling tasks within each source; the SOL-ExecBench rows rest on few tasks. Table~\ref{tab:splits} gives the development and test splits, and Table~\ref{tab:proposer} splits the changes by the model that proposed them.

\begin{table}[h]
\caption{Lists and pairs whose members share one starting state. The reference columns use all unrelated lists and pairs; an unanswered unit counts at chance.}
\label{tab:samestart_full}
\centering
\scriptsize
\setlength{\tabcolsep}{3pt}
\begin{tabular}{lllrrlrr}
\toprule
& & & \multicolumn{3}{c}{Same starting state} & \multicolumn{2}{c}{All unrelated} \\
\cmidrule(lr){4-6}\cmidrule(lr){7-8}
Format & Level & Judge & Judge & Forecast & Judge $-$ forecast & Judge & Forecast \\
\midrule
\input{tables/tab_samestart.tex} 
\bottomrule
\end{tabular}
\end{table}

\begin{table}[h]
\caption{Plan-level results on the unrelated lists and pairs by task source (judge / agent's reviewer forecast) and the judge-minus-forecast difference with the three sources weighted equally, with a 95\% interval that resamples tasks within each source.}
\label{tab:bysource}
\centering
\scriptsize
\setlength{\tabcolsep}{3pt}
\begin{tabular}{llrrrl}
\toprule
Format & Judge & AutoResearchExam & Open-source & SOL-ExecBench & Equal weights \\
\midrule
\input{tables/tab_bysource.tex} 
\bottomrule
\end{tabular}
\end{table}

\FloatBarrier
\begingroup\scriptsize\setlength{\tabcolsep}{3pt}
\begin{longtable}{lllcc}
\caption{Headline metrics on the development and test splits, at the idea and plan levels, on the unrelated lists and pairs.}
\label{tab:splits}\\
\toprule
Metric & Judge & Level & Development split & Test split \\
\midrule
\endfirsthead
\toprule
Metric & Judge & Level & Development split & Test split \\
\midrule
\endhead
\bottomrule
\endfoot
\input{tables/tab_splits.tex} 
\end{longtable}
\endgroup

\begin{table}[h]
\caption{Skill by the model family that proposed the changes. AUROC is within-task AUROC; NDCG is NDCG@3. GPT-6 Astra proposed only AutoResearchExam changes, so the split nearly coincides with the task source.}
\label{tab:proposer}
\centering
\scriptsize
\setlength{\tabcolsep}{3pt}
\begin{tabular}{llcccc}
\toprule
& & \multicolumn{2}{c}{Proposed by GPT-6 Astra} & \multicolumn{2}{c}{Proposed by GPT-5.6 or GPT-6.1 Sol} \\
\cmidrule(lr){3-4}\cmidrule(lr){5-6}
Judge & Level & AUROC & NDCG & AUROC & NDCG \\
\midrule
\input{tables/tab_proposer.tex} 
\bottomrule
\end{tabular}
\end{table}

\section{Planning order}
\label{app:order}

Each change has a planning time, when its attempt was created, and a proposal time, when its idea was written (Appendix~\ref{app:prompts}). The agent improves as it goes: in \numOrdGainLater{} of the \numOrdPairs{} unrelated pairs the gain was planned after the regression, so a rule that always picks the later-planned change scores \numOrdLaterWins{} \numOrdLaterWinsCI{}.  This rule is only a diagnostic: it relies on planning times and gives no guidance on which of two candidates an agent should plan first. No judge sees when a change was planned, but most lean toward the later one: the judges pick it in \numPickLaterMin{} to \numPickLaterMax{} of unrelated pairs and in \numPickLaterBuiltMin{} to \numPickLaterBuiltMax{} of built-on pairs. The agent's own scores fall over a run (Appendix~\ref{app:history}), so its reviewer forecast is right on \numOrdRevEarlier{} of the pairs whose gain came first but only \numOrdRevLater{} of the others. Table~\ref{tab:order} gives each judge's accuracy by planning order, the balanced accuracy (the mean of the accuracy on the \numOrdGainLater{} pairs whose gain was planned later and the accuracy on the \numOrdGainEarlier{} pairs whose gain was planned earlier), and the accuracy on the \numOrdBatchPairs{} pairs whose two changes were proposed in the same batch, the choice an agent faces when it decides what to build next. Table~\ref{tab:order_paired} gives the paired difference between the balanced and the unweighted accuracy. Its interval includes zero for every judge at the plan level (GPT-6 Astra: \numOrdDiffAstraPlan{} \numOrdDiffAstraPlanCI{}; Claude Opus 5.5: \numOrdDiffOpusPlan{} \numOrdDiffOpusPlanCI{}) and for all but JEV-27B System 2 with the diff (\numOrdDiffJevTwoDiff{} \numOrdDiffJevTwoDiffCI{}), so planning order does not account for the judges' accuracy. The agent's reviewer forecast is the one predictor that moves, from \numGTTwoSelf{} to \numOrdBalSelf{} (\numOrdDiffSelf{} \numOrdDiffSelfCI{}); its stated confidence does not (\numOrdDiffConf{} \numOrdDiffConfCI{}). Every judge picks the later change more often on built-on pairs than on unrelated ones.

\begin{table}[h]
\caption{Planning order on the unrelated pairs: accuracy on all pairs, with the two orders weighted equally, and their paired difference with a 95\% task-cluster bootstrap interval (bold: excludes zero); accuracy on the pairs whose gain was planned later (\numOrdNGainLater{}) and earlier (\numOrdNGainEarlier{}); and the share of pairs in which the later-planned change is picked, on unrelated and on built-on pairs.}
\label{tab:order_paired}
\centering
\scriptsize
\setlength{\tabcolsep}{3pt}
\begin{tabular}{llrrlrrrr}
\toprule
& & & & & \multicolumn{2}{c}{Gain planned} & \multicolumn{2}{c}{Picks later} \\
\cmidrule(lr){6-7}\cmidrule(lr){8-9}
Predictor & Level & All & Balanced & Balanced $-$ all & later & earlier & unrelated & built on \\
\midrule
\input{tables/tab_order_paired.tex} 
\bottomrule
\end{tabular}
\end{table}

\begin{table}[h]
\caption{Pair accuracy on the unrelated pairs by planning order: pairs whose gain was planned after the regression (\numOrdGainLater{}) or before it (\numOrdGainEarlier{}), the balanced mean of the two, and the \numOrdBatchPairs{} pairs whose changes were proposed together. Brackets: 95\% task-cluster bootstrap intervals; an unanswered unit counts at chance.}
\label{tab:order}
\centering
\scriptsize
\setlength{\tabcolsep}{2pt}
\begin{tabular}{lrrrllll}
\toprule
& \multicolumn{5}{c}{From the plan} & \multicolumn{2}{c}{With the diff} \\
\cmidrule(lr){2-6}\cmidrule(lr){7-8}
Judge & All & Gain later & Gain earlier & Balanced & Same batch & Balanced & Same batch \\
\midrule
\input{tables/tab_order.tex} 
\bottomrule
\end{tabular}
\end{table}

\section{Sibling sets: selection among candidates proposed together}
\label{app:sibling}

The pairs and lists of \bench{} are observational: the two changes of a pair can start from different code, and the later-planned change tends to be the gain (Appendix~\ref{app:order}). To test selection without these two properties, we collected \emph{sibling sets}. A sibling set is one generation of the agent's search: several ideas proposed together from one frozen starting code, all planned before any of them is built, and each measured against that starting code. This is the choice that a judge inside the agent's loop would face.

\paragraph{Collection.} In December 2026 we ran the agent in a sibling-batch mode on ten tasks, five from AutoResearchExam and five open-source performance tasks, with GPT-6.2 Sol as the agent's model, which is not among the judges. Each generation admitted five to eight ideas, and each task ran for up to 12 generations or 48 hours. The runs produced 75 sets with 401 ideas, of which 221 reached a result, measured or broken; most of the others did not pass the agent's plan review or ended in an inconclusive run (Table~\ref{tab:sibling_data}). The first set of each AutoResearchExam task starts from an empty deliverable and enters no unit. Outside these five sets, the label of Section~\ref{sec:labels} gives 58 gains, 105 neutral changes, 26 regressions, and 15 broken changes. In all 66 sets whose timestamps allow the check, every plan was finished before any member was built.

\begin{table}[h]
\caption{Sibling sets by task. ``With a result'' counts ideas that were measured or broken, and gains use the 1\% threshold against the starting code of the set.}
\label{tab:sibling_data}
\centering
\footnotesize
\setlength{\tabcolsep}{5pt}
\resizebox{\linewidth}{!}{%
\begin{tabular}{lrrrrrr}
\toprule
Task & Sets & Ideas & With a result & Gains & Pairs & Lists \\
\midrule
\multicolumn{7}{l}{\emph{AutoResearchExam}} \\
\texttt{hicard-latent-encoder} & 6 & 30 & 21 & 2 & 0 & 2 \\
\texttt{budgeted-covtype-dual-market-open} & 12 & 60 & 48 & 2 & 14 & 9 \\
\texttt{causalrivers-heldout-station-graph-auroc} & 10 & 50 & 31 & 3 & 3 & 2 \\
\texttt{shortest-valid-ci-l2-ece} & 8 & 40 & 19 & 3 & 0 & 4 \\
\texttt{cpu-llm-decode-throughput} & 6 & 30 & 25 & 6 & 13 & 5 \\
\midrule
\multicolumn{7}{l}{\emph{Open source}} \\
\texttt{arrow-rs-take} & 3 & 18 & 6 & 5 & 6 & 0 \\
\texttt{usearch-hnsw} & 6 & 34 & 19 & 12 & 23 & 4 \\
\texttt{mlpack-neighbors} & 3 & 17 & 11 & 7 & 11 & 3 \\
\texttt{pandas-axis1} & 9 & 70 & 12 & 9 & 10 & 2 \\
\texttt{river-hotpath} & 12 & 52 & 29 & 9 & 26 & 7 \\
\midrule
All & 75 & 401 & 221 & 58 & 106 & 38 \\
\bottomrule
\end{tabular}}
\end{table}

\paragraph{Units.} A pair consists of two measured members of one set whose effects differ by at least two percentage points of relative change, or by 0.02 in the metric's own units when a member has no relative change; the better member is the one with the larger change in the task's direction. There are 106 such pairs, from 31 sets in 8 tasks: 32 contrast a gain with a neutral change, 31 two gains, 22 a gain with a regression, 19 a neutral change with a regression, and 2 two regressions. A list contains every member of a set that has a result, provided that there are at least three and that they span at least two grades (Appendix~\ref{app:data}); there are 38 lists of three to five members. Single changes are the 189 measured members, scored by the AUROC for gains against non-gains within each of the 24 sets that contain both. Prompts, presentation orders, and scoring are those of the main study.

\begin{table}[h]
\caption{Results on sibling sets: accuracy on the 106 sibling pairs and within-set AUROC for single changes, from the plan and with the implemented diff. Chance is 0.5. Brackets give 95\% task-cluster bootstrap intervals; bold marks the best judge in each column. The last five rows do not use the plan: the agent's forecast, confidence, and order were produced from the idea, and the two rules use planning times and the size of the diff.}
\label{tab:sibling}
\centering
\footnotesize
\setlength{\tabcolsep}{5pt}
\begin{tabular}{lllll}
\toprule
& \multicolumn{2}{c}{Pair accuracy} & \multicolumn{2}{c}{Single changes, AUROC} \\
\cmidrule(lr){2-3}\cmidrule(lr){4-5}
Predictor & plan & plan + diff & plan & plan + diff \\
\midrule
GPT-6 Astra & 0.693 {\scriptsize [0.64, 0.76]} & 0.712 & 0.740 {\scriptsize [0.62, 0.83]} & 0.736 \\
GPT-6.1 Sol & 0.660 {\scriptsize [0.58, 0.73]} & 0.722 & 0.747 {\scriptsize [0.62, 0.87]} & 0.774 \\
\midrule
Claude Opus 5.5 & \textbf{0.736} {\scriptsize [0.65, 0.81]} & \textbf{0.750} & 0.740 {\scriptsize [0.59, 0.84]} & 0.750 \\
Claude Sonnet 5.5 & 0.651 {\scriptsize [0.55, 0.75]} & 0.745 & 0.700 {\scriptsize [0.55, 0.82]} & 0.681 \\
Grok 4.7 & 0.627 {\scriptsize [0.51, 0.73]} & 0.599 & 0.663 {\scriptsize [0.48, 0.80]} & 0.807 \\
Gemini 3.7 Flash & 0.712 {\scriptsize [0.64, 0.76]} & 0.693 & 0.741 {\scriptsize [0.57, 0.90]} & 0.681 \\
\midrule
Kimi K3.1 Pro & 0.660 {\scriptsize [0.58, 0.74]} & 0.651 & 0.694 {\scriptsize [0.59, 0.81]} & 0.781 \\
Beam 1.0 & 0.656 {\scriptsize [0.58, 0.74]} & 0.703 & \textbf{0.750} {\scriptsize [0.62, 0.84]} & 0.727 \\
DeepSeek V4.1 Flash & 0.646 {\scriptsize [0.58, 0.71]} & 0.679 & 0.733 {\scriptsize [0.58, 0.88]} & \textbf{0.809} \\
\midrule
JEV-27B System 2 & 0.594 {\scriptsize [0.54, 0.66]} & 0.604 & 0.649 {\scriptsize [0.51, 0.81]} & 0.681 \\
JEV-27B System 1 & 0.651 {\scriptsize [0.60, 0.72]} & 0.717 & 0.705 {\scriptsize [0.57, 0.83]} & 0.646 \\
Clef-Flash & 0.481 {\scriptsize [0.38, 0.57]} & 0.453 & 0.667 {\scriptsize [0.60, 0.78]} & 0.674 \\
\midrule
Agent's reviewer forecast & 0.675 {\scriptsize [0.58, 0.74]} & -- & 0.689 {\scriptsize [0.55, 0.82]} & -- \\
Agent's stated confidence & 0.495 & -- & 0.648 {\scriptsize [0.50, 0.85]} & -- \\
Agent's own order of the ideas & 0.594 {\scriptsize [0.47, 0.73]} & -- & 0.608 {\scriptsize [0.50, 0.73]} & -- \\
\midrule
Rule: later-planned change & 0.528 & -- & -- & -- \\
Rule: larger diff & 0.604 {\scriptsize [0.52, 0.67]} & -- & 0.604 {\scriptsize [0.50, 0.68]} & -- \\
\bottomrule
\end{tabular}
\end{table}

\paragraph{Pairs.} From the plan, eleven of the twelve judges select the better sibling above chance (Table~\ref{tab:sibling}). The nine API judges attain accuracies of 0.627 to 0.736, and all nine remain above chance after a Holm correction. Planning order does not produce this result: the rule that selects the later-planned change, which attains 0.722 on the unrelated pairs of \bench{}, attains 0.528 on sibling pairs. For the two strongest plan-level judges the diff adds nothing (Claude Opus 5.5: 0.01 [$-$0.02, 0.06]; Gemini 3.7 Flash: $-$0.02 [$-$0.06, 0.04]). The agent's reviewer forecast, which scores all members of a set in the same research round, attains 0.675 [0.58, 0.74], and the best judge exceeds it by 0.06 [$-$0.05, 0.20]. This agrees with Section~\ref{sec:pairs}, where the forecast is below chance on unrelated pairs because its scores decline over a run: within one round it is informative. The proposer's stated confidence is at chance.

\paragraph{Lists and single changes.} Ranking a whole set is harder. From the plan, the best NDCG@3 is 0.403 [0.07, 0.71] (Beam 1.0), followed by DeepSeek V4.1 Flash (0.367) and Claude Opus 5.5 (0.356); five of the twelve judges have intervals above zero. The best judge exceeds the reviewer forecast, which attains 0.17, by 0.23 [0.10, 0.35], and its top-ranked member is the best member of the set in 45\% of sets, against 31\% for a random choice. With the diff, the best score is 0.404 (Claude Opus 5.5). A ranking from one listwise prompt, from all pairs of the set, or from sorted single-change scores gives the same result: none of the 54 paired comparisons between the three differs after correction for multiple comparisons. For single changes, the plan-level AUROC of the twelve judges lies between 0.649 and 0.750, and the reviewer forecast attains 0.689 [0.55, 0.82].

\paragraph{Additions to the prompt.} Sibling sets contain no built-on pairs, the case in which the task's history helped (Section~\ref{sec:pairs}). Here the history section lowers the pair accuracy of GPT-6 Astra and Claude Opus 5.5, by 0.08 and 0.05, with intervals that exclude zero. Adding the agent's forecast to the prompt has no consistent effect: for GPT-6 Astra it changes the single-change AUROC by $-$0.01 [$-$0.08, 0.05], from 0.740 to 0.731, and the list score by 0.12 [$-$0.01, 0.28]. Adding the current code changes little.

\paragraph{Agent time.} In these runs, one gain costs 379 agent-minutes without a judge. Rejecting candidates after the plan with the best judges lowers this to 366 minutes (3\%), against 286 minutes (25\%) for a judge that knows every outcome, because the plan is already paid for at that point. A gate on ideas passes few of them: GPT-6.1 Sol passes 12 of 202 changes, 11 of which are gains. Ranking a set on its ideas and building only the top-ranked member costs 0.8 to 0.9 times as much per gain as a random choice, whereas ranking on plans or diffs costs more, in line with Section~\ref{sec:budget}.

\paragraph{Robustness.} The plan-level pair result holds for all nine API judges without re-implemented members and when candidates whose own program exited with an error are counted as broken. It holds for six to eight of them without single-sample measurements, without ideas that cite their own probe results, without recurring ideas, and on each source alone. Holding every open-source pair to the two-point bar on its relative change, computed from the starting value of its set, leaves 95 pairs and moves no API judge by more than 0.012 (Claude Opus 5.5: 0.737 [0.64, 0.82]); all nine remain above chance, the later-planned rule attains 0.526, and the reviewer forecast 0.668.

\section{Calibration}
\label{app:calibration}

\paragraph{Probabilistic accuracy.} Discrimination concerns the ordering of changes within a task; an agent that acts on a probability also needs the probability itself to be accurate. At the plan level, eleven of twelve judges attain a lower Brier score than a constant base-rate prediction estimated on held-out repository families (\numBrierConstLofo{}); the lowest is \numBrierSolPlan{} for GPT-6.1 Sol (difference \numBrierVsConstSolPlan{} \numBrierVsConstSolPlanCI{}. Three qualifications apply. The Brier score is pooled over tasks, so it also rewards knowledge of the base rates of the three task sources, which differ considerably (Table~\ref{tab:data}). Against a constant fitted to each source on held-out families (\numBrierSrcConstLofo{}), \numNBeatSrcConstPlan{} of the 12 judges remain better at the plan level with intervals that exclude zero (GPT-6.1 Sol: \numBrierVsSrcConstSolPlan{} \numBrierVsSrcConstSolPlanCI{}), and none does at the diff level (Table~\ref{tab:calibration_source}). Probabilistic accuracy deteriorates when the diff is added: the Brier score is higher at the diff level than at the plan level for all twelve judges, even though AUROC does not decrease on average (Table~\ref{tab:calibration}). And the judges' uncertainty estimates are too narrow: asked for an 80\% interval around the expected change, the three judges tested cover the measured change for only \numCovMin{} to \numCovMax{} of changes (Appendix~\ref{app:history}).

Table~\ref{tab:calibration} gives Brier scores for three labels: the outcome label, the rule that counts any positive absolute change as a gain, and an end-to-end label over all \numTgtItemsAll{} changes in which a broken change counts as a failure. The constant predicts the base rate estimated on the other repository families. Recalibrated columns apply Platt scaling to the logit of each score, fitted with one repository family held out at a time. Table~\ref{tab:targets} adds the expected calibration error and the bias, the mean predicted probability minus the gain rate. Two patterns in Table~\ref{tab:calibration} deserve note. The raw Brier score is higher at the diff level than at the plan level for all twelve judges, so adding the diff makes the probabilities less accurate even where discrimination improves. And leave-one-family-out Platt scaling raises the plan-level Brier score for eleven of the twelve judges; a plausible reason is that the base rate differs widely between repository families, so a scaling fitted on the other families transfers poorly. The constant ignores the task source. Table~\ref{tab:calibration_source} adds a constant fitted to each source, which scores \numBrierSrcConstIn{} in sample and \numBrierSrcConstLofo{} when each source's rate comes from the other repository families. Against the latter, \numNBeatSrcConstPlan{} judges are better at the plan level with intervals below zero and none at the diff level; the agent's reviewer forecast is worse, and the fitted baseline is not distinguishable from it. The expected calibration error at the plan level is \numECEAstraPlan{} for GPT-6 Astra and \numECEGeminiPlan{} for Gemini 3.7 Flash.

\begin{table}[h]
\caption{Brier scores on the outcome label against a constant fitted to each task source. The constant uses the gain rate of the source on the other repository families (for SOL-ExecBench, which has one family, the rate of the other sources). ``Minus constant'' is the paired difference from it with a 95\% task-cluster bootstrap interval; bold marks intervals that exclude zero.}
\label{tab:calibration_source}
\centering
\scriptsize
\setlength{\tabcolsep}{3pt}
\begin{tabular}{lrlrl}
\toprule
& \multicolumn{2}{c}{Plan} & \multicolumn{2}{c}{Plan + diff} \\
\cmidrule(lr){2-3}\cmidrule(lr){4-5}
Predictor & Brier & Minus constant & Brier & Minus constant \\
\midrule
\input{tables/tab_calibration_source.tex} 
\bottomrule
\end{tabular}
\end{table}

\begin{table}[h]
\caption{Brier scores (lower is better), raw and after leave-one-family-out Platt scaling.}
\label{tab:calibration}
\centering
\scriptsize
\setlength{\tabcolsep}{4pt}
\begin{tabular}{lrrrrrr}
\toprule
& \multicolumn{2}{c}{Gain above 1\%} & \multicolumn{2}{c}{Any positive} & \multicolumn{2}{c}{End to end} \\
\cmidrule(lr){2-3}\cmidrule(lr){4-5}\cmidrule(lr){6-7}
Predictor & Raw & Recal. & Raw & Recal. & Raw & Recal. \\
\midrule
\input{tables/tab_calibration.tex} 
\bottomrule
\end{tabular}
\end{table}

\section{The agent's own signals and the same model as a judge}
\label{app:self}

\paragraph{Judges against the agent's predictions.} Table~\ref{tab:vs_agent} pairs every judge with the agent's forecast and its stated confidence on identical units. From the plan, \numBeatFcNames{} lead the forecast on single changes with intervals that exclude zero; between unrelated pairs, no judge's lead over the stated confidence excludes zero from the plan, and GPT-6 Astra's does with the diff.

\begin{table}[h]
\caption{Judges minus the agent's predictions, paired on identical units, with 95\% task-cluster bootstrap intervals; bold marks intervals that exclude zero. Single changes: within-task AUROC; pairs: accuracy on the unrelated pairs. An unanswered unit counts at chance.}
\label{tab:vs_agent}
\centering
\scriptsize
\setlength{\tabcolsep}{3pt}
\begin{tabular}{llllll}
\toprule
& \multicolumn{2}{c}{Score one, plan} & \multicolumn{2}{c}{Better of two, plan} & Better of two, diff \\
\cmidrule(lr){2-3}\cmidrule(lr){4-5}\cmidrule(lr){6-6}
Judge & $-$ forecast & $-$ confidence & $-$ forecast & $-$ confidence & $-$ confidence \\
\midrule
\input{tables/tab_vs_agent.tex} 
\bottomrule
\end{tabular}
\end{table}

\paragraph{Information-matched and fitted baselines.} The reviewer saw the idea but not the plan, so the judge at the idea level has the information behind the reviewer's forecast. The fitted baseline is a logistic regression on the reviewer's seven scores (expected impact, evidence strength, feasibility, novelty, cost efficiency, risk, and interaction confidence) and the stated confidence, with standardized features and an L2 penalty of 1 fixed in advance, fitted with one of the \numFitFamilies{} repository families held out at a time (Table~\ref{tab:baselines}).

\paragraph{Metadata baseline.} A second baseline uses 18 features that the agent holds before measurement: the task source, the position of the change in its run, the numbers of earlier measured changes and earlier gains in the task, whether and how many accepted benchmark changes the starting code contains, the reviewer's seven scores, the stated confidence, and the lengths of the idea and the plan. Fitted in the same way as the first baseline, it attains a within-task AUROC of \numMetaAuroc{} \numMetaAurocCI{} (Table~\ref{tab:metadata}), below the regression on the reviewer's scores alone, because much of its signal separates tasks and not changes within a task. Adding a judge's logit raises its AUROC for each of the four judges tested, and each judge alone scores higher than the combination.
\begin{table}[h]
\caption{A regression on metadata known before measurement, alone and with one judge's plan-level logit added, fitted with one repository family held out at a time. The difference is from the metadata model, with a 95\% task-cluster bootstrap interval.}
\label{tab:metadata}
\centering
\footnotesize
\setlength{\tabcolsep}{4pt}
\begin{tabular}{lllr}
\toprule
Model & Within-task AUROC & Brier & Difference \\
\midrule
\input{tables/tab_metadata.tex} 
\bottomrule
\end{tabular}
\end{table}

\paragraph{The written forecast.} The forecast arm of the GPT judges adds one line to each change that gives the expected impacts the agent wrote with the idea. The stated confidence is the confidence of the first expected impact; a change without one counts as a tie in pairs and is ranked last in lists (Tables~\ref{tab:forecast} and~\ref{tab:written}). With the forecast, the single-change AUROC of GPT-6 Astra rises from \numGTThreeAstra{} to \numFcPTAstra{} (\numFcGainPTAstra{} \numFcGainCIPTAstra{}) and that of GPT-6.1 Sol from \numGTThreeSol{} to \numFcPTSol{} (\numFcGainPTSol{} \numFcGainCIPTSol{}); pair accuracy and list ranking do not improve.

\paragraph{The same model in the loop and as a judge.} Units are split by the model that proposed the changes of their task. On GPT-6 Astra's \numSelfItems{} measured changes (\numSelfTasks{} tasks), Table~\ref{tab:self} compares its two in-loop signals with every judge at three levels.

\begin{table}[h]
\caption{Information-matched and fitted baselines on the unrelated lists and pairs. The columns give the judge at the idea level minus the agent's forecast, the judge at the plan level minus the forecast, and the judge at the plan level minus the fitted baseline. The last row of each block gives the fitted baseline itself. Bold marks intervals that exclude zero.}
\label{tab:baselines}
\centering
\scriptsize
\setlength{\tabcolsep}{4pt}
\begin{tabular}{lllll}
\toprule
Format & Judge & Idea-level $-$ forecast & Plan-level $-$ forecast & Plan-level $-$ fitted \\
\midrule
\input{tables/tab_baselines.tex} 
\bottomrule
\end{tabular}
\end{table}

\begin{table}[h]
\caption{The written forecast in the prompt (GPT judges, plan level, high effort, unrelated lists and pairs). ``Plan'' is the prompt without the forecast, ``With forecast'' with it, ``Agent's forecast'' its reviewer's 0--10 score alone, and ``Confidence'' the agent's stated confidence alone.}
\label{tab:forecast}
\centering
\scriptsize
\setlength{\tabcolsep}{3.5pt}
\begin{tabular}{lrrrrll}
\toprule
& Plan & With forecast & Agent's forecast & Confidence & With $-$ plan & With $-$ agent's forecast \\
\midrule
\input{tables/tab_forecast.tex} 
\bottomrule
\end{tabular}
\end{table}

\begin{table}[h]
\caption{How the GPT judges' pairwise choices relate to the stated confidence. ``Agreement'' is the share of pairs where the judge prefers the change with the higher stated confidence. The accuracy columns split pairs by whether the confidence orders them correctly (right, \numWfNRight{} pairs), incorrectly (wrong, \numWfNWrong{}), or not at all (tied, \numWfNTied{}).}
\label{tab:written}
\centering
\footnotesize
\setlength{\tabcolsep}{4pt}
\begin{tabular}{llrrrr}
\toprule
& & & \multicolumn{3}{c}{Accuracy} \\
\cmidrule(lr){4-6}
Judge & Prompt & Agreement & Right & Wrong & Tied \\
\midrule
\input{tables/tab_written.tex} 
\bottomrule
\end{tabular}
\end{table}

\begin{table}[h]
\caption{GPT-6 Astra's own proposals: \numSelfLists{} unrelated lists, \numSelfPairs{} unrelated pairs, and the AUROC over its tasks.}
\label{tab:self}
\centering
\scriptsize
\setlength{\tabcolsep}{4pt}
\begin{tabular}{llrrr}
\toprule
Format & Predictor & Idea & Plan & Diff \\
\midrule
\input{tables/tab_self.tex} 
\bottomrule
\end{tabular}
\end{table}

\section{Reasoning, web search, and panels}
\label{app:web}

\paragraph{Summary.} Higher reasoning effort and web search give no significant improvement in pairwise accuracy, and panels of judges help only single-change prediction. Raising the reasoning effort of the two GPT judges from low to extra high increases reasoning tokens by a factor of \numEffRatioMin{} to \numEffRatioMax{} but changes pairwise accuracy by only \numEffPWAstraXL{} \numEffPWAstraXLCI{} and \numEffPWSolXL{} \numEffPWSolXLCI{}. Offering the same two judges unrestricted web search changes it by \numWebPWAstra{} \numWebPWAstraCI{} and \numWebPWSol{} \numWebPWSolCI{} (Table~\ref{tab:helps}). On open-source tasks GPT-6.1 Sol does improve (\numWebPWSolPublic{} \numWebPWSolPublicCI{}), but an answer visited the task's own repository for \numWebExpPairsPublic{} of the \numWebPairsPublic{} open-source pairs. Averaging the pairwise choices of all twelve judges scores below GPT-6 Astra alone, by \numPanelAllPWPlanVsAstra{} \numPanelAllPWPlanVsAstraCI{} from the plan and \numPanelAllPWDiffVsAstra{} \numPanelAllPWDiffVsAstraCI{} with the diff, because the weaker judges lower the average. A panel of the six proprietary judges matches GPT-6 Astra from the plan. The paragraphs below describe each study.

\begin{table}[h]
\caption{\textbf{Change in pairwise accuracy under modifications of the plan-level prompt}, on unrelated pairs unless noted, with 95\% task-cluster bootstrap intervals. $^*$: the interval excludes zero. The first row compares plan + diff with the plan alone.}

\label{tab:helps}
\centering
\footnotesize
\setlength{\tabcolsep}{4pt}
\begin{tabular}{llll}
\toprule
Change to the plan-level prompt & GPT-6 Astra & GPT-6.1 Sol & Claude Opus 5.5 \\
\midrule
\input{tables/tab_helps.tex} 
\bottomrule
\end{tabular}
\end{table}

\paragraph{Reasoning effort.} The effort runs repeat the GPT judges' plan-level listwise prompts and the plan-level prompts for gain-vs-regression pairs at low and extra-high effort; the high-effort reference is the core study (Table~\ref{tab:effort}). Effort was varied for the two GPT judges and these two formats only. The two JEV-27B judges share one backbone: Table~\ref{tab:backbone} pairs System 2, which reasons, with System 1, which answers from its decision head.

\paragraph{Web search.} The web-search arm repeats the plan-level configurations of the GPT judges with the same prompts, adds the Responses API's hosted web-search tool without domain filters, and appends one sentence to the system message: ``You may use web search if it helps your judgment.'' Every search, opened page, and listed source is stored and classified as the task's own repository on a code host (its change-history pages, such as pull requests, issues, and commits, or other pages, such as source files), another code-host page, or anything else. A unit is exposed when any answer to it visited the task's own repository. Over \numWebAnswers{} answers, the judges opened or listed \numWebURLs{} URLs, \numWebURLsOwn{} of them in the task's own repository (\numWebURLsOwnHistory{} change-history pages). Table~\ref{tab:web_usage} gives search use and Table~\ref{tab:web} the comparisons. Search was optional: the judges used it in \numWebSearchShareMin{} to \numWebSearchShareMax{} of answers, in \numWebSearchSharePublic{} of answers on open-source tasks, \numWebSearchShareKernel{} on SOL-ExecBench, and \numWebSearchShareExam{} on AutoResearchExam. The arm therefore tests the offer of search and not a retrieval method. The answer counts in Table~\ref{tab:web_usage} cover every prompt of the web-search runs, which were issued before twelve changes were excluded from the benchmark: \numFlowRemovedHarness{} whose recorded correctness failure came from the measurement harness and \numFlowRemovedUnquantified{} whose measurement does not yield the primary metric. The 1,380 single-change answers are therefore three samples for each of 460 changes, against \numNItems{} changes in the benchmark; the comparisons in Table~\ref{tab:web} use the benchmark's units only.

\label{app:panels}
\paragraph{Panels.} A panel's answer to a pair is the mean of its members' order-averaged probabilities, its ranking of a list orders the changes by their mean rank across members, and its probability for a single change is the mean of its members' probabilities (Table~\ref{tab:panel}). On single changes, unlike pairs and lists, the panel of all twelve judges scores slightly above GPT-6 Astra: \numPanelPTPlan{} at the plan level (\numPanelPTPlanVsAstra{} \numPanelPTPlanVsAstraCI{}). Table~\ref{tab:agreement} gives the agreement between every pair of judges. Panels selected on other repository families were also formed: the two or three judges that score best on the other 32 families, and a logistic regression on the twelve logits. For single changes from the plan, the best single judge chosen in this way scores \numEnsPTBestsinglePlan{}, the two best together \numEnsPTTopTwoPlan{} (\numEnsPTTopTwoPlanDiff{} \numEnsPTTopTwoPlanDiffCI{} above it), the three best \numEnsPTTopThreePlan{}, and the regression \numEnsPTLogisticPlan{}; with the diff, the three best reach \numEnsPTTopThreeDiff{} (\numEnsPTTopThreeDiffDiff{} \numEnsPTTopThreeDiffDiffCI{}). The selection is unstable: the best single judge alternates between Claude Opus 5.5 and JEV-27B System 2 across held-out families and scores below the fixed result of either. For unrelated pairs no selected panel exceeds the best single judge chosen in the same way (\numEnsPWTopThreePlan{} against \numEnsPWBestsinglePlan{} from the plan, \numEnsPWTopTwoDiff{} against \numEnsPWBestsingleDiff{} with the diff).

\begin{table}[h]
\caption{Reasoning effort at the plan level for the GPT judges on the unrelated lists and pairs, with the paired difference between extra-high and low effort and the mean reasoning tokens per call (low / high / extra high).}
\label{tab:effort}
\centering
\footnotesize
\setlength{\tabcolsep}{3.5pt}
\begin{tabular}{llrrrlr}
\toprule
Judge & Format & Low & High & Extra high & Extra high $-$ low & Reasoning tokens \\
\midrule
\input{tables/tab_effort.tex} 
\bottomrule
\end{tabular}
\end{table}

\begin{table}[h]
\caption{JEV-27B System 2 (reasoning) minus System 1 (decision head) on the same backbone, paired on identical units, with 95\% task-cluster bootstrap intervals.}
\label{tab:backbone}
\centering
\footnotesize
\setlength{\tabcolsep}{4pt}
\begin{tabular}{lllll}
\toprule
Format & Idea & Code & Plan & Diff \\
\midrule
\input{tables/tab_backbone.tex} 
\bottomrule
\end{tabular}
\end{table}

\begin{table}[h]
\caption{Web search: share of answers with at least one web action, overall and per task source, and the number of actions.}
\label{tab:web_usage}
\centering
\scriptsize
\setlength{\tabcolsep}{3pt}
\begin{tabular}{llrrrrrr}
\toprule
Judge & Format & Answers & With search & Open-source & AutoResearchExam & SOL-ExecBench & Actions \\
\midrule
\input{tables/tab_web_usage.tex} 
\bottomrule
\end{tabular}
\end{table}

\begin{table}[h]
\caption{Web search minus no web search at the plan level on the unrelated lists and pairs, paired on identical units, with 95\% task-cluster bootstrap intervals (none for subsets with fewer than five tasks). The subset ``no answer exposed'' drops every unit for which an answer of either judge visited the task's own repository. Rows labelled \emph{post hoc} are subsets chosen after the results were seen.}
\label{tab:web}
\centering
\scriptsize
\setlength{\tabcolsep}{3pt}
\begin{tabular}{lllrrrl}
\toprule
Subset & Judge & Format & Units & Web & No web & Difference \\
\midrule
\input{tables/tab_web.tex} 
\bottomrule
\end{tabular}
\end{table}

\begin{table}[h]
\caption{Panels of judges on the unrelated lists and pairs: the panel's score, GPT-6 Astra's score on the same units, and the paired difference with a 95\% task-cluster bootstrap interval.}
\label{tab:panel}
\centering
\scriptsize
\setlength{\tabcolsep}{4pt}
\begin{tabular}{lllrrl}
\toprule
Panel & Format & Level & Panel & Astra & Difference \\
\midrule
\input{tables/tab_panel.tex} 
\bottomrule
\end{tabular}
\end{table}

\begin{table}[h]
\caption{Agreement between every pair of judges on the unrelated gain-vs-regression pairs that all twelve answered (\numAllWrongPairsPlan{} at the plan level and \numAllWrongPairsDiff{} at the diff level). $\kappa$ is Cohen's $\kappa$ \citep{cohen1960kappa} on whether each judge orders a pair correctly; ``both wrong'' is the share both get wrong, next to the share expected if their errors were independent.}
\label{tab:agreement}
\centering
\scriptsize
\setlength{\tabcolsep}{4pt}
\begin{tabular}{lrrrrrr}
\toprule
& \multicolumn{3}{c}{Idea + plan} & \multicolumn{3}{c}{Plan + diff} \\
\cmidrule(lr){2-4}\cmidrule(lr){5-7}
Judges & $\kappa$ & Both wrong & If independent & $\kappa$ & Both wrong & If independent \\
\midrule
\input{tables/tab_agreement.tex} 
\bottomrule
\end{tabular}
\end{table}

\section{Broken changes and other targets}
\label{app:fail}

Table~\ref{tab:broken} gives the AUROC of each judge's probability of a correctness failure. Table~\ref{tab:targets} gives other targets: pairs of two gains, pairs with a broken change, the rank correlation between expected and measured change, and calibration. Besides the gain-vs-regression pairs, the benchmark has \numNPairsAll{} pairs whose relative changes differ by at least two percentage points, \numNPairsGvG{} pairs of two gains that differ by at least five points, and \numNPairsBroken{} pairs of a change that did not regress against one that failed correctness. Table~\ref{tab:features} shows how much of each judge's probability a linear model of surface features explains. On the pairs of two gains, the agent's reviewer forecast scores \numOtherGvGSelf{}, above every judge at the plan level (at most 0.688), and its stated confidence \numOtherGvGConf{}. On the pairs with a broken change, the stated confidence scores \numOtherBrkConf{} and the judges 0.43 to 0.62 from the plan.

\begin{table}[h]
\caption{AUROC of each judge's predicted probability of a correctness failure for the \numBrkItems{} broken changes, pooled over all \numNItems{} changes and within the \numBrkTasksBoth{} tasks that have both broken and working changes, with 95\% task-cluster bootstrap intervals. Bold marks intervals that exclude 0.5. The pooled AUROC also rewards knowing which tasks break more often; the within-task AUROC does not.}
\label{tab:broken}
\centering
\scriptsize
\setlength{\tabcolsep}{2.2pt}
\begin{tabular}{lllllll}
\toprule
& \multicolumn{2}{c}{Idea} & \multicolumn{2}{c}{Idea + plan} & \multicolumn{2}{c}{Plan + diff} \\
\cmidrule(lr){2-3}\cmidrule(lr){4-5}\cmidrule(lr){6-7}
Judge & Pooled & Within task & Pooled & Within task & Pooled & Within task \\
\midrule
\input{tables/tab_broken.tex} 
\bottomrule
\end{tabular}
\end{table}

\begin{table}[h]
\caption{Other targets. G-vs-G: accuracy on the \numOtherGvGNUnrel{} unrelated pairs of two gains. Broken: accuracy on the \numOtherBrkNUnrel{} unrelated pairs with a broken change. Spearman: within-task correlation between the expected and measured relative change. Brier, expected calibration error (ECE), and bias (mean predicted probability minus the gain rate); the constant uses the in-sample base rate. The pair columns carry no intervals.}

\label{tab:targets}
\centering
\scriptsize
\setlength{\tabcolsep}{3.5pt}
\begin{tabular}{llrrrrrr}
\toprule
Judge & Level & G-vs-G & Broken & Spearman & Brier & ECE & Bias \\
\midrule
\input{tables/tab_targets.tex} 
\bottomrule
\end{tabular}
\end{table}

\begin{table}[h]
\caption{Share of each judge's predicted probability of a gain that a linear model of surface features explains ($R^2$), the judge's AUROC, and the AUROC of the residual after the features are removed. Both AUROCs are pooled over the \numNMeasured{} measured changes rather than computed within tasks. Each level uses only what its prompt shows, plus indicators for the task source: the idea's length, risks, and hedging words; with the plan, also its length, risks, kill criteria, numeric claims, and revision; with the diff, also its length and the numbers of files, inserted lines, and deleted lines. The fit is ordinary least squares on all changes, in sample.}
\label{tab:features}
\centering
\scriptsize
\begin{tabular}{llrrr}
\toprule
Judge & Level & $R^2$ on features & AUROC & Residual AUROC \\
\midrule
\input{tables/tab_features.tex} 
\bottomrule
\end{tabular}
\end{table}

\section{Label reliability}
\label{app:noise}

\paragraph{Resampling.} For each measured change we resample the raw samples of its last screening: the observation units (open-source benchmark cases, AutoResearchExam public panels, SOL-ExecBench workloads) with replacement, and the repeats within a unit when there are at least two. Each of 2,000 draws recomputes the change as the mean over units of the relative change of medians, oriented by the metric's direction, and assigns the outcome class. Cohen's $\kappa$ between two independent draws measures the reliability of the class, and for a pair the \emph{order stability} is the probability that independent draws of its two members keep their recorded order.

\paragraph{Coverage.} A change is \emph{usable} when it has more than one sample and its resampled point estimate agrees in sign with the recorded change. Of the \numNMeasured{} measured changes, \numNoiseItems{} are usable (Table~\ref{tab:noise}). \numNoiseSingleExam{} AutoResearchExam changes have a single sample and cannot be resampled, and \numNoiseSignExam{} are excluded because the signs disagree. Among the changes that can be resampled, the signs agree for \numNoiseSignAgreePublic{} of the open-source changes but for only \numNoiseSignAgreeExam{} of the AutoResearchExam changes. Sign disagreements arise when both values lie inside the neutral band (\numRelSignBothBand{} of \numRelSignN{} changes) or when the resampling reads a different observation from the one behind the recorded change. Of the AutoResearchExam pairs, \numNoisePairSingleExam{} are excluded for a single sample and \numNoisePairSignExam{} for a sign disagreement. The estimates below cover the open-source tasks and part of AutoResearchExam, and the re-measurement covers open-source changes.

\paragraph{Estimates.} On the usable changes, $\kappa$ is \numNoiseKappa{}. On the \numNoisePairsUsable{} usable gain-vs-regression pairs, the pair-order stability is \numNoiseCeiling{} \numNoiseCeilingCI{}: \numNoiseCeilingPublic{} on open-source timing tasks and \numNoiseCeilingExam{} on AutoResearchExam. The public panels of AutoResearchExam are deterministic, so its value measures how consistently a change helps across panels rather than run-to-run noise. The checks in this appendix measure different things: resampling the public panels measures sensitivity to the composition of the panels, resampling repeated timings measures run-to-run variation, and the re-measurement below adds a new machine and new builds. None of them is an upper bound on a judge's accuracy against the recorded labels.

\paragraph{Control changes.} The benchmark contains \numCanaryN{} measurements of one change that leaves behavior unchanged: a comment appended to one file of an AutoResearchExam CPU-timing task, measured in five separate runs with one baseline and one candidate sample each. The measured changes range from \numCanaryMin{} to \numCanaryMax{} (mean \numCanaryMean{}, standard deviation \numCanarySD{}), which estimates the run-to-run variation of this task with one sample per side. Each of these measurements is the only change of its task run, so none enters a pair, a list, or a within-task AUROC. Three declared null or identity controls in AutoResearchExam measured exactly zero on deterministic panels.

\paragraph{Sensitivity to label noise.} Two checks bound the influence of noisy labels. Without the 13 changes that leave behavior unchanged (the \numCanaryN{} measurements above, five changes that edit only a description field of a manifest, and the three null controls), no AUROC, pair accuracy, or Brier score moves by more than 0.022 (plan-level AUROC of Claude Opus 5.5: \numNoCtlPTOpusPlan{}, against \numThrPTOpusPlanOne{}). Without the gains and regressions smaller than 5\%, the labels most exposed to measurement noise, \numClearNChanges{} changes in \numClearTasks{} tasks remain. The plan-level AUROC of Claude Opus 5.5, JEV-27B System 2, GPT-6.1 Sol, and GPT-6 Astra then changes by less than 0.01 (\numClearPTOpusPlan{}, \numClearPTJevTwoPlan{}, \numClearPTSolPlan{}, and \numClearPTAstraPlan{}) and that of the other judges by between $-0.05$ and $+0.05$; nine judges exceed chance, and six exceed the agent's reviewer forecast, whose AUROC is \numClearPTSelf{}.

\paragraph{Re-measurement.} We re-measured \numRemN{} open-source changes from scratch on another machine: we rebuilt each change's starting code and candidate and measured them alternately with the task's frozen benchmark. The re-measured and recorded relative changes correlate at \numRemRho{} (Spearman), the classes agree for \numRemClassAgree{} of changes ($\kappa = \numRemKappa{}$), and \numRemPairsKept{} of \numRemPairs{} gain-vs-regression pairs among them keep their order (\numRemPairShare{}). This is the stricter check: a new machine, new builds, and a node shared with other jobs.

\begin{table}[h]
\caption{Label reliability from resampling the raw measurement samples. $\kappa$ is Cohen's $\kappa$ on classes between two independent draws; the order stability is the share of gain-vs-regression pairs that keep their order. Of the 38 SOL-ExecBench changes, \numRelKernelSingle{} are single aggregates and cannot be resampled, and no SOL-ExecBench pair can.}
\label{tab:noise}
\centering
\scriptsize
\setlength{\tabcolsep}{4pt}
\begin{tabular}{lrrlrrl}
\toprule
Source & Measured & Usable & $\kappa$ & Pairs & Usable pairs & Pair-order stability \\
\midrule
\input{tables/tab_noise.tex} 
\bottomrule
\end{tabular}
\end{table}

\section{Costs}
\label{app:costs}

The agent's run databases record the wall time of every agent turn and measurement. Each turn is tied to a change by the engine's own keys, without time windows. Planning includes plan review; measurement includes the correctness checks and the baseline runs of the same screening. Table~\ref{tab:costs_agent} gives the medians per source; the judges' calls and tokens are in Table~\ref{tab:cost}. Wall time is summed per change, so parallel work is not removed.

\paragraph{Policies.} With median minutes $P$, $I$, and $M$ for planning, implementing, and measuring one change, and $J$ = \numJudgeRankMin{} minutes for GPT-6 Astra to rank five candidates in five orderings one after another, the policies of Table~\ref{tab:policy} take $P + I + M$ (one at random), $J + P + I + M$ (judge ideas), $5P + J + I + M$ (judge plans), $5(P + I) + J + M$ (judge diffs), and $5(P + I + M)$ (all five). Their gain rates are the share of each source's unrelated lists whose kept change is a gain, from GPT-6 Astra's listwise ranking at the matching level; for ``all five'' it is the share of lists with at least one gain, so its minutes per gain are minutes per decision that finds a gain. Counting every gain among the five instead, measuring all five costs the same per gain as measuring one at random (for example \numPolPerExpAllPublic{} against \numPolPerRandomPublic{} minutes on open-source tasks). SOL-ExecBench rests on \numPolListsKernel{} lists. These figures are a stylized calculation and not a replay of the runs: a policy's cost is a sum of per-stage medians, which is not the expected time of an attempt, and the per-gain figure divides that sum by a gain rate estimated on few lists. All policies of Table~\ref{tab:policy} rank five candidates.  Table~\ref{tab:policy_pooled} pools the three sources over their \numNIndLists{} lists: its minutes are the mean over the lists of the minutes per decision of each list's source, its gain rate is the share of the \numNIndLists{} lists, and its minutes per gain are the first divided by the second.

\begin{table}[h]
\caption{\textbf{Selection policies for one of five candidates, with GPT-6 Astra as the judge.} Minutes: the agent's median wall time per decision. Gain: the share of lists in which the retained change is a gain (for ``all five'', in which at least one change is). Per gain: minutes per decision that yields a gain, computed before rounding. Gain rates are estimated on the lists of each source (count in parentheses) and carry no intervals.}
\label{tab:policy}
\centering
\footnotesize
\setlength{\tabcolsep}{4pt}
\begin{tabular}{llrrr}
\toprule
Source (lists) & Policy & Minutes & Gain & Per gain \\
\midrule
\input{tables/tab_policy.tex} 
\bottomrule
\end{tabular}
\end{table}

\paragraph{Gating single candidates.} A gate scores one candidate and discards it when the score is below a threshold. An idea gate pays the judge and, for a retained candidate, planning, implementation, and measurement; a plan gate pays planning and the judge, then implementation and measurement; a diff gate pays planning, implementation, and the judge, then measurement. Each change contributes its own recorded minutes (\numGateImputed{} changes lack planning and implementation times and receive the source median), the judge's time is its mean recorded latency for that change, and the threshold is chosen on the other repository families to minimise minutes per gain. A broken change that passes costs its recorded minutes and yields no gain. Idea-generation time is estimated as the time of the research run that proposed the idea divided by the number of ideas that the run proposed, either from summed span durations, the accounting of the other stages (medians of \numGateIdeaMinLeafExam{} to \numGateIdeaMinLeafPublic{} minutes per idea), or from wall-clock time (2 to 4 minutes), and is added to every policy, including no gate. Table~\ref{tab:gate} uses the first estimate. Under it no gate has a paired interval below zero when the sources are pooled, and the only such interval for a single source is that of the agent's reviewer forecast as an idea gate on AutoResearchExam (\numGateIdeaSelfExamDiff{} \numGateIdeaSelfExamDiffCI{} minutes per gain). Plan gates cost more than no gate for most judges (Claude Opus 5.5: \numGatePlanOpusAllDiff{} \numGatePlanOpusAllDiffCI{}), and diff gates retain 85\% to 100\% of candidates, because a rejection at that stage saves only the measurement. Under the wall-clock estimate, idea gates on the agent's stated confidence and on GPT-6.1 Sol reduce minutes per gain ($-60$ $[-112, -8]$ and $-57$ $[-110, -1]$). Without any idea cost, idea gates on Claude Opus 5.5 and GPT-6 Astra give \numGateIdeaOpusAllNoIdeaCost{} and \numGateIdeaAstraAllNoIdeaCost{} minutes per gain against \numGateNoGateAllNoIdeaCost{}, by retaining 5\% to 6\% of candidates. At a fixed retention of 25\%, the precision of the strongest judges from the plan is 0.52 to 0.54, against a base rate of 0.28 over all changes.

\begin{table}[h]
\caption{Minutes of agent time per gain when single candidates are gated on a predictor's score, with idea-generation time estimated from span durations and thresholds chosen on other repository families. Brackets: 95\% task-cluster bootstrap intervals. ``Retained'' is the share of candidates that pass, over all sources.}
\label{tab:gate}
\centering
\scriptsize
\setlength{\tabcolsep}{2.5pt}
\begin{tabular}{lllllll}
\toprule
Gate & Predictor & Open-source & AutoResearchExam & SOL-ExecBench & All & Retained \\
\midrule
\input{tables/tab_gate.tex} 
\bottomrule
\end{tabular}
\end{table}

\begin{table}[h]
\caption{The agent's median wall time per change, in minutes, with interquartile ranges, the per-change ratio of measurement to implementation time, and the median input tokens of implementation, over all changes of the benchmark's agent runs that have timing records.}
\label{tab:costs_agent}
\centering
\scriptsize
\setlength{\tabcolsep}{3pt}
\begin{tabular}{lrllllr}
\toprule
Source & Changes & Plan & Implement & Measure & Measure / implement & Implementation tokens \\
\midrule
\input{tables/tab_costs_agent.tex} 
\bottomrule
\end{tabular}
\end{table}

\section{The task's history in the prompt}
\label{app:history}

\paragraph{Runs.} GPT-6 Astra, GPT-6.1 Sol, and Claude Opus 5.5 answered the plan-level and idea-level prompts with the history section (Appendix~\ref{app:prompts}): five-idea lists in five orderings, gain-vs-regression pairs in both orders, and single changes in three samples. For single changes, the history prompts also asked for an 80\% interval around the expected change, and a second arm asked for the same interval without the history. Table~\ref{tab:history} compares the history arm with the core prompt, and Table~\ref{tab:history_interval} adds the interval-only arm for single changes. At the plan level the interval request alone leaves the AUROC of Claude Opus 5.5 unchanged (\numIntMinusCorePTOpusPlan{} \numIntMinusCorePTOpusPlanCI{}), and the history lowers it (\numHistMinusIntPTOpusPlan{} \numHistMinusIntPTOpusPlanCI{}); for the two GPT judges all three contrasts include zero. At the idea level the interval request alone lowers the AUROC of GPT-6.1 Sol (\numIntMinusCorePTSolIdea{} \numIntMinusCorePTSolIdeaCI{}). The history arm lowers the Brier score of every judge at both levels (Claude Opus 5.5 at the plan level: \numHistMinusCoreBrierOpusPlan{} \numHistMinusCoreBrierOpusPlanCI{}). For the units without any history, the section says that nothing had been measured yet. Table~\ref{tab:hist_cells} splits the pairs by whether they are built on one another and whether they had any history: \numHCellBuiltOnHistory{} of the \numFUPairs{} built-on pairs had some. Where the history is empty, pair accuracy still rises.

\begin{table}[h]
\caption{Single changes under the core prompt, with the interval request alone, and with the history and the interval request: within-task AUROC over all \numNMeasured{} measured changes, and the three paired contrasts with 95\% task-cluster bootstrap intervals. Bold marks intervals that exclude zero.}
\label{tab:history_interval}
\centering
\scriptsize
\setlength{\tabcolsep}{2pt}
\resizebox{\linewidth}{!}{%
\begin{tabular}{llrllllll}
\toprule
Judge & Level & Changes & Core & Interval & History & Interval $-$ core & History $-$ interval & History $-$ core \\
\midrule
\input{tables/tab_history_interval.tex} 
\bottomrule
\end{tabular}}
\end{table}

\begin{table}[h]
\caption{Pair accuracy from the plan, without $\to$ with the task's history, by kind of pair and whether any outcome had been measured before the pair was planned (pairs per cell in the header). The last row is the agent's stated confidence on the same pairs.}
\label{tab:hist_cells}
\centering
\scriptsize
\setlength{\tabcolsep}{3pt}
\begin{tabular}{lllll}
\toprule
& \multicolumn{2}{c}{Built on} & \multicolumn{2}{c}{Unrelated} \\
\cmidrule(lr){2-3}\cmidrule(lr){4-5}
& History (\numHCellBuiltOnHistory{}) & Empty (\numHCellBuiltOnEmpty{}) & History (\numHCellUnrelatedHistory{}) & Empty (\numHCellUnrelatedEmpty{}) \\
\midrule
\input{tables/tab_hist_cells.tex} 
\bottomrule
\end{tabular}
\end{table}

\paragraph{Intervals.} The judges' 80\% intervals contain the measured change for only \numCovMin{} to \numCovMax{} of changes, with or without history (Table~\ref{tab:intervals}). The intervals were requested around the expected change, and coverage is computed against the single recorded measurement of the 290 measured changes that have a relative change.

\paragraph{The agent's own predictions.} Ideas are proposed in batches before they are implemented: for \numNoHistAtProposal{} of the changes nothing in their task had been measured when the confidence was written. Within a task, both of the agent's scores fall over the run: the forecast falls in \numDriftRevNeg{} of \numDriftRevTasks{} tasks and the stated confidence in \numDriftConfNeg{}. In a built-on pair the earlier change is always the gain, and in \numBOAfter{} of the \numFUPairs{} pairs the later one was proposed after the earlier one had been measured. On those, the stated confidence scores \numBOConfAfter{} and the forecast \numBORevAfter{}; on the \numBOBefore{} others, \numBOConfBefore{} and \numBORevBefore{}. The agent's predictions are right on built-on pairs far more often when it had seen the earlier result. Table~\ref{tab:builton} repeats the built-on comparison within AutoResearchExam, where \numExBuiltPairs{} of the \numFUPairs{} built-on pairs come from: every judge scores \numExUnrelMin{} to \numExUnrelMax{} on its unrelated pairs and \numExBuiltMin{} to \numExBuiltMax{} on its built-on pairs.

\begin{table}[h]
\caption{Plan-level pair accuracy within AutoResearchExam: \numExUnrelPairs{} unrelated and \numExBuiltPairs{} built-on pairs, with 95\% task-cluster bootstrap intervals.}
\label{tab:builton}
\centering
\scriptsize
\setlength{\tabcolsep}{4pt}
\begin{tabular}{lll}
\toprule
Judge & Unrelated & Built on \\
\midrule
\input{tables/tab_builton.tex} 
\bottomrule
\end{tabular}
\end{table}

\begin{table}[h]
\caption{The task's history in the prompt, on the unrelated lists and pairs: the core run, the history run, their paired difference, the difference on units that had any history, and the history judge minus the agent's confidence. Bold marks History $-$ core intervals that exclude zero. The built-on pairs are in Tables~\ref{tab:helps} and~\ref{tab:hist_cells}.}
\label{tab:history}
\centering
\scriptsize
\setlength{\tabcolsep}{2.5pt}
\begin{tabular}{lllrrrlll}
\toprule
Format & Judge & Level & Units & Core & History & History $-$ core & On units with history & History $-$ confidence \\
\midrule
\input{tables/tab_history.tex} 
\bottomrule
\end{tabular}
\end{table}

\begin{table}[h]
\caption{Single-change intervals: share of measured relative changes inside the judge's 80\% interval, median width, the interval score (lower is better), and the within-task Spearman correlation between the expected and the measured change.}
\label{tab:intervals}
\centering
\scriptsize
\setlength{\tabcolsep}{4pt}
\begin{tabular}{lllrrrrr}
\toprule
Judge & Level & Arm & Changes & Coverage & Median width & Interval score & Spearman \\
\midrule
\input{tables/tab_intervals.tex} 
\bottomrule
\end{tabular}
\end{table}

\section{Lessons from outcomes, and a judge with tools}
\label{app:lessons}

\paragraph{The lessons.} One call to GPT-6 Astra at high effort read the \numLessonsChanges{} changes of the development split, measured or broken (\numLessonsTasks{} agent runs): each change's idea, mechanism, plan title, diff size, and measured outcome. It was asked for at most 25 general lessons, without repository, file, or task names, for predicting whether a change to a different repository improves its primary metric by more than 1\%. The lessons below are its complete answer, with paired dashes set as commas; they were fixed before any test-half prompt was rendered and are shown to the judges in a section of their own. Lessons 1--3, 23, and 24 restate base rates and artifacts of this agent's runs rather than engineering principles; the test-split improvement therefore concerns the transfer of knowledge about this agent's outcomes across repositories.

{\scriptsize
\begin{enumerate}[leftmargin=1.6em,itemsep=1pt,topsep=2pt]
\input{tables/tab_lessons.tex} 
\end{enumerate}}

\begin{table}[h]
\caption{The lessons in the prompt (test split, plan level, unrelated lists and pairs): the core run, the run with the lessons, and their paired difference with a 95\% task-cluster bootstrap interval, overall and per task source (none for fewer than five tasks). Units are lists, pairs, or tasks. Bold marks intervals that exclude zero.}
\label{tab:lessons}
\centering
\scriptsize
\setlength{\tabcolsep}{3pt}
\begin{tabular}{lllrrrl}
\toprule
Format & Judge & Source & Units & Core & Lessons & Difference \\
\midrule
\input{tables/tab_lessons_results.tex} 
\bottomrule
\end{tabular}
\end{table}

\paragraph{The judge with tools.} The pilot covers every benchmark change of the three open-source repositories whose code builds offline and that have broken changes: Apache Arrow's Rust implementation, hnswlib, and river (\numToolN{} changes, \numToolBroken{} broken). Each change got a fresh copy of its starting code with the full candidate patch applied, the same task and change description as the prompt-only judge, and the single-change question. The agent (Codex CLI with GPT-6.1 Sol at high effort, no network, a 20-minute limit) could build the code and run the repository's tests, type checks, and linters, but no benchmark, timing, or evaluation script; none was run. The median change took \numToolSec{} seconds, \numToolCmds{} commands, and \numToolTokK{}k input tokens, most of them cached. A change counts as flagged when its probability of failing the correctness checks is at least 0.5. The judge flagged \numToolFlagBroken{} broken changes (exact 95\% interval \numToolBrkCI{}) and \numToolFlagWorking{} working ones (\numToolWrkCI{}). Its AUROC over the \numToolN{} changes is \numToolAuroc{} \numToolAurocCI{}, against \numToolAurocPrompt{} without tools (difference \numToolMinusPrompt{} \numToolMinusPromptCI{}; intervals resample changes). Most of this separates repositories: all hnswlib changes are broken, and the other two repositories have one broken change each, so the within-repository AUROC (\numToolWithinRepo{} against \numToolWithinRepoPrompt{} without tools) rests on \numToolWithinBroken{} broken changes. The broken changes it flagged are ones whose own tests fail to compile or fail. As a baseline without a model, every change and its starting code were built and tested offline with one fixed command per repository, and a change was flagged when its build failed or when a test failed that passes on the starting code (Table~\ref{tab:tool_baseline}). This flags \numBasePlainFlagBroken{} broken changes and \numBasePlainFlagWorking{} working ones, and agrees with the judge on \numPlainToolAgree{} changes. The two working changes that it flags fail a repository test that the task's own correctness checks do not include; the broken change that both miss fails a check of the task that the repository's tests do not cover. One answer of the judge misspells the key of its probability and is therefore counted as unflagged; reading it gives \numToolAliasFlagBroken{} broken changes for the judge, the same as the plain run. An audit of every session found that \numToolNonSolutionChanges{} of the \numToolN{} full patches change files outside solution code, namely benchmark cases and test files, that the judge opened such a file in each of them, and that none of these files contains test output, measurements, or notes about an outcome. All three broken hnswlib changes are caught through a test file that their own patch modifies, which the prompt-only judges do not see.

\begin{table}[h]
\caption{Flagged changes on the \numToolN{} changes of the tool-judge pilot, with exact 95\% intervals, and balanced accuracy.}
\label{tab:tool_baseline}
\centering
\footnotesize
\setlength{\tabcolsep}{4pt}
\begin{tabular}{lllr}
\toprule
Method & Broken flagged & Working flagged & Balanced accuracy \\
\midrule
\input{tables/tab_tool_baseline.tex} 
\bottomrule
\end{tabular}
\end{table}

%% file: tables/tab_flow.tex
Attempts recorded & 117 & 395 & 1,888 & 152 & 2,552 \\
Not a toy task & 0 & 395 & 1,888 & 152 & 2,435 \\
Not excluded by a recorded caveat & 0 & 394 & 1,888 & 152 & 2,434 \\
An implementation or remeasurement attempt & 0 & 387 & 1,852 & 142 & 2,381 \\
Has a patch & 0 & 248 & 1,140 & 61 & 1,449 \\
Has an idea or a plan & 0 & 248 & 1,139 & 61 & 1,448 \\
Measured with a quantified primary metric, or failed correctness & 0 & 81 & 368 & 38 & 487 \\
Patch not a duplicate within its task & 0 & 81 & 362 & 38 & 481 \\
Patch changes solution code & 0 & 78 & 332 & 38 & 448 \\
\midrule
Tasks & -- & 13 & 45 & 4 & 62 \\

%% file: tables/tab_scale.tex
GPT-6 Astra & 0.648 {\scriptsize [0.53, 0.76]} & 0.693 {\scriptsize [0.49, 0.88]} & 0.667 {\scriptsize [0.52, 0.78]} & 0.692 {\scriptsize [0.48, 1.00]} & 0.558 {\scriptsize [0.47, 1.00]} \\
GPT-6.1 Sol & 0.637 {\scriptsize [0.52, 0.76]} & 0.675 {\scriptsize [0.52, 0.85]} & 0.638 {\scriptsize [0.51, 0.74]} & 0.500 {\scriptsize [0.19, 1.00]} & 0.538 {\scriptsize [0.20, 1.00]} \\
Claude Opus 5.5 & 0.684 {\scriptsize [0.55, 0.81]} & 0.791 {\scriptsize [0.58, 0.96]} & 0.643 {\scriptsize [0.46, 0.79]} & 0.538 {\scriptsize [0.22, 1.00]} & 0.558 {\scriptsize [0.50, 1.00]} \\
Claude Sonnet 5.5 & 0.671 {\scriptsize [0.53, 0.79]} & 0.766 {\scriptsize [0.54, 0.94]} & 0.652 {\scriptsize [0.51, 0.77]} & 0.308 {\scriptsize [0.00, 0.86]} & 0.654 {\scriptsize [0.60, 0.67]} \\
Grok 4.7 & 0.679 {\scriptsize [0.56, 0.79]} & 0.639 {\scriptsize [0.42, 0.84]} & 0.657 {\scriptsize [0.48, 0.82]} & 0.500 {\scriptsize [0.25, 0.90]} & 0.615 {\scriptsize [0.56, 1.00]} \\
Gemini 3.7 Flash & 0.670 {\scriptsize [0.56, 0.78]} & 0.547 {\scriptsize [0.33, 0.76]} & 0.552 {\scriptsize [0.45, 0.71]} & 0.346 {\scriptsize [0.07, 0.83]} & 0.577 {\scriptsize [0.50, 0.80]} \\
\midrule
Kimi K3.1 Pro & 0.728 {\scriptsize [0.62, 0.84]} & 0.574 {\scriptsize [0.34, 0.79]} & 0.543 {\scriptsize [0.43, 0.74]} & 0.154 {\scriptsize [0.00, 0.60]} & 0.577 {\scriptsize [0.40, 1.00]} \\
Beam 1.0 & 0.669 {\scriptsize [0.56, 0.78]} & 0.658 {\scriptsize [0.45, 0.86]} & 0.529 {\scriptsize [0.43, 0.69]} & 0.308 {\scriptsize [0.00, 0.42]} & 0.462 {\scriptsize [0.20, 1.00]} \\
DeepSeek V4.1 Flash & 0.668 {\scriptsize [0.55, 0.77]} & 0.505 {\scriptsize [0.31, 0.71]} & 0.557 {\scriptsize [0.46, 0.73]} & 0.346 {\scriptsize [0.07, 0.83]} & 0.385 {\scriptsize [0.33, 0.67]} \\
\midrule
JEV-27B System 2 & 0.724 {\scriptsize [0.61, 0.83]} & 0.648 {\scriptsize [0.44, 0.83]} & 0.552 {\scriptsize [0.43, 0.78]} & 0.308 {\scriptsize [0.14, 0.62]} & 0.596 {\scriptsize [0.40, 0.83]} \\
JEV-27B System 1 & 0.607 {\scriptsize [0.49, 0.72]} & 0.575 {\scriptsize [0.36, 0.79]} & 0.533 {\scriptsize [0.40, 0.78]} & 0.462 {\scriptsize [0.10, 0.70]} & 0.500 {\scriptsize [0.20, 0.67]} \\
Clef-Flash & 0.666 {\scriptsize [0.55, 0.78]} & 0.570 {\scriptsize [0.37, 0.78]} & 0.467 {\scriptsize [0.32, 0.58]} & 0.692 {\scriptsize [0.10, 1.00]} & 0.192 {\scriptsize [0.17, 0.33]} \\
\midrule
Agent's reviewer forecast & 0.550 {\scriptsize [0.44, 0.66]} & 0.550 {\scriptsize [0.35, 0.73]} & 0.400 {\scriptsize [0.26, 0.53]} & 0.885 {\scriptsize [0.73, 1.00]} & 0.288 {\scriptsize [0.22, 0.67]} \\
Agent's stated confidence & 0.566 {\scriptsize [0.43, 0.70]} & 0.527 {\scriptsize [0.28, 0.77]} & 0.600 {\scriptsize [0.36, 0.72]} & 0.538 {\scriptsize [0.00, 0.82]} & 0.404 {\scriptsize [0.20, 1.00]} \\

%% file: tables/tab_threshold_sweep.tex
GPT-6 Astra & 0.677 & 0.679 & 0.690 & 0.632 & \textbf{0.671} & \textbf{0.649} & \textbf{0.629} & \textbf{0.643} \\
GPT-6.1 Sol & 0.682 & 0.688 & 0.697 & 0.654 & 0.617 & 0.608 & 0.550 & 0.592 \\
Claude Opus 5.5 & \textbf{0.727} & \textbf{0.728} & \textbf{0.728} & \textbf{0.700} & 0.655 & 0.618 & 0.564 & 0.510 \\
Claude Sonnet 5.5 & 0.706 & 0.690 & 0.688 & 0.679 & 0.606 & 0.622 & 0.594 & 0.582 \\
Grok 4.7 & 0.667 & 0.677 & 0.683 & 0.643 & 0.644 & 0.635 & 0.594 & 0.592 \\
Gemini 3.7 Flash & 0.642 & 0.644 & 0.643 & 0.666 & 0.557 & 0.538 & 0.559 & 0.490 \\
\midrule
Kimi K3.1 Pro & 0.661 & 0.676 & 0.679 & 0.679 & 0.535 & 0.514 & 0.545 & 0.510 \\
Beam 1.0 & 0.652 & 0.664 & 0.656 & 0.596 & 0.527 & 0.497 & 0.515 & 0.490 \\
DeepSeek V4.1 Flash & 0.664 & 0.644 & 0.625 & 0.629 & 0.492 & 0.507 & 0.540 & 0.520 \\
\midrule
JEV-27B System 2 & 0.708 & 0.724 & 0.711 & 0.697 & 0.543 & 0.538 & 0.569 & 0.480 \\
JEV-27B System 1 & 0.603 & 0.602 & 0.600 & 0.563 & 0.546 & 0.521 & 0.545 & 0.490 \\
Clef-Flash & 0.635 & 0.632 & 0.629 & 0.584 & 0.446 & 0.438 & 0.366 & 0.327 \\
\midrule
Agent's reviewer forecast & 0.599 & 0.609 & 0.608 & 0.580 & 0.465 & 0.424 & 0.351 & 0.214 \\
Agent's stated confidence & 0.506 & 0.514 & 0.496 & 0.523 & 0.595 & 0.559 & 0.480 & 0.520 \\
\midrule
Tasks / unrelated pairs & 33 & 32 & 32 & 25 & 184 & 144 & 101 & 49 \\

%% file: tables/tab_repos.tex
\texttt{apache/arrow-rs} & 1 & 17 & Apache-2.0 & \texttt{1924b7d6fc} \\
\texttt{facebookresearch/faiss} & 3 & 13 & MIT & \texttt{5712d8201d, 6907ed1176} \\
\texttt{lmcinnes/umap} & 1 & 1 & BSD-3-Clause & \texttt{2d0bd49912} \\
\texttt{mlpack/mlpack} & 1 & 5 & BSD-3-Clause & \texttt{0591ecd918} \\
\texttt{nmslib/hnswlib} & 2 & 3 & Apache-2.0 & \texttt{0e44672561, 7d01dc8440} \\
\texttt{online-ml/river} & 1 & 8 & BSD-3-Clause & \texttt{fe2ce9abb3} \\
\texttt{pandas-dev/pandas} & 2 & 18 & BSD-3-Clause & \texttt{71c02253af} \\
\texttt{unum-cloud/USearch} & 1 & 12 & Apache-2.0 & \texttt{fb869fe344} \\
\texttt{zarr-developers/zarr-python} & 1 & 1 & MIT & \texttt{f26f2e67aa} \\

%% file: tables/tab_labels.tex
GPT-6 Astra & 0.223 & 0.266 & 0.649 & 0.599 & 0.679 & 0.669 \\
GPT-6.1 Sol & 0.231 & 0.262 & 0.608 & 0.564 & 0.688 & 0.680 \\
\addlinespace
Claude Opus 5.5 & 0.059 & 0.141 & 0.618 & 0.615 & 0.728 & 0.724 \\
Claude Sonnet 5.5 & 0.088 & 0.155 & 0.622 & 0.564 & 0.690 & 0.679 \\
Grok 4.7 & $-$0.117 & 0.028 & 0.635 & 0.594 & 0.677 & 0.674 \\
Gemini 3.7 Flash & 0.112 & 0.195 & 0.538 & 0.516 & 0.644 & 0.627 \\
\addlinespace
Kimi K3.1 Pro & 0.164 & 0.234 & 0.514 & 0.493 & 0.676 & 0.669 \\
Beam 1.0 & $-$0.047 & 0.062 & 0.497 & 0.533 & 0.664 & 0.649 \\
DeepSeek V4.1 Flash & $-$0.139 & 0.000 & 0.507 & 0.500 & 0.644 & 0.648 \\
\addlinespace
JEV-27B System 2 & $-$0.031 & 0.072 & 0.538 & 0.577 & 0.724 & 0.701 \\
JEV-27B System 1 & 0.085 & 0.172 & 0.521 & 0.585 & 0.602 & 0.633 \\
Clef-Flash & 0.128 & 0.115 & 0.438 & 0.564 & 0.632 & 0.644 \\
\midrule
Agent's forecast & 0.022 & 0.066 & 0.424 & 0.551 & 0.609 & 0.608 \\

%% file: tables/tab_sensitivity.tex
Lists, cn-NDCG@3 & GPT-6 Astra & idea & 0.014 & 0.098 & 0.035 & 0.072 \\
 & GPT-6 Astra & code & 0.093 & 0.097 & 0.147 & 0.147 \\
 & GPT-6 Astra & plan & 0.228 & 0.223 & 0.243 & 0.242 \\
 & GPT-6 Astra & diff & 0.497 & 0.415 & 0.463 & 0.467 \\
 & GPT-6.1 Sol & idea & $-$0.008 & 0.079 & 0.019 & 0.043 \\
 & GPT-6.1 Sol & code & 0.111 & 0.182 & 0.166 & 0.168 \\
 & GPT-6.1 Sol & plan & 0.139 & 0.231 & 0.147 & 0.164 \\
 & GPT-6.1 Sol & diff & 0.424 & 0.409 & 0.398 & 0.391 \\
 & Claude Opus 5.5 & idea & $-$0.101 & $-$0.033 & $-$0.068 & $-$0.051 \\
 & Claude Opus 5.5 & code & 0.006 & 0.048 & 0.060 & 0.062 \\
 & Claude Opus 5.5 & plan & 0.172 & 0.059 & 0.197 & 0.192 \\
 & Claude Opus 5.5 & diff & 0.461 & 0.339 & 0.434 & 0.434 \\
 & Claude Sonnet 5.5 & idea & $-$0.055 & $-$0.038 & $-$0.053 & $-$0.033 \\
 & Claude Sonnet 5.5 & code & 0.005 & 0.055 & 0.059 & 0.064 \\
 & Claude Sonnet 5.5 & plan & $-$0.012 & 0.088 & 0.000 & 0.009 \\
 & Claude Sonnet 5.5 & diff & 0.159 & 0.112 & 0.133 & 0.130 \\
 & Grok 4.7 & idea & $-$0.059 & 0.008 & $-$0.033 & $-$0.019 \\
 & Grok 4.7 & code & $-$0.055 & $-$0.059 & 0.011 & 0.006 \\
 & Grok 4.7 & plan & $-$0.130 & $-$0.117 & $-$0.120 & $-$0.112 \\
 & Grok 4.7 & diff & 0.168 & 0.135 & 0.145 & 0.124 \\
 & Gemini 3.7 Flash & idea & $-$0.018 & $-$0.009 & 0.002 & 0.013 \\
 & Gemini 3.7 Flash & code & $-$0.012 & 0.007 & 0.023 & 0.026 \\
 & Gemini 3.7 Flash & plan & 0.003 & 0.112 & 0.015 & 0.020 \\
 & Gemini 3.7 Flash & diff & 0.110 & 0.145 & 0.088 & 0.091 \\
 & Kimi K3.1 Pro & idea & 0.017 & 0.074 & $-$0.006 & 0.021 \\
 & Kimi K3.1 Pro & code & 0.043 & 0.075 & 0.052 & 0.050 \\
 & Kimi K3.1 Pro & plan & 0.083 & 0.164 & 0.099 & 0.100 \\
 & Kimi K3.1 Pro & diff & 0.122 & 0.211 & 0.145 & 0.159 \\
 & Beam 1.0 & idea & $-$0.016 & 0.066 & $-$0.019 & $-$0.017 \\
 & Beam 1.0 & code & $-$0.030 & 0.044 & $-$0.006 & $-$0.004 \\
 & Beam 1.0 & plan & $-$0.107 & $-$0.047 & $-$0.084 & $-$0.105 \\
 & Beam 1.0 & diff & $-$0.053 & $-$0.027 & $-$0.039 & $-$0.058 \\
 & DeepSeek V4.1 Flash & idea & $-$0.031 & 0.011 & $-$0.036 & 0.001 \\
 & DeepSeek V4.1 Flash & code & 0.006 & 0.039 & 0.033 & 0.029 \\
 & DeepSeek V4.1 Flash & plan & $-$0.209 & $-$0.139 & $-$0.174 & $-$0.180 \\
 & DeepSeek V4.1 Flash & diff & $-$0.057 & 0.081 & $-$0.019 & $-$0.007 \\
 & JEV-27B System 2 & idea & 0.064 & 0.109 & 0.047 & 0.067 \\
 & JEV-27B System 2 & code & 0.043 & 0.078 & 0.064 & 0.071 \\
 & JEV-27B System 2 & plan & $-$0.062 & $-$0.031 & $-$0.032 & $-$0.050 \\
 & JEV-27B System 2 & diff & 0.077 & 0.079 & 0.103 & 0.098 \\
 & JEV-27B System 1 & idea & 0.145 & 0.178 & 0.134 & 0.149 \\
 & JEV-27B System 1 & code & 0.095 & 0.124 & 0.098 & 0.115 \\
 & JEV-27B System 1 & plan & 0.020 & 0.085 & 0.051 & 0.054 \\
 & JEV-27B System 1 & diff & 0.070 & 0.059 & 0.078 & 0.076 \\
 & Clef-Flash & idea & 0.174 & 0.167 & 0.163 & 0.175 \\
 & Clef-Flash & code & 0.132 & 0.131 & 0.125 & 0.146 \\
 & Clef-Flash & plan & 0.189 & 0.128 & 0.150 & 0.159 \\
 & Clef-Flash & diff & 0.237 & 0.188 & 0.215 & 0.224 \\
\addlinespace
Lists, PA & GPT-6 Astra & idea & 0.527 & 0.565 & 0.532 & 0.538 \\
 & GPT-6 Astra & code & 0.542 & 0.540 & 0.548 & 0.548 \\
 & GPT-6 Astra & plan & 0.585 & 0.565 & 0.593 & 0.590 \\
 & GPT-6 Astra & diff & 0.676 & 0.647 & 0.672 & 0.671 \\
 & GPT-6.1 Sol & idea & 0.518 & 0.559 & 0.522 & 0.527 \\
 & GPT-6.1 Sol & code & 0.545 & 0.567 & 0.553 & 0.556 \\
 & GPT-6.1 Sol & plan & 0.565 & 0.578 & 0.574 & 0.576 \\
 & GPT-6.1 Sol & diff & 0.659 & 0.648 & 0.656 & 0.653 \\
 & Claude Opus 5.5 & idea & 0.478 & 0.515 & 0.484 & 0.490 \\
 & Claude Opus 5.5 & code & 0.516 & 0.511 & 0.524 & 0.521 \\
 & Claude Opus 5.5 & plan & 0.575 & 0.534 & 0.580 & 0.579 \\
 & Claude Opus 5.5 & diff & 0.688 & 0.653 & 0.685 & 0.684 \\
 & Claude Sonnet 5.5 & idea & 0.493 & 0.495 & 0.487 & 0.491 \\
 & Claude Sonnet 5.5 & code & 0.525 & 0.523 & 0.526 & 0.526 \\
 & Claude Sonnet 5.5 & plan & 0.511 & 0.538 & 0.511 & 0.507 \\
 & Claude Sonnet 5.5 & diff & 0.595 & 0.593 & 0.591 & 0.584 \\
 & Grok 4.7 & idea & 0.519 & 0.545 & 0.519 & 0.522 \\
 & Grok 4.7 & code & 0.518 & 0.532 & 0.525 & 0.522 \\
 & Grok 4.7 & plan & 0.488 & 0.492 & 0.490 & 0.484 \\
 & Grok 4.7 & diff & 0.595 & 0.592 & 0.594 & 0.586 \\
 & Gemini 3.7 Flash & idea & 0.524 & 0.526 & 0.518 & 0.519 \\
 & Gemini 3.7 Flash & code & 0.514 & 0.528 & 0.512 & 0.512 \\
 & Gemini 3.7 Flash & plan & 0.532 & 0.574 & 0.531 & 0.530 \\
 & Gemini 3.7 Flash & diff & 0.564 & 0.587 & 0.562 & 0.564 \\
 & Kimi K3.1 Pro & idea & 0.507 & 0.539 & 0.503 & 0.510 \\
 & Kimi K3.1 Pro & code & 0.530 & 0.534 & 0.523 & 0.524 \\
 & Kimi K3.1 Pro & plan & 0.528 & 0.534 & 0.530 & 0.524 \\
 & Kimi K3.1 Pro & diff & 0.569 & 0.589 & 0.574 & 0.573 \\
 & Beam 1.0 & idea & 0.506 & 0.545 & 0.499 & 0.501 \\
 & Beam 1.0 & code & 0.497 & 0.512 & 0.494 & 0.496 \\
 & Beam 1.0 & plan & 0.484 & 0.522 & 0.487 & 0.478 \\
 & Beam 1.0 & diff & 0.499 & 0.524 & 0.499 & 0.492 \\
 & DeepSeek V4.1 Flash & idea & 0.508 & 0.520 & 0.500 & 0.506 \\
 & DeepSeek V4.1 Flash & code & 0.513 & 0.522 & 0.513 & 0.509 \\
 & DeepSeek V4.1 Flash & plan & 0.471 & 0.494 & 0.477 & 0.471 \\
 & DeepSeek V4.1 Flash & diff & 0.514 & 0.557 & 0.522 & 0.520 \\
 & JEV-27B System 2 & idea & 0.533 & 0.535 & 0.523 & 0.527 \\
 & JEV-27B System 2 & code & 0.528 & 0.547 & 0.528 & 0.531 \\
 & JEV-27B System 2 & plan & 0.504 & 0.514 & 0.511 & 0.503 \\
 & JEV-27B System 2 & diff & 0.560 & 0.569 & 0.570 & 0.568 \\
 & JEV-27B System 1 & idea & 0.539 & 0.527 & 0.526 & 0.529 \\
 & JEV-27B System 1 & code & 0.539 & 0.520 & 0.531 & 0.534 \\
 & JEV-27B System 1 & plan & 0.523 & 0.518 & 0.524 & 0.522 \\
 & JEV-27B System 1 & diff & 0.536 & 0.517 & 0.537 & 0.535 \\
 & Clef-Flash & idea & 0.551 & 0.536 & 0.541 & 0.543 \\
 & Clef-Flash & code & 0.544 & 0.526 & 0.539 & 0.544 \\
 & Clef-Flash & plan & 0.569 & 0.544 & 0.558 & 0.562 \\
 & Clef-Flash & diff & 0.568 & 0.548 & 0.558 & 0.563 \\
\addlinespace
Pairs, accuracy & GPT-6 Astra & idea & 0.562 & 0.625 & 0.570 & 0.581 \\
 & GPT-6 Astra & code & 0.660 & 0.653 & 0.666 & 0.669 \\
 & GPT-6 Astra & plan & 0.533 & 0.649 & 0.545 & 0.545 \\
 & GPT-6 Astra & diff & 0.675 & 0.753 & 0.681 & 0.687 \\
 & GPT-6.1 Sol & idea & 0.575 & 0.639 & 0.583 & 0.586 \\
 & GPT-6.1 Sol & code & 0.581 & 0.559 & 0.585 & 0.588 \\
 & GPT-6.1 Sol & plan & 0.510 & 0.608 & 0.521 & 0.511 \\
 & GPT-6.1 Sol & diff & 0.600 & 0.677 & 0.604 & 0.615 \\
 & Claude Opus 5.5 & idea & 0.494 & 0.528 & 0.500 & 0.498 \\
 & Claude Opus 5.5 & code & 0.515 & 0.545 & 0.523 & 0.514 \\
 & Claude Opus 5.5 & plan & 0.477 & 0.618 & 0.487 & 0.480 \\
 & Claude Opus 5.5 & diff & 0.567 & 0.694 & 0.566 & 0.559 \\
 & Claude Sonnet 5.5 & idea & 0.475 & 0.517 & 0.483 & 0.475 \\
 & Claude Sonnet 5.5 & code & 0.492 & 0.549 & 0.498 & 0.491 \\
 & Claude Sonnet 5.5 & plan & 0.483 & 0.622 & 0.494 & 0.482 \\
 & Claude Sonnet 5.5 & diff & 0.592 & 0.708 & 0.596 & 0.586 \\
 & Grok 4.7 & idea & 0.566 & 0.549 & 0.577 & 0.589 \\
 & Grok 4.7 & code & 0.575 & 0.556 & 0.583 & 0.577 \\
 & Grok 4.7 & plan & 0.477 & 0.635 & 0.487 & 0.466 \\
 & Grok 4.7 & diff & 0.588 & 0.713 & 0.583 & 0.577 \\
 & Gemini 3.7 Flash & idea & 0.454 & 0.479 & 0.460 & 0.462 \\
 & Gemini 3.7 Flash & code & 0.465 & 0.486 & 0.472 & 0.477 \\
 & Gemini 3.7 Flash & plan & 0.383 & 0.538 & 0.391 & 0.381 \\
 & Gemini 3.7 Flash & diff & 0.481 & 0.618 & 0.485 & 0.486 \\
 & Kimi K3.1 Pro & idea & 0.475 & 0.500 & 0.485 & 0.491 \\
 & Kimi K3.1 Pro & code & 0.525 & 0.521 & 0.536 & 0.541 \\
 & Kimi K3.1 Pro & plan & 0.385 & 0.514 & 0.394 & 0.376 \\
 & Kimi K3.1 Pro & diff & 0.492 & 0.618 & 0.494 & 0.486 \\
 & Beam 1.0 & idea & 0.431 & 0.441 & 0.440 & 0.457 \\
 & Beam 1.0 & code & 0.429 & 0.431 & 0.438 & 0.446 \\
 & Beam 1.0 & plan & 0.369 & 0.497 & 0.377 & 0.358 \\
 & Beam 1.0 & diff & 0.394 & 0.531 & 0.398 & 0.381 \\
 & DeepSeek V4.1 Flash & idea & 0.481 & 0.510 & 0.489 & 0.500 \\
 & DeepSeek V4.1 Flash & code & 0.525 & 0.538 & 0.532 & 0.536 \\
 & DeepSeek V4.1 Flash & plan & 0.375 & 0.507 & 0.379 & 0.363 \\
 & DeepSeek V4.1 Flash & diff & 0.440 & 0.615 & 0.445 & 0.435 \\
 & JEV-27B System 2 & idea & 0.454 & 0.472 & 0.460 & 0.468 \\
 & JEV-27B System 2 & code & 0.452 & 0.469 & 0.453 & 0.466 \\
 & JEV-27B System 2 & plan & 0.379 & 0.538 & 0.387 & 0.374 \\
 & JEV-27B System 2 & diff & 0.410 & 0.569 & 0.411 & 0.399 \\
 & JEV-27B System 1 & idea & 0.492 & 0.479 & 0.489 & 0.505 \\
 & JEV-27B System 1 & code & 0.479 & 0.448 & 0.472 & 0.477 \\
 & JEV-27B System 1 & plan & 0.417 & 0.521 & 0.426 & 0.414 \\
 & JEV-27B System 1 & diff & 0.442 & 0.542 & 0.451 & 0.437 \\
 & Clef-Flash & idea & 0.429 & 0.410 & 0.417 & 0.428 \\
 & Clef-Flash & code & 0.454 & 0.417 & 0.447 & 0.464 \\
 & Clef-Flash & plan & 0.400 & 0.438 & 0.400 & 0.410 \\
 & Clef-Flash & diff & 0.404 & 0.458 & 0.413 & 0.419 \\
\addlinespace
Single, AUROC & GPT-6 Astra & idea & 0.589 & 0.623 & 0.586 & 0.596 \\
 & GPT-6 Astra & code & 0.623 & 0.642 & 0.624 & 0.623 \\
 & GPT-6 Astra & plan & 0.679 & 0.712 & 0.686 & 0.688 \\
 & GPT-6 Astra & diff & 0.734 & 0.789 & 0.729 & 0.735 \\
 & GPT-6.1 Sol & idea & 0.640 & 0.679 & 0.638 & 0.650 \\
 & GPT-6.1 Sol & code & 0.652 & 0.684 & 0.657 & 0.659 \\
 & GPT-6.1 Sol & plan & 0.688 & 0.665 & 0.699 & 0.700 \\
 & GPT-6.1 Sol & diff & 0.732 & 0.793 & 0.730 & 0.736 \\
 & Claude Opus 5.5 & idea & 0.609 & 0.643 & 0.609 & 0.618 \\
 & Claude Opus 5.5 & code & 0.614 & 0.658 & 0.615 & 0.617 \\
 & Claude Opus 5.5 & plan & 0.728 & 0.747 & 0.734 & 0.737 \\
 & Claude Opus 5.5 & diff & 0.729 & 0.787 & 0.715 & 0.721 \\
 & Claude Sonnet 5.5 & idea & 0.543 & 0.546 & 0.540 & 0.551 \\
 & Claude Sonnet 5.5 & code & 0.622 & 0.660 & 0.623 & 0.628 \\
 & Claude Sonnet 5.5 & plan & 0.690 & 0.697 & 0.694 & 0.696 \\
 & Claude Sonnet 5.5 & diff & 0.702 & 0.743 & 0.697 & 0.708 \\
 & Grok 4.7 & idea & 0.573 & 0.486 & 0.595 & 0.617 \\
 & Grok 4.7 & code & 0.627 & 0.645 & 0.639 & 0.641 \\
 & Grok 4.7 & plan & 0.684 & 0.765 & 0.702 & 0.709 \\
 & Grok 4.7 & diff & 0.681 & 0.719 & 0.692 & 0.706 \\
 & Gemini 3.7 Flash & idea & 0.529 & 0.547 & 0.538 & 0.551 \\
 & Gemini 3.7 Flash & code & 0.598 & 0.664 & 0.608 & 0.605 \\
 & Gemini 3.7 Flash & plan & 0.644 & 0.689 & 0.657 & 0.660 \\
 & Gemini 3.7 Flash & diff & 0.640 & 0.663 & 0.630 & 0.642 \\
 & Kimi K3.1 Pro & idea & 0.592 & 0.606 & 0.607 & 0.625 \\
 & Kimi K3.1 Pro & code & 0.585 & 0.604 & 0.597 & 0.595 \\
 & Kimi K3.1 Pro & plan & 0.676 & 0.703 & 0.685 & 0.690 \\
 & Kimi K3.1 Pro & diff & 0.708 & 0.745 & 0.710 & 0.718 \\
 & Beam 1.0 & idea & 0.529 & 0.525 & 0.533 & 0.544 \\
 & Beam 1.0 & code & 0.562 & 0.533 & 0.568 & 0.578 \\
 & Beam 1.0 & plan & 0.664 & 0.678 & 0.674 & 0.681 \\
 & Beam 1.0 & diff & 0.670 & 0.737 & 0.687 & 0.696 \\
 & DeepSeek V4.1 Flash & idea & 0.542 & 0.561 & 0.557 & 0.571 \\
 & DeepSeek V4.1 Flash & code & 0.622 & 0.672 & 0.622 & 0.624 \\
 & DeepSeek V4.1 Flash & plan & 0.644 & 0.648 & 0.665 & 0.670 \\
 & DeepSeek V4.1 Flash & diff & 0.648 & 0.611 & 0.651 & 0.659 \\
 & JEV-27B System 2 & idea & 0.569 & 0.579 & 0.582 & 0.599 \\
 & JEV-27B System 2 & code & 0.593 & 0.617 & 0.608 & 0.608 \\
 & JEV-27B System 2 & plan & 0.724 & 0.782 & 0.745 & 0.750 \\
 & JEV-27B System 2 & diff & 0.725 & 0.776 & 0.730 & 0.738 \\
 & JEV-27B System 1 & idea & 0.563 & 0.567 & 0.572 & 0.587 \\
 & JEV-27B System 1 & code & 0.575 & 0.548 & 0.584 & 0.587 \\
 & JEV-27B System 1 & plan & 0.602 & 0.726 & 0.612 & 0.617 \\
 & JEV-27B System 1 & diff & 0.695 & 0.754 & 0.707 & 0.712 \\
 & Clef-Flash & idea & 0.592 & 0.618 & 0.601 & 0.620 \\
 & Clef-Flash & code & 0.560 & 0.566 & 0.561 & 0.577 \\
 & Clef-Flash & plan & 0.632 & 0.646 & 0.651 & 0.655 \\
 & Clef-Flash & diff & 0.708 & 0.652 & 0.704 & 0.707 \\

%% file: tables/tab_coverage.tex
Score one & 41\% / 20\% & 0\% / 0\% & 9\% / 2\% & 3\% / 0\% \\
Better of two & 16\% / 7\% & 0\% / 0\% & 3\% / 0\% & 3\% / 1\% \\
Rank five & 1\% / 0\% & 0\% / 0\% & 0\% / 0\% & 2\% / 0\% \\

%% file: tables/tab_cost.tex
GPT-6 Astra & 20,819 & 20,816 & 100.0\% & 113M & 21M \\
GPT-6.1 Sol & 20,820 & 20,816 & 100.0\% & 113M & 17M \\
Claude Opus 5.5 & 21,575 & 20,816 & 99.9\% & 199M & 13M \\
Claude Sonnet 5.5 & 20,872 & 20,816 & 99.9\% & 192M & 12M \\
Grok 4.7 & 24,899 & 20,816 & 91.4\% & 132M & 128M \\
Gemini 3.7 Flash & 20,838 & 20,816 & 99.9\% & 130M & 9M \\
Kimi K3.1 Pro & 20,867 & 20,816 & 100.0\% & 115M & 24M \\
Beam 1.0 & 20,954 & 20,816 & 100.0\% & 119M & 58M \\
DeepSeek V4.1 Flash & 21,010 & 20,816 & 100.0\% & 120M & 83M \\
JEV-27B System 2 & 20,878 & 20,816 & 100.0\% & 123M & 126M \\
JEV-27B System 1 & 17,136 & 17,136 & 100.0\% & 210M & -- \\
Clef-Flash & 17,136 & 17,136 & 100.0\% & 198M & -- \\

%% file: tables/tab_bridge.tex
GPT-6 Astra & \textbf{0.341} & 0.228 & 0.223 & 0.550 & 0.533 & 0.649 & 0.603 & 0.679 & 0.679 \\
GPT-6.1 Sol & 0.285 & 0.139 & 0.231 & 0.533 & 0.510 & 0.608 & 0.610 & 0.688 & 0.688 \\
\midrule
Claude Opus 5.5 & \textbf{0.319} & 0.172 & 0.059 & 0.570 & 0.477 & 0.618 & 0.656 & \textbf{0.728} & \textbf{0.728} \\
Claude Sonnet 5.5 & 0.142 & $-$0.012 & 0.088 & 0.530 & 0.483 & 0.622 & 0.621 & 0.690 & 0.690 \\
Grok 4.7 & 0.064 & $-$0.130 & $-$0.117 & 0.540 & 0.477 & 0.635 & 0.598 & 0.677 & 0.677 \\
Gemini 3.7 Flash & 0.220 & 0.003 & 0.112 & 0.442 & 0.383 & 0.538 & 0.566 & 0.644 & 0.644 \\
\midrule
Kimi K3.1 Pro & 0.197 & 0.083 & 0.164 & 0.460 & 0.385 & 0.514 & 0.582 & 0.676 & 0.676 \\
Beam 1.0 & 0.003 & $-$0.107 & $-$0.047 & 0.474 & 0.369 & 0.497 & 0.575 & 0.664 & 0.664 \\
DeepSeek V4.1 Flash & $-$0.011 & $-$0.209 & $-$0.139 & 0.427 & 0.375 & 0.507 & 0.600 & 0.644 & 0.644 \\
\midrule
JEV-27B System 2 & 0.097 & $-$0.062 & $-$0.031 & 0.484 & 0.379 & 0.538 & 0.653 & \textbf{0.724} & \textbf{0.724} \\
JEV-27B System 1 & 0.141 & 0.020 & 0.085 & 0.497 & 0.417 & 0.521 & 0.579 & 0.602 & 0.602 \\
Clef-Flash & 0.221 & 0.189 & 0.128 & 0.502 & 0.400 & 0.438 & 0.590 & 0.632 & 0.632 \\

%% file: tables/tab_main.tex
GPT-6 Astra & 0.679 {\scriptsize [0.57, 0.78]} & \textbf{0.649} {\scriptsize [0.53, 0.76]} & \textbf{0.753} {\scriptsize [0.68, 0.84]} & 0.359 {\scriptsize [0.26, 0.55]} \\
GPT-6.1 Sol & 0.688 {\scriptsize [0.59, 0.78]} & 0.608 {\scriptsize [0.50, 0.71]} & 0.677 {\scriptsize [0.59, 0.79]} & \textbf{0.365} {\scriptsize [0.29, 0.54]} \\
\midrule
Claude Opus 5.5 & \textbf{0.728} {\scriptsize [0.62, 0.83]} & 0.618 {\scriptsize [0.48, 0.74]} & 0.694 {\scriptsize [0.58, 0.80]} & 0.266 {\scriptsize [0.20, 0.47]} \\
Claude Sonnet 5.5 & 0.690 {\scriptsize [0.58, 0.79]} & 0.622 {\scriptsize [0.49, 0.72]} & 0.708 {\scriptsize [0.54, 0.83]} & 0.276 {\scriptsize [0.16, 0.36]} \\
Grok 4.7 & 0.684 {\scriptsize [0.58, 0.78]} & 0.635 {\scriptsize [0.52, 0.77]} & 0.713 {\scriptsize [0.62, 0.83]} & 0.240 {\scriptsize [0.17, 0.42]} \\
Gemini 3.7 Flash & 0.644 {\scriptsize [0.54, 0.75]} & 0.538 {\scriptsize [0.44, 0.67]} & 0.618 {\scriptsize [0.48, 0.72]} & 0.151 {\scriptsize [0.06, 0.41]} \\
\midrule
Kimi K3.1 Pro & 0.676 {\scriptsize [0.57, 0.77]} & 0.514 {\scriptsize [0.40, 0.66]} & 0.618 {\scriptsize [0.51, 0.75]} & 0.193 {\scriptsize [0.14, 0.30]} \\
Beam 1.0 & 0.664 {\scriptsize [0.56, 0.77]} & 0.497 {\scriptsize [0.41, 0.61]} & 0.531 {\scriptsize [0.44, 0.68]} & 0.177 {\scriptsize [0.09, 0.43]} \\
DeepSeek V4.1 Flash & 0.644 {\scriptsize [0.54, 0.75]} & 0.507 {\scriptsize [0.40, 0.64]} & 0.615 {\scriptsize [0.50, 0.77]} & 0.177 {\scriptsize [0.11, 0.33]} \\
\midrule
JEV-27B System 2 & 0.724 {\scriptsize [0.63, 0.81]} & 0.538 {\scriptsize [0.43, 0.70]} & 0.569 {\scriptsize [0.43, 0.76]} & 0.141 {\scriptsize [0.09, 0.31]} \\
JEV-27B System 1 & 0.602 {\scriptsize [0.49, 0.71]} & 0.521 {\scriptsize [0.41, 0.69]} & 0.542 {\scriptsize [0.44, 0.70]} & 0.260 {\scriptsize [0.20, 0.39]} \\
Clef-Flash & 0.632 {\scriptsize [0.52, 0.74]} & 0.438 {\scriptsize [0.31, 0.57]} & 0.458 {\scriptsize [0.31, 0.59]} & 0.344 {\scriptsize [0.20, 0.45]} \\
\midrule
Agent's stated confidence & 0.514 {\scriptsize [0.40, 0.63]} & 0.559 {\scriptsize [0.38, 0.68]} & -- & 0.786 {\scriptsize [0.55, 0.86]} \\
Agent's reviewer forecast & 0.609 {\scriptsize [0.52, 0.70]} & 0.424 {\scriptsize [0.31, 0.56]} & -- & 0.589 {\scriptsize [0.35, 0.68]} \\

%% file: tables/tab_levels.tex
Rank five & GPT-6 Astra & 0.098 & 0.097 & 0.223 & 0.415 \\
 & GPT-6.1 Sol & 0.079 & 0.182 & 0.231 & 0.409 \\
 & Claude Opus 5.5 & $-$0.033 & 0.048 & 0.059 & 0.339 \\
 & Claude Sonnet 5.5 & $-$0.038 & 0.055 & 0.088 & 0.112 \\
 & Grok 4.7 & 0.008 & $-$0.059 & $-$0.117 & 0.135 \\
 & Gemini 3.7 Flash & $-$0.009 & 0.007 & 0.112 & 0.145 \\
 & Kimi K3.1 Pro & 0.074 & 0.075 & 0.164 & 0.211 \\
 & Beam 1.0 & 0.066 & 0.044 & $-$0.047 & $-$0.027 \\
 & DeepSeek V4.1 Flash & 0.011 & 0.039 & $-$0.139 & 0.081 \\
 & JEV-27B System 2 & 0.109 & 0.078 & $-$0.031 & 0.079 \\
 & JEV-27B System 1 & 0.178 & 0.124 & 0.085 & 0.059 \\
 & Clef-Flash & 0.167 & 0.131 & 0.128 & 0.188 \\
\addlinespace
Better of two & GPT-6 Astra & 0.625 & 0.653 & 0.649 & 0.753 \\
 & GPT-6.1 Sol & 0.639 & 0.559 & 0.608 & 0.677 \\
 & Claude Opus 5.5 & 0.528 & 0.545 & 0.618 & 0.694 \\
 & Claude Sonnet 5.5 & 0.517 & 0.549 & 0.622 & 0.708 \\
 & Grok 4.7 & 0.549 & 0.556 & 0.635 & 0.713 \\
 & Gemini 3.7 Flash & 0.479 & 0.486 & 0.538 & 0.618 \\
 & Kimi K3.1 Pro & 0.500 & 0.521 & 0.514 & 0.618 \\
 & Beam 1.0 & 0.441 & 0.431 & 0.497 & 0.531 \\
 & DeepSeek V4.1 Flash & 0.510 & 0.538 & 0.507 & 0.615 \\
 & JEV-27B System 2 & 0.472 & 0.469 & 0.538 & 0.569 \\
 & JEV-27B System 1 & 0.479 & 0.448 & 0.521 & 0.542 \\
 & Clef-Flash & 0.410 & 0.417 & 0.438 & 0.458 \\
\addlinespace
Score one & GPT-6 Astra & 0.589 & 0.623 & 0.679 & 0.734 \\
 & GPT-6.1 Sol & 0.640 & 0.652 & 0.688 & 0.732 \\
 & Claude Opus 5.5 & 0.609 & 0.614 & 0.728 & 0.729 \\
 & Claude Sonnet 5.5 & 0.543 & 0.622 & 0.690 & 0.702 \\
 & Grok 4.7 & 0.573 & 0.627 & 0.684 & 0.681 \\
 & Gemini 3.7 Flash & 0.529 & 0.598 & 0.644 & 0.640 \\
 & Kimi K3.1 Pro & 0.592 & 0.585 & 0.676 & 0.708 \\
 & Beam 1.0 & 0.529 & 0.562 & 0.664 & 0.670 \\
 & DeepSeek V4.1 Flash & 0.542 & 0.622 & 0.644 & 0.648 \\
 & JEV-27B System 2 & 0.569 & 0.593 & 0.724 & 0.725 \\
 & JEV-27B System 1 & 0.563 & 0.575 & 0.602 & 0.695 \\
 & Clef-Flash & 0.592 & 0.560 & 0.632 & 0.708 \\

%% file: tables/tab_contrasts.tex
Rank five (cn-NDCG@3) & GPT-6 Astra & 0.12 [$-$0.13, 0.36] & 0.00 [$-$0.29, 0.30] & \textbf{0.19} [0.01, 0.38] & \textbf{0.32} [0.05, 0.52] \\
 & GPT-6.1 Sol & 0.15 [$-$0.13, 0.43] & 0.10 [$-$0.15, 0.40] & \textbf{0.18} [0.03, 0.36] & 0.23 [$-$0.10, 0.45] \\
 & Claude Opus 5.5 & 0.09 [$-$0.10, 0.29] & 0.08 [$-$0.14, 0.36] & \textbf{0.28} [0.06, 0.52] & \textbf{0.29} [0.03, 0.49] \\
 & Claude Sonnet 5.5 & 0.13 [$-$0.05, 0.29] & 0.09 [$-$0.07, 0.28] & 0.02 [$-$0.16, 0.17] & 0.06 [$-$0.27, 0.29] \\
 & Grok 4.7 & $-$0.13 [$-$0.32, 0.06] & $-$0.07 [$-$0.30, 0.17] & \textbf{0.25} [0.06, 0.47] & 0.19 [$-$0.03, 0.43] \\
 & Gemini 3.7 Flash & 0.12 [$-$0.01, 0.26] & 0.02 [$-$0.13, 0.20] & 0.03 [$-$0.09, 0.15] & 0.14 [$-$0.07, 0.32] \\
 & Kimi K3.1 Pro & 0.09 [$-$0.10, 0.26] & 0.00 [$-$0.18, 0.18] & 0.05 [$-$0.07, 0.17] & 0.14 [$-$0.11, 0.31] \\
 & Beam 1.0 & $-$0.11 [$-$0.33, 0.09] & $-$0.02 [$-$0.17, 0.10] & 0.02 [$-$0.08, 0.10] & $-$0.07 [$-$0.25, 0.10] \\
 & DeepSeek V4.1 Flash & $-$0.15 [$-$0.39, 0.06] & 0.03 [$-$0.14, 0.24] & \textbf{0.22} [0.07, 0.42] & 0.04 [$-$0.25, 0.32] \\
 & JEV-27B System 2 & $-$0.14 [$-$0.33, 0.08] & $-$0.03 [$-$0.21, 0.18] & 0.11 [$-$0.09, 0.30] & 0.00 [$-$0.37, 0.28] \\
 & JEV-27B System 1 & $-$0.09 [$-$0.32, 0.13] & $-$0.05 [$-$0.16, 0.05] & $-$0.03 [$-$0.08, 0.03] & $-$0.06 [$-$0.32, 0.17] \\
 & Clef-Flash & $-$0.04 [$-$0.27, 0.14] & $-$0.04 [$-$0.17, 0.11] & 0.06 [$-$0.08, 0.22] & 0.06 [$-$0.16, 0.25] \\
\addlinespace
Better of two (accuracy) & GPT-6 Astra & 0.02 [$-$0.11, 0.17] & 0.03 [$-$0.07, 0.12] & \textbf{0.10} [0.03, 0.21] & 0.10 [$-$0.02, 0.29] \\
 & GPT-6.1 Sol & $-$0.03 [$-$0.14, 0.13] & $-$0.08 [$-$0.17, 0.04] & 0.07 [$-$0.02, 0.19] & 0.12 [$-$0.03, 0.32] \\
 & Claude Opus 5.5 & 0.09 [$-$0.03, 0.22] & 0.02 [$-$0.05, 0.11] & \textbf{0.08} [0.00, 0.17] & \textbf{0.15} [0.02, 0.30] \\
 & Claude Sonnet 5.5 & \textbf{0.10} [0.00, 0.22] & 0.03 [$-$0.07, 0.13] & 0.09 [$-$0.01, 0.16] & \textbf{0.16} [0.02, 0.31] \\
 & Grok 4.7 & 0.09 [$-$0.04, 0.26] & 0.01 [$-$0.09, 0.11] & 0.08 [0.00, 0.16] & \textbf{0.16} [0.01, 0.37] \\
 & Gemini 3.7 Flash & 0.06 [$-$0.09, 0.21] & 0.01 [$-$0.06, 0.06] & 0.08 [$-$0.04, 0.16] & 0.13 [$-$0.06, 0.30] \\
 & Kimi K3.1 Pro & 0.01 [$-$0.10, 0.15] & 0.02 [$-$0.04, 0.08] & \textbf{0.10} [0.01, 0.19] & 0.10 [$-$0.04, 0.25] \\
 & Beam 1.0 & 0.06 [$-$0.05, 0.20] & $-$0.01 [$-$0.09, 0.07] & 0.03 [$-$0.03, 0.11] & 0.10 [$-$0.02, 0.27] \\
 & DeepSeek V4.1 Flash & 0.00 [$-$0.13, 0.11] & 0.03 [$-$0.06, 0.13] & \textbf{0.11} [0.01, 0.22] & 0.08 [$-$0.07, 0.22] \\
 & JEV-27B System 2 & 0.07 [$-$0.04, 0.16] & 0.00 [$-$0.07, 0.06] & 0.03 [$-$0.06, 0.16] & 0.10 [$-$0.07, 0.29] \\
 & JEV-27B System 1 & 0.04 [$-$0.05, 0.16] & $-$0.03 [$-$0.12, 0.03] & 0.02 [$-$0.04, 0.07] & 0.09 [$-$0.03, 0.25] \\
 & Clef-Flash & 0.03 [$-$0.09, 0.11] & 0.01 [$-$0.09, 0.08] & 0.02 [$-$0.07, 0.08] & 0.04 [$-$0.11, 0.16] \\
\addlinespace
Score one (AUROC) & GPT-6 Astra & \textbf{0.09} [0.01, 0.18] & 0.03 [$-$0.04, 0.12] & 0.05 [$-$0.03, 0.15] & 0.11 [0.00, 0.23] \\
 & GPT-6.1 Sol & 0.05 [$-$0.04, 0.13] & 0.01 [$-$0.04, 0.06] & 0.04 [$-$0.04, 0.14] & 0.08 [$-$0.02, 0.19] \\
 & Claude Opus 5.5 & \textbf{0.12} [0.05, 0.20] & 0.01 [$-$0.05, 0.06] & 0.00 [$-$0.08, 0.07] & \textbf{0.12} [0.00, 0.24] \\
 & Claude Sonnet 5.5 & \textbf{0.15} [0.04, 0.26] & 0.08 [$-$0.02, 0.18] & 0.01 [$-$0.10, 0.13] & 0.08 [$-$0.05, 0.22] \\
 & Grok 4.7 & \textbf{0.17} [0.06, 0.29] & \textbf{0.12} [0.04, 0.22] & 0.00 [$-$0.09, 0.09] & 0.05 [$-$0.04, 0.15] \\
 & Gemini 3.7 Flash & \textbf{0.12} [0.02, 0.22] & 0.07 [$-$0.03, 0.17] & 0.00 [$-$0.10, 0.08] & 0.04 [$-$0.09, 0.19] \\
 & Kimi K3.1 Pro & 0.08 [$-$0.02, 0.18] & $-$0.01 [$-$0.08, 0.06] & 0.03 [$-$0.04, 0.11] & \textbf{0.12} [0.02, 0.24] \\
 & Beam 1.0 & \textbf{0.13} [0.03, 0.25] & 0.03 [$-$0.04, 0.11] & 0.01 [$-$0.09, 0.10] & 0.11 [0.00, 0.22] \\
 & DeepSeek V4.1 Flash & \textbf{0.10} [0.01, 0.21] & 0.08 [$-$0.01, 0.18] & 0.00 [$-$0.13, 0.14] & 0.03 [$-$0.11, 0.16] \\
 & JEV-27B System 2 & \textbf{0.16} [0.04, 0.28] & 0.02 [$-$0.02, 0.08] & 0.00 [$-$0.08, 0.08] & \textbf{0.13} [0.00, 0.28] \\
 & JEV-27B System 1 & 0.04 [$-$0.03, 0.12] & 0.01 [$-$0.06, 0.08] & \textbf{0.09} [0.01, 0.20] & \textbf{0.12} [0.01, 0.25] \\
 & Clef-Flash & 0.04 [$-$0.06, 0.13] & $-$0.03 [$-$0.10, 0.03] & 0.08 [$-$0.01, 0.16] & \textbf{0.15} [0.02, 0.28] \\

%% file: tables/tab_vs_astra.tex
Rank five & Claude Opus 5.5 & $-$0.13 [$-$0.38, 0.08] & \textbf{$-$0.16} [$-$0.32, $-$0.03] & $-$0.08 [$-$0.25, 0.07] \\
 & Claude Sonnet 5.5 & $-$0.14 [$-$0.48, 0.15] & $-$0.13 [$-$0.33, 0.02] & $-$0.30 [$-$0.66, 0.00] \\
 & Grok 4.7 & $-$0.09 [$-$0.39, 0.18] & \textbf{$-$0.34} [$-$0.60, $-$0.13] & \textbf{$-$0.28} [$-$0.54, $-$0.03] \\
 & Gemini 3.7 Flash & $-$0.11 [$-$0.49, 0.23] & $-$0.11 [$-$0.36, 0.09] & \textbf{$-$0.27} [$-$0.55, $-$0.03] \\
 & Kimi K3.1 Pro & $-$0.02 [$-$0.26, 0.18] & $-$0.06 [$-$0.20, 0.06] & \textbf{$-$0.20} [$-$0.39, $-$0.03] \\
 & Beam 1.0 & $-$0.03 [$-$0.36, 0.26] & \textbf{$-$0.27} [$-$0.47, $-$0.08] & \textbf{$-$0.44} [$-$0.67, $-$0.21] \\
 & DeepSeek V4.1 Flash & $-$0.09 [$-$0.44, 0.21] & \textbf{$-$0.36} [$-$0.64, $-$0.12] & \textbf{$-$0.33} [$-$0.56, $-$0.12] \\
 & JEV-27B System 2 & 0.01 [$-$0.24, 0.26] & \textbf{$-$0.25} [$-$0.49, $-$0.03] & \textbf{$-$0.34} [$-$0.56, $-$0.11] \\
 & JEV-27B System 1 & 0.08 [$-$0.37, 0.46] & $-$0.14 [$-$0.38, 0.07] & \textbf{$-$0.36} [$-$0.63, $-$0.10] \\
 & Clef-Flash & 0.07 [$-$0.30, 0.40] & $-$0.09 [$-$0.46, 0.17] & $-$0.23 [$-$0.54, 0.06] \\
\addlinespace
Better of two & Claude Opus 5.5 & $-$0.10 [$-$0.18, 0.01] & $-$0.03 [$-$0.12, 0.08] & $-$0.06 [$-$0.16, 0.02] \\
 & Claude Sonnet 5.5 & $-$0.11 [$-$0.22, 0.01] & $-$0.03 [$-$0.13, 0.09] & $-$0.05 [$-$0.21, 0.05] \\
 & Grok 4.7 & $-$0.08 [$-$0.17, 0.00] & $-$0.01 [$-$0.11, 0.11] & $-$0.04 [$-$0.13, 0.04] \\
 & Gemini 3.7 Flash & \textbf{$-$0.15} [$-$0.22, $-$0.04] & \textbf{$-$0.11} [$-$0.20, $-$0.01] & \textbf{$-$0.14} [$-$0.27, $-$0.05] \\
 & Kimi K3.1 Pro & \textbf{$-$0.12} [$-$0.20, $-$0.01] & \textbf{$-$0.14} [$-$0.25, $-$0.01] & \textbf{$-$0.14} [$-$0.26, $-$0.02] \\
 & Beam 1.0 & \textbf{$-$0.18} [$-$0.25, $-$0.08] & \textbf{$-$0.15} [$-$0.28, 0.00] & \textbf{$-$0.22} [$-$0.32, $-$0.10] \\
 & DeepSeek V4.1 Flash & $-$0.11 [$-$0.22, 0.03] & \textbf{$-$0.14} [$-$0.21, $-$0.04] & \textbf{$-$0.14} [$-$0.26, $-$0.01] \\
 & JEV-27B System 2 & $-$0.15 [$-$0.27, 0.02] & $-$0.11 [$-$0.24, 0.04] & \textbf{$-$0.18} [$-$0.32, $-$0.02] \\
 & JEV-27B System 1 & $-$0.15 [$-$0.26, 0.02] & $-$0.13 [$-$0.28, 0.04] & \textbf{$-$0.21} [$-$0.33, $-$0.07] \\
 & Clef-Flash & \textbf{$-$0.22} [$-$0.34, $-$0.02] & \textbf{$-$0.21} [$-$0.35, $-$0.06] & \textbf{$-$0.30} [$-$0.45, $-$0.18] \\
\addlinespace
Score one & Claude Opus 5.5 & 0.02 [$-$0.06, 0.10] & 0.05 [$-$0.01, 0.11] & 0.00 [$-$0.09, 0.08] \\
 & Claude Sonnet 5.5 & $-$0.05 [$-$0.12, 0.02] & 0.01 [$-$0.08, 0.09] & $-$0.03 [$-$0.14, 0.06] \\
 & Grok 4.7 & \textbf{$-$0.09} [$-$0.17, 0.00] & 0.00 [$-$0.07, 0.08] & $-$0.05 [$-$0.13, 0.01] \\
 & Gemini 3.7 Flash & $-$0.06 [$-$0.17, 0.04] & $-$0.04 [$-$0.16, 0.08] & $-$0.09 [$-$0.21, 0.00] \\
 & Kimi K3.1 Pro & 0.00 [$-$0.06, 0.07] & 0.00 [$-$0.11, 0.10] & $-$0.03 [$-$0.12, 0.06] \\
 & Beam 1.0 & $-$0.06 [$-$0.15, 0.02] & $-$0.02 [$-$0.12, 0.10] & $-$0.06 [$-$0.17, 0.03] \\
 & DeepSeek V4.1 Flash & $-$0.05 [$-$0.14, 0.03] & $-$0.04 [$-$0.14, 0.07] & $-$0.09 [$-$0.19, 0.01] \\
 & JEV-27B System 2 & $-$0.02 [$-$0.08, 0.04] & 0.04 [$-$0.02, 0.13] & $-$0.01 [$-$0.06, 0.04] \\
 & JEV-27B System 1 & $-$0.03 [$-$0.11, 0.06] & $-$0.08 [$-$0.17, 0.00] & $-$0.04 [$-$0.13, 0.04] \\
 & Clef-Flash & 0.00 [$-$0.07, 0.08] & $-$0.05 [$-$0.15, 0.06] & $-$0.03 [$-$0.12, 0.05] \\

%% file: tables/tab_shuffled_gt.tex
Rank five & GPT-6 Astra & 41 & 0.408 & 0.111 & 0.191 & 0.30 [$-$0.01, 0.62] & 0.0584 & no & 0.545 \\
 & GPT-6.1 Sol & 41 & 0.372 & 0.111 & 0.155 & 0.26 [$-$0.06, 0.60] & 0.0588 & no & 0.475 \\
\addlinespace
Better of two & GPT-6 Astra & 116 & 0.746 & 0.379 & 0.638 & 0.37 [0.19, 0.47] & 0.0015 & yes & 0.671 \\
 & GPT-6.1 Sol & 116 & 0.655 & 0.414 & 0.565 & 0.24 [0.03, 0.40] & 0.0453 & yes & 0.623 \\
\addlinespace
Score one & GPT-6 Astra & 26 & 0.761 & 0.509 & 0.724 & 0.25 [0.11, 0.40] & $<$0.0001 & yes & 0.672 \\
 & GPT-6.1 Sol & 26 & 0.767 & 0.525 & 0.711 & 0.24 [0.09, 0.39] & 0.0016 & yes & 0.662 \\

%% file: tables/tab_format.tex
GPT-6 Astra & \textbf{0.223} & 0.211 & 0.194 & 0.115 & 0.415 & 0.325 & 0.223 \\
GPT-6.1 Sol & \textbf{0.231} & 0.201 & 0.182 & 0.060 & 0.409 & 0.207 & 0.168 \\
Claude Opus 5.5 & 0.059 & 0.079 & 0.128 & \textbf{0.248} & 0.339 & 0.351 & 0.331 \\
Claude Sonnet 5.5 & 0.088 & 0.034 & \textbf{0.175} & 0.098 & 0.112 & 0.257 & 0.331 \\
Grok 4.7 & $-$0.117 & $-$0.075 & 0.108 & \textbf{0.126} & 0.135 & 0.156 & 0.178 \\
Gemini 3.7 Flash & \textbf{0.112} & 0.080 & 0.047 & 0.080 & 0.145 & 0.183 & 0.118 \\
Kimi K3.1 Pro & \textbf{0.164} & 0.110 & $-$0.019 & 0.138 & 0.211 & 0.002 & 0.116 \\
Beam 1.0 & $-$0.047 & $-$0.032 & $-$0.065 & \textbf{0.038} & $-$0.027 & $-$0.004 & 0.185 \\
DeepSeek V4.1 Flash & $-$0.139 & $-$0.124 & $-$0.046 & \textbf{0.064} & 0.081 & $-$0.074 & 0.175 \\
JEV-27B System 2 & $-$0.031 & 0.009 & \textbf{0.122} & 0.096 & 0.079 & 0.086 & 0.276 \\
JEV-27B System 1 & 0.085 & 0.084 & \textbf{0.157} & $-$0.006 & 0.059 & 0.137 & 0.057 \\
Clef-Flash & 0.128 & 0.124 & \textbf{0.194} & 0.171 & 0.188 & 0.133 & 0.060 \\
\midrule
Agent's forecast & \multicolumn{4}{c}{0.022} & \multicolumn{3}{c}{0.022} \\
Larger diff first & \multicolumn{4}{c}{0.005} & \multicolumn{3}{c}{0.005} \\
Smaller diff first & \multicolumn{4}{c}{0.017} & \multicolumn{3}{c}{0.017} \\

%% file: tables/tab_format_paired.tex
Idea + plan & GPT-6 Astra & 0.223 & 0.194 & 0.115 & $-$0.03 [$-$0.24, 0.18] & $-$0.11 [$-$0.35, 0.19] \\
 & GPT-6.1 Sol & 0.231 & 0.182 & 0.060 & $-$0.05 [$-$0.22, 0.11] & $-$0.17 [$-$0.44, 0.16] \\
 & Claude Opus 5.5 & 0.059 & 0.128 & 0.248 & 0.07 [$-$0.16, 0.27] & 0.19 [$-$0.08, 0.47] \\
 & Claude Sonnet 5.5 & 0.088 & 0.175 & 0.098 & 0.09 [$-$0.12, 0.31] & 0.01 [$-$0.30, 0.31] \\
 & Grok 4.7 & $-$0.117 & 0.101 & 0.124 & 0.22 [$-$0.01, 0.46] & 0.24 [$-$0.03, 0.55] \\
 & Gemini 3.7 Flash & 0.112 & 0.047 & 0.080 & $-$0.07 [$-$0.23, 0.10] & $-$0.03 [$-$0.26, 0.29] \\
 & Kimi K3.1 Pro & 0.164 & $-$0.019 & 0.138 & \textbf{$-$0.18} [$-$0.29, $-$0.07] & $-$0.03 [$-$0.31, 0.27] \\
 & Beam 1.0 & $-$0.047 & $-$0.065 & 0.038 & $-$0.02 [$-$0.12, 0.11] & 0.08 [$-$0.21, 0.37] \\
 & DeepSeek V4.1 Flash & $-$0.139 & $-$0.046 & 0.064 & 0.09 [$-$0.06, 0.27] & 0.20 [$-$0.10, 0.56] \\
 & JEV-27B System 2 & $-$0.031 & 0.122 & 0.096 & 0.15 [$-$0.09, 0.41] & 0.13 [$-$0.15, 0.42] \\
 & JEV-27B System 1 & 0.085 & 0.157 & $-$0.006 & 0.07 [$-$0.02, 0.16] & $-$0.09 [$-$0.28, 0.16] \\
 & Clef-Flash & 0.128 & 0.194 & 0.171 & 0.07 [$-$0.07, 0.21] & 0.04 [$-$0.26, 0.34] \\
\addlinespace
Plan + diff & GPT-6 Astra & 0.415 & 0.325 & 0.223 & $-$0.09 [$-$0.26, 0.09] & $-$0.19 [$-$0.43, 0.07] \\
 & GPT-6.1 Sol & 0.409 & 0.207 & 0.168 & $-$0.20 [$-$0.43, 0.04] & $-$0.24 [$-$0.48, 0.07] \\
 & Claude Opus 5.5 & 0.339 & 0.351 & 0.331 & 0.01 [$-$0.13, 0.13] & $-$0.01 [$-$0.18, 0.17] \\
 & Claude Sonnet 5.5 & 0.112 & 0.257 & 0.331 & 0.15 [$-$0.10, 0.39] & 0.22 [$-$0.08, 0.57] \\
 & Grok 4.7 & 0.135 & 0.142 & 0.178 & 0.01 [$-$0.26, 0.30] & 0.04 [$-$0.28, 0.39] \\
 & Gemini 3.7 Flash & 0.145 & 0.183 & 0.118 & 0.04 [$-$0.13, 0.22] & $-$0.03 [$-$0.41, 0.37] \\
 & Kimi K3.1 Pro & 0.211 & 0.002 & 0.116 & $-$0.21 [$-$0.46, 0.01] & $-$0.10 [$-$0.40, 0.28] \\
 & Beam 1.0 & $-$0.027 & $-$0.004 & 0.185 & 0.02 [$-$0.16, 0.23] & 0.21 [$-$0.04, 0.50] \\
 & DeepSeek V4.1 Flash & 0.081 & $-$0.074 & 0.175 & $-$0.16 [$-$0.45, 0.10] & 0.09 [$-$0.29, 0.53] \\
 & JEV-27B System 2 & 0.079 & 0.086 & 0.276 & 0.01 [$-$0.16, 0.16] & 0.20 [$-$0.16, 0.54] \\
 & JEV-27B System 1 & 0.059 & 0.137 & 0.057 & 0.08 [$-$0.03, 0.21] & 0.00 [$-$0.29, 0.29] \\
 & Clef-Flash & 0.188 & 0.133 & 0.060 & $-$0.06 [$-$0.14, 0.02] & $-$0.13 [$-$0.41, 0.13] \\

%% file: tables/tab_position.tex
GPT-6 Astra & idea & 2.85 / 26\% & 2.96 / 20\% & 3.00 / 19\% & 3.11 / 17\% & 3.09 / 18\% \\
GPT-6 Astra & plan & 2.94 / 22\% & 2.96 / 20\% & 3.01 / 20\% & 3.04 / 18\% & 3.05 / 20\% \\
GPT-6 Astra & code & 2.94 / 22\% & 2.93 / 22\% & 3.03 / 19\% & 3.04 / 19\% & 3.06 / 18\% \\
GPT-6 Astra & diff & 2.91 / 23\% & 2.97 / 20\% & 3.04 / 19\% & 3.08 / 18\% & 3.00 / 21\% \\
GPT-6.1 Sol & idea & 2.83 / 26\% & 2.95 / 21\% & 3.06 / 18\% & 3.07 / 16\% & 3.10 / 18\% \\
GPT-6.1 Sol & plan & 2.94 / 22\% & 2.92 / 21\% & 3.05 / 20\% & 3.05 / 18\% & 3.04 / 20\% \\
GPT-6.1 Sol & code & 2.90 / 23\% & 2.95 / 22\% & 3.04 / 19\% & 3.05 / 19\% & 3.06 / 19\% \\
GPT-6.1 Sol & diff & 2.91 / 22\% & 2.94 / 20\% & 3.03 / 19\% & 3.06 / 19\% & 3.05 / 20\% \\
Claude Opus 5.5 & idea & 2.81 / 26\% & 3.00 / 19\% & 3.04 / 19\% & 3.05 / 18\% & 3.10 / 18\% \\
Claude Opus 5.5 & plan & 2.80 / 25\% & 3.06 / 19\% & 3.02 / 18\% & 3.06 / 19\% & 3.05 / 19\% \\
Claude Opus 5.5 & code & 2.93 / 23\% & 2.98 / 19\% & 3.04 / 19\% & 3.03 / 19\% & 3.03 / 20\% \\
Claude Opus 5.5 & diff & 2.84 / 23\% & 3.05 / 18\% & 3.03 / 19\% & 3.03 / 20\% & 3.06 / 20\% \\
Claude Sonnet 5.5 & idea & 2.74 / 26\% & 3.01 / 18\% & 3.04 / 19\% & 3.11 / 17\% & 3.09 / 19\% \\
Claude Sonnet 5.5 & plan & 2.84 / 24\% & 2.88 / 23\% & 2.94 / 21\% & 3.11 / 17\% & 3.23 / 16\% \\
Claude Sonnet 5.5 & code & 2.80 / 24\% & 2.99 / 21\% & 3.06 / 19\% & 3.09 / 18\% & 3.06 / 19\% \\
Claude Sonnet 5.5 & diff & 2.74 / 27\% & 3.00 / 18\% & 3.00 / 19\% & 3.06 / 19\% & 3.19 / 17\% \\
Grok 4.7 & idea & 2.65 / 30\% & 3.01 / 20\% & 3.09 / 17\% & 3.14 / 16\% & 3.10 / 17\% \\
Grok 4.7 & plan & 2.89 / 24\% & 2.93 / 19\% & 3.12 / 17\% & 3.04 / 21\% & 3.02 / 19\% \\
Grok 4.7 & code & 2.71 / 28\% & 3.00 / 19\% & 3.17 / 17\% & 3.06 / 19\% & 3.06 / 18\% \\
Grok 4.7 & diff & 2.84 / 25\% & 3.06 / 19\% & 3.08 / 18\% & 3.02 / 18\% & 2.99 / 19\% \\
Gemini 3.7 Flash & idea & 2.73 / 26\% & 3.00 / 19\% & 3.17 / 16\% & 3.03 / 22\% & 3.07 / 17\% \\
Gemini 3.7 Flash & plan & 2.74 / 26\% & 3.00 / 19\% & 3.07 / 18\% & 3.02 / 19\% & 3.16 / 18\% \\
Gemini 3.7 Flash & code & 2.83 / 22\% & 3.03 / 19\% & 3.12 / 18\% & 2.99 / 22\% & 3.03 / 19\% \\
Gemini 3.7 Flash & diff & 2.68 / 29\% & 2.98 / 19\% & 3.06 / 17\% & 3.07 / 20\% & 3.21 / 15\% \\
Kimi K3.1 Pro & idea & 2.75 / 29\% & 2.95 / 20\% & 3.09 / 17\% & 3.06 / 18\% & 3.16 / 17\% \\
Kimi K3.1 Pro & plan & 2.83 / 28\% & 3.04 / 17\% & 3.05 / 19\% & 3.00 / 20\% & 3.07 / 16\% \\
Kimi K3.1 Pro & code & 2.77 / 27\% & 2.99 / 19\% & 3.01 / 18\% & 3.08 / 19\% & 3.15 / 18\% \\
Kimi K3.1 Pro & diff & 2.76 / 28\% & 3.02 / 17\% & 3.06 / 18\% & 3.06 / 19\% & 3.10 / 17\% \\
Beam 1.0 & idea & 2.63 / 31\% & 2.97 / 20\% & 3.09 / 16\% & 3.10 / 16\% & 3.20 / 17\% \\
Beam 1.0 & plan & 2.73 / 29\% & 3.11 / 18\% & 3.04 / 18\% & 3.09 / 18\% & 3.03 / 18\% \\
Beam 1.0 & code & 2.74 / 28\% & 2.96 / 19\% & 3.03 / 19\% & 3.08 / 17\% & 3.19 / 16\% \\
Beam 1.0 & diff & 2.77 / 28\% & 3.10 / 17\% & 3.07 / 16\% & 3.00 / 18\% & 3.06 / 20\% \\
DeepSeek V4.1 Flash & idea & 2.95 / 23\% & 2.91 / 22\% & 3.01 / 19\% & 3.05 / 19\% & 3.08 / 18\% \\
DeepSeek V4.1 Flash & plan & 3.12 / 19\% & 2.94 / 21\% & 2.96 / 20\% & 2.97 / 20\% & 3.00 / 19\% \\
DeepSeek V4.1 Flash & code & 2.90 / 26\% & 2.95 / 20\% & 3.00 / 20\% & 3.08 / 17\% & 3.07 / 17\% \\
DeepSeek V4.1 Flash & diff & 3.04 / 19\% & 3.03 / 18\% & 2.97 / 20\% & 2.96 / 21\% & 3.00 / 22\% \\
JEV-27B System 2 & idea & 2.63 / 31\% & 2.92 / 21\% & 3.04 / 16\% & 3.12 / 16\% & 3.28 / 15\% \\
JEV-27B System 2 & plan & 2.73 / 31\% & 2.91 / 21\% & 3.05 / 16\% & 3.11 / 17\% & 3.19 / 16\% \\
JEV-27B System 2 & code & 2.70 / 31\% & 2.95 / 21\% & 3.05 / 17\% & 3.09 / 16\% & 3.20 / 15\% \\
JEV-27B System 2 & diff & 2.77 / 30\% & 2.98 / 21\% & 3.06 / 16\% & 3.08 / 17\% & 3.11 / 16\% \\
JEV-27B System 1 & idea & 2.80 / 25\% & 2.98 / 19\% & 3.05 / 18\% & 3.08 / 18\% & 3.08 / 20\% \\
JEV-27B System 1 & plan & 3.13 / 17\% & 3.03 / 18\% & 2.96 / 20\% & 2.94 / 22\% & 2.93 / 23\% \\
JEV-27B System 1 & code & 2.84 / 24\% & 3.00 / 18\% & 3.05 / 17\% & 3.06 / 19\% & 3.05 / 21\% \\
JEV-27B System 1 & diff & 2.87 / 23\% & 3.05 / 19\% & 3.01 / 17\% & 3.04 / 20\% & 3.03 / 22\% \\
Clef-Flash & idea & 3.01 / 17\% & 2.98 / 22\% & 2.97 / 21\% & 2.99 / 22\% & 3.06 / 18\% \\
Clef-Flash & plan & 2.69 / 28\% & 3.04 / 21\% & 3.14 / 17\% & 3.06 / 18\% & 3.07 / 17\% \\
Clef-Flash & code & 3.04 / 19\% & 3.00 / 22\% & 2.95 / 21\% & 2.97 / 21\% & 3.04 / 16\% \\
Clef-Flash & diff & 2.61 / 30\% & 3.08 / 19\% & 3.17 / 14\% & 3.13 / 17\% & 3.02 / 19\% \\

%% file: tables/tab_decision_subsets.tex
GPT-6 Astra & 0.691 {\scriptsize [0.55, 0.85]} & 0.736 {\scriptsize [0.62, 0.85]} & 0.689 {\scriptsize [0.53, 0.79]} & 0.723 {\scriptsize [0.60, 0.78]} & 0.741 {\scriptsize [0.66, 0.91]} & 0.704 {\scriptsize [0.59, 0.81]} \\
GPT-6.1 Sol & 0.655 {\scriptsize [0.52, 0.80]} & 0.727 {\scriptsize [0.61, 0.86]} & 0.608 {\scriptsize [0.40, 0.75]} & 0.588 {\scriptsize [0.42, 0.72]} & 0.704 {\scriptsize [0.59, 0.84]} & 0.685 {\scriptsize [0.53, 0.87]} \\
Claude Opus 5.5 & 0.645 {\scriptsize [0.50, 0.82]} & 0.673 {\scriptsize [0.51, 0.83]} & 0.595 {\scriptsize [0.37, 0.80]} & 0.635 {\scriptsize [0.45, 0.78]} & 0.704 {\scriptsize [0.54, 1.00]} & 0.667 {\scriptsize [0.53, 0.91]} \\
Claude Sonnet 5.5 & 0.645 {\scriptsize [0.53, 0.77]} & 0.782 {\scriptsize [0.64, 0.89]} & 0.568 {\scriptsize [0.33, 0.73]} & 0.676 {\scriptsize [0.33, 0.88]} & 0.685 {\scriptsize [0.58, 0.83]} & 0.852 {\scriptsize [0.68, 1.00]} \\
Grok 4.7 & 0.691 {\scriptsize [0.56, 0.85]} & 0.809 {\scriptsize [0.68, 0.91]} & 0.595 {\scriptsize [0.40, 0.80]} & 0.622 {\scriptsize [0.45, 0.76]} & 0.741 {\scriptsize [0.66, 0.91]} & 0.796 {\scriptsize [0.64, 1.00]} \\
Gemini 3.7 Flash & 0.573 {\scriptsize [0.43, 0.72]} & 0.691 {\scriptsize [0.55, 0.82]} & 0.507 {\scriptsize [0.34, 0.75]} & 0.588 {\scriptsize [0.33, 0.76]} & 0.667 {\scriptsize [0.48, 0.89]} & 0.704 {\scriptsize [0.54, 1.00]} \\
\midrule
Kimi K3.1 Pro & 0.645 {\scriptsize [0.49, 0.82]} & 0.745 {\scriptsize [0.59, 0.90]} & 0.486 {\scriptsize [0.35, 0.81]} & 0.581 {\scriptsize [0.41, 0.82]} & 0.704 {\scriptsize [0.52, 1.00]} & 0.741 {\scriptsize [0.61, 1.00]} \\
Beam 1.0 & 0.564 {\scriptsize [0.42, 0.73]} & 0.636 {\scriptsize [0.51, 0.78]} & 0.507 {\scriptsize [0.41, 0.77]} & 0.500 {\scriptsize [0.39, 0.79]} & 0.593 {\scriptsize [0.39, 0.89]} & 0.741 {\scriptsize [0.60, 1.00]} \\
DeepSeek V4.1 Flash & 0.591 {\scriptsize [0.47, 0.73]} & 0.736 {\scriptsize [0.57, 0.90]} & 0.493 {\scriptsize [0.32, 0.71]} & 0.527 {\scriptsize [0.36, 0.82]} & 0.648 {\scriptsize [0.52, 0.83]} & 0.741 {\scriptsize [0.55, 1.00]} \\
\midrule
JEV-27B System 2 & 0.600 {\scriptsize [0.43, 0.79]} & 0.673 {\scriptsize [0.49, 0.87]} & 0.480 {\scriptsize [0.38, 0.77]} & 0.419 {\scriptsize [0.30, 0.69]} & 0.593 {\scriptsize [0.35, 0.94]} & 0.593 {\scriptsize [0.40, 0.91]} \\
JEV-27B System 1 & 0.582 {\scriptsize [0.41, 0.77]} & 0.618 {\scriptsize [0.47, 0.80]} & 0.500 {\scriptsize [0.37, 0.81]} & 0.541 {\scriptsize [0.41, 0.85]} & 0.630 {\scriptsize [0.40, 0.92]} & 0.704 {\scriptsize [0.52, 1.00]} \\
Clef-Flash & 0.455 {\scriptsize [0.27, 0.61]} & 0.527 {\scriptsize [0.32, 0.72]} & 0.500 {\scriptsize [0.26, 0.72]} & 0.568 {\scriptsize [0.33, 0.79]} & 0.593 {\scriptsize [0.33, 0.77]} & 0.667 {\scriptsize [0.35, 0.92]} \\
\midrule
Agent's reviewer forecast & 0.491 {\scriptsize [0.33, 0.61]} & -- & 0.473 {\scriptsize [0.34, 0.68]} & -- & 0.574 {\scriptsize [0.35, 0.73]} & -- \\
Agent's stated confidence & 0.445 {\scriptsize [0.24, 0.64]} & -- & 0.655 {\scriptsize [0.43, 0.76]} & -- & 0.500 {\scriptsize [0.18, 0.75]} & -- \\
Pick the later-planned change & 0.764 {\scriptsize [0.64, 0.88]} & -- & 0.676 {\scriptsize [0.45, 0.87]} & -- & 0.704 {\scriptsize [0.50, 0.89]} & -- \\

%% file: tables/tab_samestart.tex
Rank five & plan & GPT-6 Astra & 0.353 & 0.000 & 0.35 [0.07, 0.80] & 0.223 & 0.022 \\
 &  & GPT-6.1 Sol & 0.442 & 0.000 & 0.44 [0.08, 0.93] & 0.231 & 0.022 \\
 &  & Claude Opus 5.5 & 0.169 & 0.000 & 0.17 [$-$0.03, 0.50] & 0.059 & 0.022 \\
 &  & Claude Sonnet 5.5 & 0.223 & 0.000 & 0.22 [0.03, 0.53] & 0.088 & 0.022 \\
 &  & Grok 4.7 & 0.073 & 0.000 & 0.07 [$-$0.14, 0.48] & $-$0.117 & 0.022 \\
 &  & Gemini 3.7 Flash & 0.293 & 0.000 & 0.29 [0.06, 0.60] & 0.112 & 0.022 \\
 &  & Kimi K3.1 Pro & 0.286 & 0.000 & 0.29 [0.08, 0.58] & 0.164 & 0.022 \\
 &  & Beam 1.0 & 0.041 & 0.000 & 0.04 [$-$0.10, 0.35] & $-$0.047 & 0.022 \\
 &  & DeepSeek V4.1 Flash & 0.042 & 0.000 & 0.04 [$-$0.03, 0.19] & $-$0.139 & 0.022 \\
 &  & JEV-27B System 2 & 0.041 & 0.000 & 0.04 [$-$0.17, 0.38] & $-$0.031 & 0.022 \\
 &  & JEV-27B System 1 & 0.194 & 0.000 & 0.19 [0.07, 0.47] & 0.085 & 0.022 \\
 &  & Clef-Flash & 0.267 & 0.000 & 0.27 [$-$0.08, 0.63] & 0.128 & 0.022 \\
 & diff & GPT-6 Astra & 0.622 & 0.000 & 0.62 [0.30, 1.06] & 0.415 & 0.022 \\
 &  & GPT-6.1 Sol & 0.668 & 0.000 & 0.67 [0.28, 1.11] & 0.409 & 0.022 \\
 &  & Claude Opus 5.5 & 0.531 & 0.000 & 0.53 [0.24, 0.91] & 0.339 & 0.022 \\
 &  & Claude Sonnet 5.5 & 0.301 & 0.000 & 0.30 [0.04, 0.60] & 0.112 & 0.022 \\
 &  & Grok 4.7 & 0.352 & 0.000 & 0.35 [0.05, 0.87] & 0.135 & 0.022 \\
 &  & Gemini 3.7 Flash & 0.278 & 0.000 & 0.28 [$-$0.02, 0.62] & 0.145 & 0.022 \\
 &  & Kimi K3.1 Pro & 0.350 & 0.000 & 0.35 [0.14, 0.59] & 0.211 & 0.022 \\
 &  & Beam 1.0 & 0.121 & 0.000 & 0.12 [$-$0.04, 0.48] & $-$0.027 & 0.022 \\
 &  & DeepSeek V4.1 Flash & 0.330 & 0.000 & 0.33 [0.10, 0.74] & 0.081 & 0.022 \\
 &  & JEV-27B System 2 & 0.286 & 0.000 & 0.29 [0.04, 0.70] & 0.079 & 0.022 \\
 &  & JEV-27B System 1 & 0.141 & 0.000 & 0.14 [$-$0.02, 0.43] & 0.059 & 0.022 \\
 &  & Clef-Flash & 0.193 & 0.000 & 0.19 [$-$0.03, 0.50] & 0.188 & 0.022 \\
\addlinespace
Better of two & plan & GPT-6 Astra & 0.691 & 0.491 & 0.20 [0.09, 0.38] & 0.649 & 0.424 \\
 &  & GPT-6.1 Sol & 0.655 & 0.491 & 0.16 [0.05, 0.33] & 0.608 & 0.424 \\
 &  & Claude Opus 5.5 & 0.645 & 0.491 & 0.15 [0.04, 0.31] & 0.618 & 0.424 \\
 &  & Claude Sonnet 5.5 & 0.645 & 0.491 & 0.15 [0.03, 0.34] & 0.622 & 0.424 \\
 &  & Grok 4.7 & 0.691 & 0.491 & 0.20 [0.09, 0.37] & 0.635 & 0.424 \\
 &  & Gemini 3.7 Flash & 0.573 & 0.491 & 0.08 [$-$0.05, 0.25] & 0.538 & 0.424 \\
 &  & Kimi K3.1 Pro & 0.645 & 0.491 & 0.15 [0.00, 0.36] & 0.514 & 0.424 \\
 &  & Beam 1.0 & 0.564 & 0.491 & 0.07 [$-$0.11, 0.28] & 0.497 & 0.424 \\
 &  & DeepSeek V4.1 Flash & 0.591 & 0.491 & 0.10 [0.01, 0.22] & 0.507 & 0.424 \\
 &  & JEV-27B System 2 & 0.600 & 0.491 & 0.11 [$-$0.07, 0.30] & 0.538 & 0.424 \\
 &  & JEV-27B System 1 & 0.582 & 0.491 & 0.09 [$-$0.08, 0.29] & 0.521 & 0.424 \\
 &  & Clef-Flash & 0.455 & 0.491 & $-$0.04 [$-$0.23, 0.13] & 0.438 & 0.424 \\
 & diff & GPT-6 Astra & 0.736 & 0.491 & 0.25 [0.13, 0.40] & 0.753 & 0.424 \\
 &  & GPT-6.1 Sol & 0.727 & 0.491 & 0.24 [0.12, 0.39] & 0.677 & 0.424 \\
 &  & Claude Opus 5.5 & 0.673 & 0.491 & 0.18 [0.03, 0.37] & 0.694 & 0.424 \\
 &  & Claude Sonnet 5.5 & 0.782 & 0.491 & 0.29 [0.19, 0.42] & 0.708 & 0.424 \\
 &  & Grok 4.7 & 0.809 & 0.491 & 0.32 [0.20, 0.47] & 0.712 & 0.424 \\
 &  & Gemini 3.7 Flash & 0.691 & 0.491 & 0.20 [0.05, 0.38] & 0.618 & 0.424 \\
 &  & Kimi K3.1 Pro & 0.745 & 0.491 & 0.25 [0.12, 0.43] & 0.618 & 0.424 \\
 &  & Beam 1.0 & 0.636 & 0.491 & 0.15 [$-$0.01, 0.33] & 0.531 & 0.424 \\
 &  & DeepSeek V4.1 Flash & 0.736 & 0.491 & 0.25 [0.09, 0.43] & 0.615 & 0.424 \\
 &  & JEV-27B System 2 & 0.673 & 0.491 & 0.18 [$-$0.02, 0.41] & 0.569 & 0.424 \\
 &  & JEV-27B System 1 & 0.618 & 0.491 & 0.13 [$-$0.01, 0.31] & 0.542 & 0.424 \\
 &  & Clef-Flash & 0.527 & 0.491 & 0.04 [$-$0.17, 0.24] & 0.458 & 0.424 \\

%% file: tables/tab_bysource.tex
Rank five & GPT-6 Astra & 0.294 / 0.131 & 0.177 / $-$0.096 & 0.114 / 0.063 & 0.16 [$-$0.06, 0.61] \\
 & GPT-6.1 Sol & 0.328 / 0.131 & 0.161 / $-$0.096 & 0.114 / 0.063 & 0.17 [$-$0.07, 0.62] \\
 & Claude Opus 5.5 & 0.030 / 0.131 & 0.019 / $-$0.096 & 0.349 / 0.063 & 0.10 [$-$0.10, 0.44] \\
 & Claude Sonnet 5.5 & 0.167 / 0.131 & $-$0.018 / $-$0.096 & 0.200 / 0.063 & 0.08 [$-$0.10, 0.27] \\
 & Grok 4.7 & $-$0.066 / 0.131 & $-$0.221 / $-$0.096 & 0.100 / 0.063 & $-$0.09 [$-$0.34, 0.35] \\
 & Gemini 3.7 Flash & 0.261 / 0.131 & $-$0.093 / $-$0.096 & 0.349 / 0.063 & 0.14 [$-$0.11, 0.51] \\
 & Kimi K3.1 Pro & 0.159 / 0.131 & 0.126 / $-$0.096 & 0.349 / 0.063 & 0.18 [$-$0.02, 0.52] \\
 & Beam 1.0 & $-$0.042 / 0.131 & $-$0.054 / $-$0.096 & $-$0.035 / 0.063 & $-$0.08 [$-$0.25, 0.15] \\
 & DeepSeek V4.1 Flash & $-$0.239 / 0.131 & $-$0.132 / $-$0.096 & 0.254 / 0.063 & $-$0.07 [$-$0.29, 0.30] \\
 & JEV-27B System 2 & $-$0.057 / 0.131 & $-$0.008 / $-$0.096 & $-$0.014 / 0.063 & $-$0.06 [$-$0.27, 0.40] \\
 & JEV-27B System 1 & 0.141 / 0.131 & 0.025 / $-$0.096 & 0.105 / 0.063 & 0.06 [$-$0.10, 0.25] \\
 & Clef-Flash & 0.438 / 0.131 & $-$0.175 / $-$0.096 & 0.097 / 0.063 & 0.09 [$-$0.27, 0.31] \\
\addlinespace
Better of two & GPT-6 Astra & 0.689 / 0.492 & 0.639 / 0.418 & 0.529 / 0.176 & 0.26 [0.11, 0.45] \\
 & GPT-6.1 Sol & 0.636 / 0.492 & 0.566 / 0.418 & 0.647 / 0.176 & 0.25 [0.12, 0.41] \\
 & Claude Opus 5.5 & 0.636 / 0.492 & 0.557 / 0.418 & 0.765 / 0.176 & 0.29 [0.16, 0.38] \\
 & Claude Sonnet 5.5 & 0.644 / 0.492 & 0.549 / 0.418 & 0.794 / 0.176 & 0.30 [0.16, 0.42] \\
 & Grok 4.7 & 0.659 / 0.492 & 0.541 / 0.418 & 0.882 / 0.176 & 0.33 [0.22, 0.42] \\
 & Gemini 3.7 Flash & 0.598 / 0.492 & 0.467 / 0.418 & 0.559 / 0.176 & 0.18 [0.04, 0.38] \\
 & Kimi K3.1 Pro & 0.576 / 0.492 & 0.426 / 0.418 & 0.588 / 0.176 & 0.17 [0.03, 0.36] \\
 & Beam 1.0 & 0.530 / 0.492 & 0.434 / 0.418 & 0.588 / 0.176 & 0.16 [0.05, 0.35] \\
 & DeepSeek V4.1 Flash & 0.523 / 0.492 & 0.492 / 0.418 & 0.500 / 0.176 & 0.14 [0.03, 0.32] \\
 & JEV-27B System 2 & 0.644 / 0.492 & 0.443 / 0.418 & 0.471 / 0.176 & 0.16 [0.04, 0.33] \\
 & JEV-27B System 1 & 0.636 / 0.492 & 0.410 / 0.418 & 0.471 / 0.176 & 0.14 [0.02, 0.38] \\
 & Clef-Flash & 0.439 / 0.492 & 0.475 / 0.418 & 0.294 / 0.176 & 0.04 [$-$0.05, 0.12] \\
\addlinespace
Score one & GPT-6 Astra & 0.701 / 0.648 & 0.617 / 0.520 & 0.687 / 0.539 & 0.10 [0.00, 0.19] \\
 & GPT-6.1 Sol & 0.727 / 0.648 & 0.581 / 0.520 & 0.683 / 0.539 & 0.09 [$-$0.01, 0.20] \\
 & Claude Opus 5.5 & 0.773 / 0.648 & 0.594 / 0.520 & 0.764 / 0.539 & 0.14 [0.02, 0.26] \\
 & Claude Sonnet 5.5 & 0.740 / 0.648 & 0.545 / 0.520 & 0.720 / 0.539 & 0.10 [$-$0.02, 0.22] \\
 & Grok 4.7 & 0.685 / 0.648 & 0.663 / 0.520 & 0.640 / 0.539 & 0.09 [0.02, 0.17] \\
 & Gemini 3.7 Flash & 0.622 / 0.648 & 0.693 / 0.520 & 0.694 / 0.539 & 0.10 [0.00, 0.20] \\
 & Kimi K3.1 Pro & 0.664 / 0.648 & 0.698 / 0.520 & 0.719 / 0.539 & 0.12 [0.03, 0.21] \\
 & Beam 1.0 & 0.692 / 0.648 & 0.595 / 0.520 & 0.619 / 0.539 & 0.07 [$-$0.04, 0.17] \\
 & DeepSeek V4.1 Flash & 0.655 / 0.648 & 0.600 / 0.520 & 0.697 / 0.539 & 0.08 [$-$0.01, 0.17] \\
 & JEV-27B System 2 & 0.740 / 0.648 & 0.693 / 0.520 & 0.667 / 0.539 & 0.13 [0.01, 0.25] \\
 & JEV-27B System 1 & 0.618 / 0.648 & 0.543 / 0.520 & 0.671 / 0.539 & 0.04 [$-$0.06, 0.15] \\
 & Clef-Flash & 0.598 / 0.648 & 0.712 / 0.520 & 0.687 / 0.539 & 0.10 [0.01, 0.18] \\

%% file: tables/tab_splits.tex
Lists, cn-NDCG@3 & GPT-6 Astra & idea & 0.112 [$-$0.18, 0.45] & 0.073 [$-$0.31, 0.40] \\
 & GPT-6 Astra & plan & 0.246 [$-$0.10, 0.61] & 0.182 [0.01, 0.40] \\
 & GPT-6.1 Sol & idea & 0.046 [$-$0.22, 0.38] & 0.139 [$-$0.34, 0.47] \\
 & GPT-6.1 Sol & plan & 0.196 [$-$0.14, 0.54] & 0.292 [0.01, 0.61] \\
 & Claude Opus 5.5 & idea & $-$0.094 [$-$0.34, 0.21] & 0.075 [$-$0.22, 0.24] \\
 & Claude Opus 5.5 & plan & $-$0.002 [$-$0.38, 0.36] & 0.165 [0.01, 0.42] \\
 & Claude Sonnet 5.5 & idea & $-$0.072 [$-$0.41, 0.32] & 0.020 [$-$0.19, 0.13] \\
 & Claude Sonnet 5.5 & plan & 0.028 [$-$0.28, 0.38] & 0.194 [0.03, 0.39] \\
 & Grok 4.7 & idea & $-$0.057 [$-$0.38, 0.32] & 0.123 [$-$0.12, 0.42] \\
 & Grok 4.7 & plan & $-$0.125 [$-$0.48, 0.33] & $-$0.105 [$-$0.35, 0.19] \\
 & Gemini 3.7 Flash & idea & $-$0.187 [$-$0.54, 0.21] & 0.306 [0.08, 0.63] \\
 & Gemini 3.7 Flash & plan & $-$0.070 [$-$0.41, 0.35] & 0.434 [0.31, 0.67] \\
 & Kimi K3.1 Pro & idea & 0.107 [$-$0.11, 0.37] & 0.015 [$-$0.34, 0.32] \\
 & Kimi K3.1 Pro & plan & 0.095 [$-$0.21, 0.40] & 0.287 [0.01, 0.54] \\
 & Beam 1.0 & idea & 0.069 [$-$0.28, 0.43] & 0.061 [$-$0.23, 0.39] \\
 & Beam 1.0 & plan & $-$0.077 [$-$0.31, 0.20] & 0.006 [$-$0.33, 0.51] \\
 & DeepSeek V4.1 Flash & idea & $-$0.081 [$-$0.44, 0.31] & 0.172 [$-$0.16, 0.33] \\
 & DeepSeek V4.1 Flash & plan & $-$0.190 [$-$0.57, 0.22] & $-$0.050 [$-$0.33, 0.25] \\
 & JEV-27B System 2 & idea & 0.173 [$-$0.11, 0.47] & $-$0.004 [$-$0.28, 0.20] \\
 & JEV-27B System 2 & plan & $-$0.013 [$-$0.40, 0.38] & $-$0.062 [$-$0.29, 0.36] \\
 & JEV-27B System 1 & idea & 0.180 [$-$0.28, 0.64] & 0.175 [$-$0.03, 0.35] \\
 & JEV-27B System 1 & plan & 0.063 [$-$0.22, 0.39] & 0.125 [$-$0.03, 0.36] \\
 & Clef-Flash & idea & 0.197 [$-$0.15, 0.60] & 0.115 [$-$0.14, 0.25] \\
 & Clef-Flash & plan & $-$0.004 [$-$0.35, 0.38] & 0.361 [$-$0.05, 0.58] \\
\addlinespace
Lists, PA & GPT-6 Astra & idea & 0.557 [0.43, 0.68] & 0.578 [0.47, 0.70] \\
 & GPT-6 Astra & plan & 0.536 [0.40, 0.66] & 0.615 [0.55, 0.67] \\
 & GPT-6.1 Sol & idea & 0.541 [0.42, 0.65] & 0.592 [0.45, 0.74] \\
 & GPT-6.1 Sol & plan & 0.542 [0.41, 0.67] & 0.640 [0.53, 0.74] \\
 & Claude Opus 5.5 & idea & 0.490 [0.40, 0.59] & 0.558 [0.46, 0.62] \\
 & Claude Opus 5.5 & plan & 0.520 [0.40, 0.63] & 0.560 [0.50, 0.62] \\
 & Claude Sonnet 5.5 & idea & 0.491 [0.38, 0.61] & 0.502 [0.40, 0.59] \\
 & Claude Sonnet 5.5 & plan & 0.516 [0.42, 0.62] & 0.577 [0.55, 0.60] \\
 & Grok 4.7 & idea & 0.533 [0.42, 0.66] & 0.567 [0.49, 0.62] \\
 & Grok 4.7 & plan & 0.466 [0.37, 0.58] & 0.537 [0.52, 0.56] \\
 & Gemini 3.7 Flash & idea & 0.483 [0.38, 0.60] & 0.602 [0.51, 0.70] \\
 & Gemini 3.7 Flash & plan & 0.531 [0.42, 0.66] & 0.650 [0.54, 0.72] \\
 & Kimi K3.1 Pro & idea & 0.536 [0.42, 0.63] & 0.544 [0.45, 0.64] \\
 & Kimi K3.1 Pro & plan & 0.506 [0.40, 0.61] & 0.583 [0.55, 0.61] \\
 & Beam 1.0 & idea & 0.548 [0.43, 0.68] & 0.540 [0.42, 0.61] \\
 & Beam 1.0 & plan & 0.517 [0.42, 0.63] & 0.532 [0.45, 0.69] \\
 & DeepSeek V4.1 Flash & idea & 0.507 [0.38, 0.63] & 0.543 [0.42, 0.62] \\
 & DeepSeek V4.1 Flash & plan & 0.481 [0.36, 0.59] & 0.517 [0.46, 0.56] \\
 & JEV-27B System 2 & idea & 0.551 [0.43, 0.66] & 0.506 [0.42, 0.58] \\
 & JEV-27B System 2 & plan & 0.500 [0.37, 0.60] & 0.540 [0.49, 0.62] \\
 & JEV-27B System 1 & idea & 0.533 [0.41, 0.67] & 0.518 [0.44, 0.60] \\
 & JEV-27B System 1 & plan & 0.517 [0.41, 0.62] & 0.520 [0.47, 0.58] \\
 & Clef-Flash & idea & 0.549 [0.44, 0.69] & 0.515 [0.45, 0.57] \\
 & Clef-Flash & plan & 0.524 [0.44, 0.61] & 0.579 [0.45, 0.65] \\
\addlinespace
Pairs, accuracy & GPT-6 Astra & idea & 0.668 [0.55, 0.74] & 0.512 [0.26, 0.79] \\
 & GPT-6 Astra & plan & 0.620 [0.46, 0.74] & 0.725 [0.53, 0.94] \\
 & GPT-6.1 Sol & idea & 0.673 [0.50, 0.76] & 0.550 [0.29, 0.80] \\
 & GPT-6.1 Sol & plan & 0.582 [0.43, 0.68] & 0.675 [0.50, 0.86] \\
 & Claude Opus 5.5 & idea & 0.534 [0.39, 0.65] & 0.512 [0.25, 0.79] \\
 & Claude Opus 5.5 & plan & 0.558 [0.37, 0.69] & 0.775 [0.59, 0.90] \\
 & Claude Sonnet 5.5 & idea & 0.495 [0.31, 0.62] & 0.575 [0.29, 0.78] \\
 & Claude Sonnet 5.5 & plan & 0.577 [0.39, 0.70] & 0.738 [0.61, 0.82] \\
 & Grok 4.7 & idea & 0.545 [0.34, 0.65] & 0.559 [0.29, 0.83] \\
 & Grok 4.7 & plan & 0.562 [0.40, 0.68] & 0.825 [0.61, 0.95] \\
 & Gemini 3.7 Flash & idea & 0.471 [0.37, 0.58] & 0.500 [0.32, 0.72] \\
 & Gemini 3.7 Flash & plan & 0.490 [0.36, 0.65] & 0.662 [0.53, 0.79] \\
 & Kimi K3.1 Pro & idea & 0.514 [0.39, 0.67] & 0.463 [0.22, 0.76] \\
 & Kimi K3.1 Pro & plan & 0.447 [0.32, 0.59] & 0.688 [0.50, 0.91] \\
 & Beam 1.0 & idea & 0.462 [0.36, 0.61] & 0.388 [0.15, 0.70] \\
 & Beam 1.0 & plan & 0.466 [0.39, 0.60] & 0.575 [0.36, 0.79] \\
 & DeepSeek V4.1 Flash & idea & 0.505 [0.37, 0.70] & 0.525 [0.24, 0.83] \\
 & DeepSeek V4.1 Flash & plan & 0.466 [0.35, 0.61] & 0.613 [0.44, 0.83] \\
 & JEV-27B System 2 & idea & 0.486 [0.36, 0.72] & 0.438 [0.15, 0.76] \\
 & JEV-27B System 2 & plan & 0.490 [0.38, 0.67] & 0.662 [0.48, 0.90] \\
 & JEV-27B System 1 & idea & 0.481 [0.36, 0.71] & 0.475 [0.21, 0.79] \\
 & JEV-27B System 1 & plan & 0.500 [0.38, 0.69] & 0.575 [0.36, 0.84] \\
 & Clef-Flash & idea & 0.385 [0.24, 0.58] & 0.475 [0.21, 0.80] \\
 & Clef-Flash & plan & 0.462 [0.28, 0.64] & 0.375 [0.23, 0.50] \\
\addlinespace
Single, AUROC & GPT-6 Astra & idea & 0.607 [0.47, 0.73] & 0.535 [0.42, 0.65] \\
 & GPT-6 Astra & plan & 0.707 [0.59, 0.82] & 0.596 [0.42, 0.72] \\
 & GPT-6.1 Sol & idea & 0.666 [0.54, 0.79] & 0.560 [0.48, 0.65] \\
 & GPT-6.1 Sol & plan & 0.724 [0.61, 0.83] & 0.577 [0.44, 0.70] \\
 & Claude Opus 5.5 & idea & 0.587 [0.45, 0.72] & 0.673 [0.47, 0.86] \\
 & Claude Opus 5.5 & plan & 0.719 [0.58, 0.85] & 0.756 [0.58, 0.90] \\
 & Claude Sonnet 5.5 & idea & 0.528 [0.38, 0.68] & 0.587 [0.41, 0.75] \\
 & Claude Sonnet 5.5 & plan & 0.680 [0.54, 0.82] & 0.718 [0.58, 0.85] \\
 & Grok 4.7 & idea & 0.593 [0.44, 0.75] & 0.524 [0.32, 0.72] \\
 & Grok 4.7 & plan & 0.698 [0.57, 0.81] & 0.646 [0.48, 0.81] \\
 & Gemini 3.7 Flash & idea & 0.503 [0.37, 0.64] & 0.604 [0.48, 0.75] \\
 & Gemini 3.7 Flash & plan & 0.657 [0.52, 0.79] & 0.607 [0.47, 0.75] \\
 & Kimi K3.1 Pro & idea & 0.573 [0.43, 0.71] & 0.651 [0.53, 0.78] \\
 & Kimi K3.1 Pro & plan & 0.664 [0.52, 0.79] & 0.710 [0.62, 0.80] \\
 & Beam 1.0 & idea & 0.536 [0.40, 0.69] & 0.507 [0.39, 0.62] \\
 & Beam 1.0 & plan & 0.669 [0.54, 0.80] & 0.647 [0.51, 0.77] \\
 & DeepSeek V4.1 Flash & idea & 0.535 [0.39, 0.68] & 0.565 [0.38, 0.72] \\
 & DeepSeek V4.1 Flash & plan & 0.656 [0.51, 0.78] & 0.609 [0.50, 0.72] \\
 & JEV-27B System 2 & idea & 0.587 [0.44, 0.73] & 0.515 [0.34, 0.67] \\
 & JEV-27B System 2 & plan & 0.744 [0.62, 0.85] & 0.664 [0.52, 0.81] \\
 & JEV-27B System 1 & idea & 0.516 [0.37, 0.66] & 0.703 [0.58, 0.82] \\
 & JEV-27B System 1 & plan & 0.583 [0.44, 0.72] & 0.661 [0.55, 0.78] \\
 & Clef-Flash & idea & 0.575 [0.44, 0.72] & 0.640 [0.53, 0.77] \\
 & Clef-Flash & plan & 0.630 [0.50, 0.76] & 0.638 [0.52, 0.77] \\

%% file: tables/tab_proposer.tex
GPT-6 Astra & plan & 0.635 [0.50, 0.76] & 0.294 [0.00, 0.63] & 0.737 [0.58, 0.88] & 0.165 [$-$0.18, 0.51] \\
GPT-6 Astra & diff & 0.671 [0.54, 0.81] & 0.336 [0.14, 0.53] & 0.814 [0.71, 0.91] & 0.478 [0.18, 0.77] \\
GPT-6.1 Sol & plan & 0.666 [0.55, 0.78] & 0.328 [$-$0.02, 0.68] & 0.715 [0.56, 0.87] & 0.152 [$-$0.18, 0.49] \\
GPT-6.1 Sol & diff & 0.675 [0.53, 0.82] & 0.333 [0.00, 0.62] & 0.805 [0.69, 0.91] & 0.470 [0.14, 0.78] \\
Claude Opus 5.5 & plan & 0.723 [0.58, 0.85] & 0.030 [$-$0.22, 0.32] & 0.734 [0.56, 0.89] & 0.082 [$-$0.33, 0.45] \\
Claude Opus 5.5 & diff & 0.708 [0.60, 0.81] & 0.398 [0.22, 0.60] & 0.756 [0.60, 0.90] & 0.292 [$-$0.06, 0.58] \\
Claude Sonnet 5.5 & plan & 0.719 [0.59, 0.84] & 0.167 [$-$0.10, 0.48] & 0.652 [0.47, 0.82] & 0.024 [$-$0.29, 0.35] \\
Claude Sonnet 5.5 & diff & 0.718 [0.58, 0.84] & 0.185 [$-$0.18, 0.48] & 0.682 [0.50, 0.86] & 0.052 [$-$0.40, 0.46] \\
Grok 4.7 & plan & 0.634 [0.49, 0.77] & $-$0.066 [$-$0.39, 0.34] & 0.733 [0.60, 0.85] & $-$0.159 [$-$0.52, 0.23] \\
Grok 4.7 & diff & 0.679 [0.55, 0.81] & 0.157 [$-$0.14, 0.50] & 0.683 [0.51, 0.84] & 0.118 [$-$0.37, 0.53] \\
Gemini 3.7 Flash & plan & 0.593 [0.45, 0.73] & 0.261 [$-$0.12, 0.56] & 0.710 [0.54, 0.87] & $-$0.008 [$-$0.38, 0.39] \\
Gemini 3.7 Flash & diff & 0.573 [0.42, 0.72] & 0.272 [$-$0.16, 0.57] & 0.726 [0.56, 0.88] & 0.042 [$-$0.26, 0.36] \\
Kimi K3.1 Pro & plan & 0.626 [0.47, 0.75] & 0.159 [$-$0.14, 0.44] & 0.740 [0.60, 0.87] & 0.169 [$-$0.16, 0.47] \\
Kimi K3.1 Pro & diff & 0.657 [0.52, 0.78] & 0.218 [$-$0.14, 0.49] & 0.773 [0.63, 0.89] & 0.206 [$-$0.13, 0.49] \\
Beam 1.0 & plan & 0.680 [0.55, 0.81] & $-$0.042 [$-$0.34, 0.34] & 0.643 [0.47, 0.80] & $-$0.050 [$-$0.31, 0.23] \\
Beam 1.0 & diff & 0.714 [0.59, 0.83] & $-$0.078 [$-$0.46, 0.35] & 0.614 [0.42, 0.79] & 0.013 [$-$0.27, 0.29] \\
DeepSeek V4.1 Flash & plan & 0.579 [0.44, 0.71] & $-$0.239 [$-$0.58, 0.12] & 0.728 [0.56, 0.88] & $-$0.058 [$-$0.47, 0.32] \\
DeepSeek V4.1 Flash & diff & 0.682 [0.55, 0.81] & $-$0.123 [$-$0.53, 0.30] & 0.604 [0.42, 0.80] & 0.245 [$-$0.17, 0.62] \\
JEV-27B System 2 & plan & 0.683 [0.56, 0.80] & $-$0.057 [$-$0.38, 0.35] & 0.777 [0.63, 0.90] & $-$0.010 [$-$0.42, 0.38] \\
JEV-27B System 2 & diff & 0.687 [0.55, 0.81] & $-$0.038 [$-$0.37, 0.34] & 0.773 [0.61, 0.91] & 0.174 [$-$0.31, 0.56] \\
JEV-27B System 1 & plan & 0.588 [0.46, 0.71] & 0.141 [$-$0.05, 0.39] & 0.620 [0.42, 0.80] & 0.041 [$-$0.29, 0.37] \\
JEV-27B System 1 & diff & 0.692 [0.55, 0.83] & 0.112 [$-$0.14, 0.46] & 0.699 [0.52, 0.87] & 0.017 [$-$0.33, 0.36] \\
Clef-Flash & plan & 0.565 [0.44, 0.70] & 0.438 [0.17, 0.67] & 0.719 [0.55, 0.87] & $-$0.122 [$-$0.56, 0.24] \\
Clef-Flash & diff & 0.677 [0.57, 0.78] & 0.477 [0.25, 0.75] & 0.747 [0.62, 0.87] & $-$0.045 [$-$0.43, 0.30] \\

%% file: tables/tab_order_paired.tex
GPT-6 Astra & plan & 0.649 & 0.653 & 0.00 {\scriptsize [$-$0.08, 0.07]} & 0.644 & 0.662 & 56\% & 64\% \\
 & diff & 0.753 & 0.741 & $-$0.01 {\scriptsize [$-$0.12, 0.03]} & 0.769 & 0.713 & 64\% & -- \\
GPT-6.1 Sol & plan & 0.608 & 0.617 & 0.01 {\scriptsize [$-$0.07, 0.08]} & 0.596 & 0.637 & 53\% & 64\% \\
 & diff & 0.677 & 0.650 & $-$0.03 {\scriptsize [$-$0.12, 0.02]} & 0.712 & 0.588 & 63\% & -- \\
Claude Opus 5.5 & plan & 0.618 & 0.586 & $-$0.03 {\scriptsize [$-$0.13, 0.04]} & 0.659 & 0.512 & 61\% & 73\% \\
 & diff & 0.694 & 0.673 & $-$0.02 {\scriptsize [$-$0.12, 0.04]} & 0.721 & 0.625 & 62\% & -- \\
Claude Sonnet 5.5 & plan & 0.622 & 0.580 & $-$0.04 {\scriptsize [$-$0.10, 0.04]} & 0.673 & 0.487 & 63\% & 72\% \\
 & diff & 0.708 & 0.667 & $-$0.04 {\scriptsize [$-$0.15, 0.04]} & 0.760 & 0.575 & 67\% & -- \\
Grok 4.7 & plan & 0.635 & 0.605 & $-$0.03 {\scriptsize [$-$0.11, 0.03]} & 0.673 & 0.537 & 61\% & 76\% \\
 & diff & 0.712 & 0.693 & $-$0.02 {\scriptsize [$-$0.11, 0.04]} & 0.736 & 0.650 & 63\% & -- \\
Gemini 3.7 Flash & plan & 0.538 & 0.519 & $-$0.02 {\scriptsize [$-$0.08, 0.03]} & 0.562 & 0.475 & 55\% & 85\% \\
 & diff & 0.618 & 0.562 & $-$0.06 {\scriptsize [$-$0.15, 0.01]} & 0.688 & 0.438 & 65\% & -- \\
Kimi K3.1 Pro & plan & 0.514 & 0.494 & $-$0.02 {\scriptsize [$-$0.11, 0.05]} & 0.538 & 0.450 & 54\% & 81\% \\
 & diff & 0.618 & 0.566 & $-$0.05 {\scriptsize [$-$0.17, 0.03]} & 0.683 & 0.450 & 65\% & -- \\
Beam 1.0 & plan & 0.497 & 0.478 & $-$0.02 {\scriptsize [$-$0.10, 0.03]} & 0.519 & 0.438 & 53\% & 82\% \\
 & diff & 0.531 & 0.483 & $-$0.05 {\scriptsize [$-$0.13, 0.01]} & 0.591 & 0.375 & 60\% & -- \\
DeepSeek V4.1 Flash & plan & 0.507 & 0.512 & 0.01 {\scriptsize [$-$0.08, 0.08]} & 0.500 & 0.525 & 49\% & 82\% \\
 & diff & 0.615 & 0.560 & $-$0.05 {\scriptsize [$-$0.15, 0.01]} & 0.683 & 0.438 & 65\% & -- \\
JEV-27B System 2 & plan & 0.538 & 0.492 & $-$0.05 {\scriptsize [$-$0.11, 0.02]} & 0.596 & 0.388 & 60\% & 86\% \\
 & diff & 0.569 & 0.502 & \textbf{$-$0.07} {\scriptsize [$-$0.16, $-$0.01]} & 0.654 & 0.350 & 65\% & -- \\
JEV-27B System 1 & plan & 0.521 & 0.545 & 0.02 {\scriptsize [$-$0.02, 0.09]} & 0.490 & 0.600 & 47\% & 74\% \\
 & diff & 0.542 & 0.537 & $-$0.01 {\scriptsize [$-$0.07, 0.04]} & 0.548 & 0.525 & 53\% & -- \\
Clef-Flash & plan & 0.438 & 0.487 & 0.05 {\scriptsize [$-$0.02, 0.14]} & 0.375 & 0.600 & 38\% & 66\% \\
 & diff & 0.458 & 0.494 & 0.04 {\scriptsize [$-$0.03, 0.13]} & 0.413 & 0.575 & 42\% & -- \\
Agent's reviewer forecast & -- & 0.424 & 0.505 & \textbf{0.08} {\scriptsize [0.03, 0.16]} & 0.322 & 0.688 & 32\% & 41\% \\
Agent's stated confidence & -- & 0.559 & 0.568 & 0.01 {\scriptsize [$-$0.06, 0.07]} & 0.548 & 0.588 & 51\% & 21\% \\

%% file: tables/tab_order.tex
GPT-6 Astra & 0.649 & 0.644 & 0.662 & 0.653 {\scriptsize [0.51, 0.78]} & 0.689 {\scriptsize [0.53, 0.79]} & 0.741 {\scriptsize [0.60, 0.84]} & 0.723 {\scriptsize [0.61, 0.79]} \\
GPT-6.1 Sol & 0.608 & 0.596 & 0.637 & 0.617 {\scriptsize [0.49, 0.73]} & 0.608 {\scriptsize [0.41, 0.74]} & 0.650 {\scriptsize [0.53, 0.76]} & 0.588 {\scriptsize [0.42, 0.72]} \\
\midrule
Claude Opus 5.5 & 0.618 & 0.659 & 0.512 & 0.586 {\scriptsize [0.44, 0.72]} & 0.595 {\scriptsize [0.37, 0.77]} & 0.673 {\scriptsize [0.53, 0.79]} & 0.635 {\scriptsize [0.45, 0.77]} \\
Claude Sonnet 5.5 & 0.622 & 0.673 & 0.487 & 0.580 {\scriptsize [0.46, 0.71]} & 0.568 {\scriptsize [0.33, 0.72]} & 0.667 {\scriptsize [0.46, 0.84]} & 0.676 {\scriptsize [0.34, 0.87]} \\
Grok 4.7 & 0.635 & 0.673 & 0.537 & 0.605 {\scriptsize [0.49, 0.71]} & 0.595 {\scriptsize [0.41, 0.76]} & 0.693 {\scriptsize [0.57, 0.81]} & 0.622 {\scriptsize [0.45, 0.75]} \\
Gemini 3.7 Flash & 0.538 & 0.562 & 0.475 & 0.519 {\scriptsize [0.41, 0.66]} & 0.507 {\scriptsize [0.35, 0.75]} & 0.562 {\scriptsize [0.40, 0.70]} & 0.588 {\scriptsize [0.33, 0.75]} \\
\midrule
Kimi K3.1 Pro & 0.514 & 0.538 & 0.450 & 0.494 {\scriptsize [0.39, 0.63]} & 0.486 {\scriptsize [0.35, 0.79]} & 0.566 {\scriptsize [0.42, 0.72]} & 0.581 {\scriptsize [0.41, 0.81]} \\
Beam 1.0 & 0.497 & 0.519 & 0.438 & 0.478 {\scriptsize [0.39, 0.60]} & 0.507 {\scriptsize [0.41, 0.76]} & 0.483 {\scriptsize [0.40, 0.63]} & 0.500 {\scriptsize [0.39, 0.78]} \\
DeepSeek V4.1 Flash & 0.507 & 0.500 & 0.525 & 0.512 {\scriptsize [0.38, 0.66]} & 0.493 {\scriptsize [0.33, 0.69]} & 0.560 {\scriptsize [0.44, 0.72]} & 0.527 {\scriptsize [0.37, 0.81]} \\
\midrule
JEV-27B System 2 & 0.538 & 0.596 & 0.388 & 0.492 {\scriptsize [0.38, 0.67]} & 0.480 {\scriptsize [0.38, 0.77]} & 0.502 {\scriptsize [0.39, 0.69]} & 0.419 {\scriptsize [0.30, 0.68]} \\
JEV-27B System 1 & 0.521 & 0.490 & 0.600 & 0.545 {\scriptsize [0.43, 0.70]} & 0.500 {\scriptsize [0.38, 0.80]} & 0.537 {\scriptsize [0.44, 0.67]} & 0.541 {\scriptsize [0.41, 0.83]} \\
Clef-Flash & 0.438 & 0.375 & 0.600 & 0.487 {\scriptsize [0.38, 0.62]} & 0.500 {\scriptsize [0.25, 0.74]} & 0.494 {\scriptsize [0.35, 0.62]} & 0.568 {\scriptsize [0.33, 0.79]} \\
\midrule
Agent's stated confidence & 0.559 & 0.548 & 0.588 & 0.568 {\scriptsize [0.38, 0.69]} & 0.655 {\scriptsize [0.41, 0.76]} & -- & -- \\
Agent's reviewer forecast & 0.424 & 0.322 & 0.688 & 0.505 {\scriptsize [0.41, 0.62]} & 0.473 {\scriptsize [0.33, 0.69]} & -- & -- \\
Pick the later-planned change & 0.722 & 1.000 & 0.000 & 0.500 & 0.676 {\scriptsize [0.45, 0.88]} & -- & -- \\

%% file: tables/tab_calibration_source.tex
Constant, pooled (LOFO) & 0.210 & -- & -- & -- \\
Constant, per source (in sample) & 0.188 & -- & -- & -- \\
Constant, per source (LOFO) & 0.198 & -- & -- & -- \\
\midrule
GPT-6 Astra & 0.166 & \textbf{$-$0.032} {\scriptsize [$-$0.062, $-$0.007]} & 0.189 & $-$0.010 {\scriptsize [$-$0.051, 0.034]} \\
GPT-6.1 Sol & 0.165 & \textbf{$-$0.033} {\scriptsize [$-$0.062, $-$0.009]} & 0.192 & $-$0.007 {\scriptsize [$-$0.050, 0.041]} \\
Claude Opus 5.5 & 0.169 & \textbf{$-$0.029} {\scriptsize [$-$0.059, $-$0.002]} & 0.209 & 0.011 {\scriptsize [$-$0.037, 0.064]} \\
Claude Sonnet 5.5 & 0.174 & $-$0.024 {\scriptsize [$-$0.056, 0.006]} & 0.220 & 0.021 {\scriptsize [$-$0.030, 0.079]} \\
Grok 4.7 & 0.180 & $-$0.018 {\scriptsize [$-$0.046, 0.007]} & 0.199 & 0.001 {\scriptsize [$-$0.038, 0.044]} \\
Gemini 3.7 Flash & 0.240 & \textbf{0.042} {\scriptsize [0.003, 0.082]} & 0.314 & \textbf{0.116} {\scriptsize [0.050, 0.190]} \\
Kimi K3.1 Pro & 0.174 & $-$0.024 {\scriptsize [$-$0.051, 0.001]} & 0.178 & $-$0.021 {\scriptsize [$-$0.059, 0.020]} \\
Beam 1.0 & 0.178 & $-$0.020 {\scriptsize [$-$0.046, 0.004]} & 0.223 & 0.024 {\scriptsize [$-$0.025, 0.077]} \\
DeepSeek V4.1 Flash & 0.187 & $-$0.011 {\scriptsize [$-$0.041, 0.017]} & 0.220 & 0.022 {\scriptsize [$-$0.030, 0.080]} \\
JEV-27B System 2 & 0.174 & \textbf{$-$0.024} {\scriptsize [$-$0.050, 0.000]} & 0.193 & $-$0.005 {\scriptsize [$-$0.041, 0.031]} \\
JEV-27B System 1 & 0.176 & \textbf{$-$0.022} {\scriptsize [$-$0.043, $-$0.003]} & 0.177 & $-$0.021 {\scriptsize [$-$0.045, 0.002]} \\
Clef-Flash & 0.178 & \textbf{$-$0.020} {\scriptsize [$-$0.042, 0.000]} & 0.202 & 0.004 {\scriptsize [$-$0.028, 0.037]} \\
Agent's reviewer forecast & 0.244 & \textbf{0.046} {\scriptsize [0.006, 0.082]} & -- & -- \\
Agent's stated confidence & 0.213 & 0.014 {\scriptsize [$-$0.023, 0.053]} & -- & -- \\
Fitted baseline & 0.189 & $-$0.009 {\scriptsize [$-$0.033, 0.014]} & -- & -- \\

%% file: tables/tab_calibration.tex
Constant base rate & 0.210 & -- & 0.233 & -- & 0.204 & -- \\
\addlinespace
GPT-6 Astra, plan & 0.166 & 0.171 & 0.207 & 0.203 & 0.162 & 0.166 \\
GPT-6.1 Sol, plan & 0.165 & 0.171 & 0.205 & 0.203 & 0.161 & 0.166 \\
Claude Opus 5.5, plan & 0.169 & 0.173 & 0.209 & 0.202 & 0.163 & 0.168 \\
Claude Sonnet 5.5, plan & 0.174 & 0.175 & 0.221 & 0.205 & 0.168 & 0.170 \\
Grok 4.7, plan & 0.179 & 0.180 & 0.225 & 0.210 & 0.173 & 0.176 \\
Gemini 3.7 Flash, plan & 0.240 & 0.203 & 0.244 & 0.224 & 0.238 & 0.197 \\
Kimi K3.1 Pro, plan & 0.174 & 0.186 & 0.218 & 0.214 & 0.170 & 0.181 \\
Beam 1.0, plan & 0.178 & 0.194 & 0.217 & 0.220 & 0.173 & 0.188 \\
DeepSeek V4.1 Flash, plan & 0.187 & 0.193 & 0.229 & 0.218 & 0.180 & 0.187 \\
JEV-27B System 2, plan & 0.174 & 0.183 & 0.218 & 0.210 & 0.169 & 0.178 \\
JEV-27B System 1, plan & 0.176 & 0.187 & 0.208 & 0.215 & 0.174 & 0.183 \\
Clef-Flash, plan & 0.178 & 0.184 & 0.206 & 0.212 & 0.177 & 0.181 \\
GPT-6 Astra, diff & 0.189 & 0.183 & 0.211 & 0.206 & 0.185 & 0.177 \\
GPT-6.1 Sol, diff & 0.192 & 0.185 & 0.216 & 0.208 & 0.187 & 0.179 \\
Claude Opus 5.5, diff & 0.209 & 0.201 & 0.232 & 0.222 & 0.203 & 0.195 \\
Claude Sonnet 5.5, diff & 0.220 & 0.204 & 0.243 & 0.224 & 0.214 & 0.197 \\
Grok 4.7, diff & 0.199 & 0.199 & 0.226 & 0.219 & 0.192 & 0.192 \\
Gemini 3.7 Flash, diff & 0.314 & 0.206 & 0.299 & 0.226 & 0.315 & 0.201 \\
Kimi K3.1 Pro, diff & 0.178 & 0.181 & 0.212 & 0.209 & 0.174 & 0.176 \\
Beam 1.0, diff & 0.223 & 0.207 & 0.236 & 0.227 & 0.218 & 0.200 \\
DeepSeek V4.1 Flash, diff & 0.220 & 0.205 & 0.244 & 0.226 & 0.212 & 0.198 \\
JEV-27B System 2, diff & 0.193 & 0.197 & 0.217 & 0.217 & 0.188 & 0.191 \\
JEV-27B System 1, diff & 0.177 & 0.185 & 0.203 & 0.213 & 0.176 & 0.181 \\
Clef-Flash, diff & 0.202 & 0.186 & 0.212 & 0.211 & 0.202 & 0.182 \\
Agent's forecast / 10 & 0.244 & 0.206 & 0.243 & 0.228 & 0.244 & 0.200 \\
Fitted baseline & 0.189 & 0.193 & 0.227 & 0.223 & 0.184 & 0.188 \\

%% file: tables/tab_vs_agent.tex
GPT-6 Astra & 0.07 {\scriptsize [$-$0.01, 0.15]} & 0.17 {\scriptsize [0.00, 0.33]} & \textbf{0.23} {\scriptsize [0.08, 0.34]} & 0.09 {\scriptsize [$-$0.07, 0.28]} & \textbf{0.19} {\scriptsize [0.07, 0.39]} \\
GPT-6.1 Sol & 0.08 {\scriptsize [0.00, 0.16]} & \textbf{0.17} {\scriptsize [0.02, 0.33]} & \textbf{0.18} {\scriptsize [0.02, 0.31]} & 0.05 {\scriptsize [$-$0.10, 0.24]} & 0.12 {\scriptsize [$-$0.03, 0.35]} \\
\midrule
Claude Opus 5.5 & \textbf{0.12} {\scriptsize [0.03, 0.21]} & \textbf{0.21} {\scriptsize [0.05, 0.38]} & \textbf{0.19} {\scriptsize [0.02, 0.33]} & 0.06 {\scriptsize [$-$0.10, 0.26]} & 0.14 {\scriptsize [$-$0.02, 0.35]} \\
Claude Sonnet 5.5 & 0.08 {\scriptsize [$-$0.03, 0.19]} & \textbf{0.18} {\scriptsize [0.00, 0.34]} & 0.20 {\scriptsize [$-$0.01, 0.36]} & 0.06 {\scriptsize [$-$0.11, 0.26]} & 0.15 {\scriptsize [$-$0.04, 0.34]} \\
Grok 4.7 & 0.07 {\scriptsize [$-$0.02, 0.16]} & \textbf{0.16} {\scriptsize [0.00, 0.32]} & \textbf{0.21} {\scriptsize [0.04, 0.37]} & 0.08 {\scriptsize [$-$0.07, 0.28]} & 0.15 {\scriptsize [0.00, 0.37]} \\
Gemini 3.7 Flash & 0.04 {\scriptsize [$-$0.08, 0.14]} & 0.13 {\scriptsize [$-$0.01, 0.26]} & 0.11 {\scriptsize [$-$0.05, 0.27]} & $-$0.02 {\scriptsize [$-$0.19, 0.23]} & 0.06 {\scriptsize [$-$0.13, 0.28]} \\
\midrule
Kimi K3.1 Pro & 0.07 {\scriptsize [$-$0.04, 0.16]} & \textbf{0.16} {\scriptsize [0.01, 0.31]} & 0.09 {\scriptsize [$-$0.08, 0.27]} & $-$0.05 {\scriptsize [$-$0.23, 0.21]} & 0.06 {\scriptsize [$-$0.12, 0.31]} \\
Beam 1.0 & 0.05 {\scriptsize [$-$0.06, 0.16]} & 0.15 {\scriptsize [0.00, 0.30]} & 0.07 {\scriptsize [$-$0.05, 0.23]} & $-$0.06 {\scriptsize [$-$0.22, 0.17]} & $-$0.03 {\scriptsize [$-$0.20, 0.23]} \\
DeepSeek V4.1 Flash & 0.04 {\scriptsize [$-$0.05, 0.12]} & 0.13 {\scriptsize [$-$0.02, 0.28]} & 0.08 {\scriptsize [$-$0.06, 0.21]} & $-$0.05 {\scriptsize [$-$0.21, 0.17]} & 0.06 {\scriptsize [$-$0.13, 0.33]} \\
\midrule
JEV-27B System 2 & \textbf{0.12} {\scriptsize [0.04, 0.19]} & \textbf{0.21} {\scriptsize [0.06, 0.36]} & 0.11 {\scriptsize [$-$0.03, 0.29]} & $-$0.02 {\scriptsize [$-$0.22, 0.26]} & 0.01 {\scriptsize [$-$0.19, 0.30]} \\
JEV-27B System 1 & $-$0.01 {\scriptsize [$-$0.11, 0.09]} & 0.09 {\scriptsize [$-$0.09, 0.26]} & 0.10 {\scriptsize [$-$0.03, 0.27]} & $-$0.04 {\scriptsize [$-$0.23, 0.23]} & $-$0.02 {\scriptsize [$-$0.20, 0.24]} \\
Clef-Flash & 0.02 {\scriptsize [$-$0.08, 0.12]} & 0.12 {\scriptsize [$-$0.03, 0.28]} & 0.01 {\scriptsize [$-$0.11, 0.11]} & $-$0.12 {\scriptsize [$-$0.26, 0.08]} & $-$0.10 {\scriptsize [$-$0.27, 0.11]} \\

%% file: tables/tab_metadata.tex
metadata & 0.543 {\scriptsize [0.43, 0.65]} & 0.199 & -- \\
metadata + Astra & 0.599 {\scriptsize [0.49, 0.70]} & 0.187 & 0.06 {\scriptsize [0.01, 0.11]} \\
Astra alone & 0.679 & 0.166 & 0.14 {\scriptsize [$-$0.01, 0.28]} \\
metadata + Sol & 0.594 {\scriptsize [0.48, 0.70]} & 0.187 & 0.05 {\scriptsize [0.00, 0.10]} \\
Sol alone & 0.688 & 0.165 & 0.14 {\scriptsize [0.00, 0.28]} \\
metadata + Opus & 0.628 {\scriptsize [0.51, 0.74]} & 0.175 & 0.08 {\scriptsize [0.01, 0.16]} \\
Opus alone & 0.728 & 0.169 & 0.19 {\scriptsize [0.04, 0.33]} \\
metadata + JevTwo & 0.609 {\scriptsize [0.50, 0.72]} & 0.192 & 0.07 {\scriptsize [0.02, 0.12]} \\
JevTwo alone & 0.724 & 0.174 & 0.18 {\scriptsize [0.06, 0.30]} \\

%% file: tables/tab_baselines.tex
Rank five & GPT-6 Astra & 0.08 [$-$0.23, 0.39] & 0.20 [$-$0.10, 0.48] & \textbf{0.41} [0.05, 0.73] \\
 & GPT-6.1 Sol & 0.06 [$-$0.25, 0.38] & 0.21 [$-$0.12, 0.51] & \textbf{0.42} [0.02, 0.79] \\
 & Claude Opus 5.5 & $-$0.06 [$-$0.33, 0.18] & 0.04 [$-$0.24, 0.26] & 0.24 [$-$0.10, 0.54] \\
 & Claude Sonnet 5.5 & $-$0.06 [$-$0.34, 0.20] & 0.07 [$-$0.21, 0.30] & 0.27 [$-$0.07, 0.58] \\
 & Grok 4.7 & $-$0.01 [$-$0.33, 0.26] & $-$0.14 [$-$0.47, 0.16] & 0.07 [$-$0.35, 0.41] \\
 & Gemini 3.7 Flash & $-$0.03 [$-$0.36, 0.25] & 0.09 [$-$0.25, 0.37] & 0.30 [$-$0.13, 0.67] \\
 & Kimi K3.1 Pro & 0.05 [$-$0.19, 0.29] & 0.14 [$-$0.13, 0.35] & \textbf{0.35} [0.00, 0.65] \\
 & Beam 1.0 & 0.04 [$-$0.19, 0.25] & $-$0.07 [$-$0.32, 0.16] & 0.14 [$-$0.19, 0.43] \\
 & DeepSeek V4.1 Flash & $-$0.01 [$-$0.32, 0.26] & $-$0.16 [$-$0.47, 0.08] & 0.05 [$-$0.34, 0.35] \\
 & JEV-27B System 2 & 0.09 [$-$0.16, 0.32] & $-$0.05 [$-$0.32, 0.20] & 0.15 [$-$0.18, 0.44] \\
 & JEV-27B System 1 & 0.16 [$-$0.18, 0.41] & 0.06 [$-$0.18, 0.27] & 0.27 [$-$0.05, 0.54] \\
 & Clef-Flash & 0.14 [$-$0.11, 0.38] & 0.11 [$-$0.25, 0.41] & 0.31 [$-$0.12, 0.68] \\
 & \multicolumn{4}{l}{\emph{Fitted baseline:} $-$0.185 [$-$0.46, 0.11]; fitted $-$ agent's forecast $-$0.21 [$-$0.35, $-$0.06]} \\
\addlinespace
Better of two & GPT-6 Astra & \textbf{0.20} [0.05, 0.30] & \textbf{0.23} [0.08, 0.34] & \textbf{0.16} [0.03, 0.33] \\
 & GPT-6.1 Sol & \textbf{0.22} [0.05, 0.31] & \textbf{0.18} [0.02, 0.31] & 0.11 [$-$0.01, 0.27] \\
 & Claude Opus 5.5 & 0.10 [$-$0.04, 0.23] & \textbf{0.19} [0.02, 0.33] & 0.12 [$-$0.02, 0.30] \\
 & Claude Sonnet 5.5 & 0.09 [$-$0.11, 0.23] & 0.20 [$-$0.01, 0.36] & 0.13 [$-$0.04, 0.32] \\
 & Grok 4.7 & 0.12 [$-$0.02, 0.21] & \textbf{0.21} [0.04, 0.37] & 0.14 [0.00, 0.34] \\
 & Gemini 3.7 Flash & 0.06 [0.00, 0.10] & 0.11 [$-$0.05, 0.27] & 0.05 [$-$0.12, 0.28] \\
 & Kimi K3.1 Pro & 0.08 [$-$0.03, 0.19] & 0.09 [$-$0.08, 0.27] & 0.02 [$-$0.16, 0.26] \\
 & Beam 1.0 & 0.02 [$-$0.09, 0.13] & 0.07 [$-$0.05, 0.23] & 0.00 [$-$0.15, 0.22] \\
 & DeepSeek V4.1 Flash & 0.09 [$-$0.06, 0.23] & 0.08 [$-$0.06, 0.21] & 0.01 [$-$0.13, 0.23] \\
 & JEV-27B System 2 & 0.05 [$-$0.07, 0.20] & 0.11 [$-$0.03, 0.29] & 0.05 [$-$0.14, 0.30] \\
 & JEV-27B System 1 & 0.06 [$-$0.03, 0.17] & 0.10 [$-$0.03, 0.27] & 0.03 [$-$0.16, 0.27] \\
 & Clef-Flash & $-$0.01 [$-$0.09, 0.09] & 0.01 [$-$0.11, 0.11] & $-$0.06 [$-$0.15, 0.11] \\
 & \multicolumn{4}{l}{\emph{Fitted baseline:} 0.493 [0.32, 0.61]; fitted $-$ agent's forecast 0.07 [$-$0.09, 0.17]} \\
\addlinespace
Score one & GPT-6 Astra & $-$0.02 [$-$0.12, 0.08] & 0.07 [$-$0.01, 0.15] & 0.07 [$-$0.07, 0.21] \\
 & GPT-6.1 Sol & 0.03 [$-$0.06, 0.12] & 0.08 [0.00, 0.16] & 0.08 [$-$0.05, 0.21] \\
 & Claude Opus 5.5 & 0.00 [$-$0.10, 0.10] & \textbf{0.12} [0.03, 0.21] & 0.12 [$-$0.02, 0.26] \\
 & Claude Sonnet 5.5 & $-$0.07 [$-$0.20, 0.06] & 0.08 [$-$0.03, 0.19] & 0.08 [$-$0.07, 0.23] \\
 & Grok 4.7 & $-$0.11 [$-$0.23, 0.01] & 0.07 [$-$0.02, 0.16] & 0.07 [$-$0.06, 0.20] \\
 & Gemini 3.7 Flash & $-$0.08 [$-$0.21, 0.04] & 0.04 [$-$0.08, 0.14] & 0.04 [$-$0.09, 0.16] \\
 & Kimi K3.1 Pro & $-$0.02 [$-$0.15, 0.10] & 0.07 [$-$0.04, 0.16] & 0.07 [$-$0.06, 0.19] \\
 & Beam 1.0 & $-$0.08 [$-$0.22, 0.05] & 0.05 [$-$0.06, 0.16] & 0.06 [$-$0.07, 0.18] \\
 & DeepSeek V4.1 Flash & $-$0.07 [$-$0.20, 0.06] & 0.04 [$-$0.05, 0.12] & 0.04 [$-$0.07, 0.13] \\
 & JEV-27B System 2 & $-$0.04 [$-$0.17, 0.08] & \textbf{0.12} [0.04, 0.19] & 0.12 [$-$0.01, 0.24] \\
 & JEV-27B System 1 & $-$0.05 [$-$0.17, 0.08] & $-$0.01 [$-$0.11, 0.09] & $-$0.01 [$-$0.17, 0.15] \\
 & Clef-Flash & $-$0.02 [$-$0.15, 0.11] & 0.02 [$-$0.08, 0.12] & 0.02 [$-$0.11, 0.16] \\
 & \multicolumn{4}{l}{\emph{Fitted baseline:} 0.608 [0.49, 0.71]; fitted $-$ agent's forecast 0.00 [$-$0.08, 0.09]} \\

%% file: tables/tab_forecast.tex
\multicolumn{7}{l}{\textit{GPT-6 Astra}} \\
\quad Rank five & 0.223 & 0.142 & 0.022 & $-$0.095 & $-$0.08 [$-$0.20, 0.02] & 0.12 [$-$0.20, 0.38] \\
\quad Better of two & 0.649 & 0.639 & 0.424 & 0.559 & $-$0.01 [$-$0.07, 0.07] & 0.22 [0.06, 0.34] \\
\quad Score one & 0.679 & 0.766 & 0.609 & 0.514 & 0.09 [0.03, 0.17] & 0.16 [0.08, 0.23] \\
\addlinespace
\multicolumn{7}{l}{\textit{GPT-6.1 Sol}} \\
\quad Rank five & 0.231 & 0.124 & 0.022 & $-$0.095 & $-$0.11 [$-$0.23, 0.02] & 0.10 [$-$0.22, 0.36] \\
\quad Better of two & 0.608 & 0.646 & 0.424 & 0.559 & 0.04 [$-$0.02, 0.11] & 0.22 [0.08, 0.35] \\
\quad Score one & 0.688 & 0.725 & 0.609 & 0.514 & 0.04 [$-$0.01, 0.09] & 0.12 [0.03, 0.20] \\

%% file: tables/tab_written.tex
GPT-6 Astra & Plan & 46\% & 0.586 & 0.695 & 0.889 \\
 & Plan + written forecast & 50\% & 0.612 & 0.636 & 0.889 \\
GPT-6.1 Sol & Plan & 50\% & 0.579 & 0.610 & 0.833 \\
 & Plan + written forecast & 51\% & 0.625 & 0.644 & 0.833 \\

%% file: tables/tab_self.tex
Better of two & Astra's stated confidence (in the loop) & 0.469 & 0.469 & 0.469 \\
 & Astra's reviewer score (in the loop) & 0.477 & 0.477 & 0.477 \\
 & GPT-6 Astra (same model) & 0.641 & 0.680 & 0.805 \\
 & GPT-6.1 Sol & 0.586 & 0.625 & 0.773 \\
 & Claude Opus 5.5 & 0.562 & 0.625 & 0.734 \\
 & Claude Sonnet 5.5 & 0.516 & 0.633 & 0.680 \\
 & Grok 4.7 & 0.617 & 0.656 & 0.719 \\
 & Gemini 3.7 Flash & 0.547 & 0.594 & 0.641 \\
 & Kimi K3.1 Pro & 0.586 & 0.594 & 0.641 \\
 & Beam 1.0 & 0.508 & 0.547 & 0.562 \\
 & DeepSeek V4.1 Flash & 0.594 & 0.516 & 0.664 \\
 & JEV-27B System 2 & 0.586 & 0.664 & 0.625 \\
 & JEV-27B System 1 & 0.578 & 0.641 & 0.656 \\
 & Clef-Flash & 0.453 & 0.438 & 0.438 \\
\addlinespace
Rank five & Astra's stated confidence (in the loop) & 0.000 & 0.000 & 0.000 \\
 & Astra's reviewer score (in the loop) & 0.131 & 0.131 & 0.131 \\
 & GPT-6 Astra (same model) & 0.159 & 0.294 & 0.336 \\
 & GPT-6.1 Sol & 0.119 & 0.328 & 0.333 \\
 & Claude Opus 5.5 & 0.094 & 0.030 & 0.398 \\
 & Claude Sonnet 5.5 & 0.182 & 0.167 & 0.185 \\
 & Grok 4.7 & 0.154 & $-$0.066 & 0.157 \\
 & Gemini 3.7 Flash & 0.152 & 0.261 & 0.272 \\
 & Kimi K3.1 Pro & 0.217 & 0.159 & 0.218 \\
 & Beam 1.0 & 0.208 & $-$0.042 & $-$0.078 \\
 & DeepSeek V4.1 Flash & 0.165 & $-$0.239 & $-$0.123 \\
 & JEV-27B System 2 & 0.213 & $-$0.057 & $-$0.038 \\
 & JEV-27B System 1 & 0.493 & 0.141 & 0.112 \\
 & Clef-Flash & 0.427 & 0.438 & 0.477 \\
\addlinespace
Score one & Astra's stated confidence (in the loop) & 0.555 & 0.555 & 0.555 \\
 & Astra's reviewer score (in the loop) & 0.569 & 0.569 & 0.569 \\
 & GPT-6 Astra (same model) & 0.577 & 0.635 & 0.671 \\
 & GPT-6.1 Sol & 0.574 & 0.666 & 0.675 \\
 & Claude Opus 5.5 & 0.594 & 0.723 & 0.708 \\
 & Claude Sonnet 5.5 & 0.583 & 0.719 & 0.718 \\
 & Grok 4.7 & 0.556 & 0.634 & 0.679 \\
 & Gemini 3.7 Flash & 0.504 & 0.593 & 0.573 \\
 & Kimi K3.1 Pro & 0.590 & 0.626 & 0.657 \\
 & Beam 1.0 & 0.558 & 0.680 & 0.714 \\
 & DeepSeek V4.1 Flash & 0.532 & 0.579 & 0.682 \\
 & JEV-27B System 2 & 0.576 & 0.683 & 0.687 \\
 & JEV-27B System 1 & 0.599 & 0.588 & 0.692 \\
 & Clef-Flash & 0.569 & 0.565 & 0.677 \\

%% file: tables/tab_helps.tex
Add the implemented diff to the plan & +0.10$^*$ {\scriptsize [0.03, 0.21]} & +0.07 {\scriptsize [$-$0.02, 0.20]} & +0.08$^*$ {\scriptsize [0.00, 0.17]} \\
The task's measured history & +0.08 {\scriptsize [$-$0.02, 0.17]} & +0.12$^*$ {\scriptsize [0.03, 0.20]} & +0.07 {\scriptsize [$-$0.02, 0.22]} \\
The task's measured history, on built-on pairs & +0.13$^*$ {\scriptsize [0.08, 0.24]} & +0.14$^*$ {\scriptsize [0.09, 0.18]} & +0.49$^*$ {\scriptsize [0.26, 0.57]} \\
Lessons from other repositories (test split) & +0.09 {\scriptsize [$-$0.09, 0.25]} & +0.16$^*$ {\scriptsize [0.10, 0.22]} & -- \\
Extra-high instead of low reasoning effort & +0.02 {\scriptsize [$-$0.06, 0.08]} & +0.05 {\scriptsize [$-$0.03, 0.09]} & -- \\
Unrestricted web search & +0.05 {\scriptsize [$-$0.01, 0.11]} & +0.05 {\scriptsize [0.00, 0.12]} & -- \\

%% file: tables/tab_effort.tex
GPT-6 Astra & Rank five & 0.220 & 0.223 & 0.197 & $-$0.02 [$-$0.15, 0.08] & 79 / 1,509 / 3,574 \\
GPT-6 Astra & Better of two & 0.622 & 0.649 & 0.646 & 0.02 [$-$0.06, 0.08] & 26 / 763 / 1,770 \\
GPT-6.1 Sol & Rank five & 0.194 & 0.231 & 0.149 & $-$0.05 [$-$0.20, 0.11] & 93 / 1,196 / 3,065 \\
GPT-6.1 Sol & Better of two & 0.590 & 0.608 & 0.635 & 0.05 [$-$0.03, 0.09] & 34 / 596 / 1,506 \\

%% file: tables/tab_backbone.tex
Rank five & $-$0.07 [$-$0.34, 0.22] & $-$0.05 [$-$0.26, 0.21] & $-$0.12 [$-$0.24, 0.02] & 0.02 [$-$0.22, 0.29] \\
Better of two & $-$0.01 [$-$0.08, 0.06] & 0.02 [$-$0.06, 0.12] & 0.02 [$-$0.06, 0.08] & 0.03 [$-$0.08, 0.15] \\
Score one & 0.01 [$-$0.09, 0.11] & 0.02 [$-$0.04, 0.07] & \textbf{0.12} [0.04, 0.23] & 0.03 [$-$0.04, 0.12] \\

%% file: tables/tab_web_usage.tex
GPT-6 Astra & Rank five & 690 & 20\% & 73\% & 0\% & 63\% & 369 \\
GPT-6 Astra & Better of two & 2,814 & 18\% & 64\% & 4\% & 50\% & 1,160 \\
GPT-6 Astra & Score one & 1,380 & 24\% & 83\% & 7\% & 43\% & 800 \\
GPT-6.1 Sol & Rank five & 690 & 15\% & 50\% & 1\% & 55\% & 262 \\
GPT-6.1 Sol & Better of two & 2,814 & 15\% & 62\% & 2\% & 31\% & 1,105 \\
GPT-6.1 Sol & Score one & 1,380 & 20\% & 73\% & 4\% & 31\% & 728 \\

%% file: tables/tab_web.tex
All units & GPT-6 Astra & Rank five & 47 & 0.201 & 0.223 & $-$0.02 [$-$0.15, 0.07] \\
 & GPT-6 Astra & Better of two & 144 & 0.694 & 0.649 & 0.05 [$-$0.01, 0.11] \\
 & GPT-6 Astra & Score one & 32 & 0.678 & 0.679 & 0.00 [$-$0.03, 0.02] \\
 & GPT-6.1 Sol & Rank five & 47 & 0.246 & 0.231 & 0.02 [$-$0.07, 0.12] \\
 & GPT-6.1 Sol & Better of two & 144 & 0.660 & 0.608 & 0.05 [0.00, 0.12] \\
 & GPT-6.1 Sol & Score one & 32 & 0.695 & 0.688 & 0.01 [$-$0.04, 0.05] \\
\addlinespace
No answer exposed & GPT-6 Astra & Rank five & 26 & 0.231 & 0.260 & $-$0.03 [$-$0.28, 0.12] \\
 & GPT-6 Astra & Better of two & 91 & 0.714 & 0.676 & 0.04 [$-$0.03, 0.12] \\
 & GPT-6 Astra & Score one & 24 & 0.702 & 0.702 & 0.00 [$-$0.02, 0.02] \\
 & GPT-6.1 Sol & Rank five & 26 & 0.339 & 0.287 & 0.05 [$-$0.10, 0.21] \\
 & GPT-6.1 Sol & Better of two & 91 & 0.676 & 0.637 & 0.04 [$-$0.03, 0.13] \\
 & GPT-6.1 Sol & Score one & 24 & 0.722 & 0.725 & 0.00 [$-$0.04, 0.03] \\
\addlinespace
Post hoc: no exposure, broad rule & GPT-6 Astra & Rank five & 26 & 0.231 & 0.260 & $-$0.03 [$-$0.28, 0.12] \\
 & GPT-6 Astra & Better of two & 89 & 0.708 & 0.669 & 0.04 [$-$0.04, 0.12] \\
 & GPT-6 Astra & Score one & 24 & 0.702 & 0.702 & 0.00 [$-$0.02, 0.02] \\
 & GPT-6.1 Sol & Rank five & 26 & 0.339 & 0.287 & 0.05 [$-$0.10, 0.21] \\
 & GPT-6.1 Sol & Better of two & 89 & 0.669 & 0.629 & 0.04 [$-$0.03, 0.13] \\
 & GPT-6.1 Sol & Score one & 24 & 0.722 & 0.725 & 0.00 [$-$0.04, 0.03] \\
\addlinespace
Post hoc: open-source & GPT-6 Astra & Rank five & 21 & 0.164 & 0.177 & $-$0.01 [$-$0.10, 0.04] \\
 & GPT-6 Astra & Better of two & 61 & 0.689 & 0.639 & 0.05 [0.00, 0.19] \\
 & GPT-6 Astra & Score one & 8 & 0.609 & 0.617 & $-$0.01 [$-$0.10, 0.06] \\
 & GPT-6.1 Sol & Rank five & 21 & 0.131 & 0.161 & $-$0.03 [$-$0.10, 0.02] \\
 & GPT-6.1 Sol & Better of two & 61 & 0.648 & 0.566 & 0.08 [0.03, 0.22] \\
 & GPT-6.1 Sol & Score one & 8 & 0.662 & 0.581 & 0.08 [0.01, 0.21] \\
\addlinespace
Post hoc: SOL-ExecBench & GPT-6 Astra & Rank five & 5 & 0.349 & 0.114 & 0.23 -- \\
 & GPT-6 Astra & Better of two & 17 & 0.588 & 0.529 & 0.06 -- \\
 & GPT-6 Astra & Score one & 2 & 0.686 & 0.687 & 0.00 -- \\
 & GPT-6.1 Sol & Rank five & 5 & 0.349 & 0.114 & 0.23 -- \\
 & GPT-6.1 Sol & Better of two & 17 & 0.647 & 0.647 & 0.00 -- \\
 & GPT-6.1 Sol & Score one & 2 & 0.720 & 0.683 & 0.04 -- \\
\addlinespace
Post hoc: AutoResearchExam & GPT-6 Astra & Rank five & 21 & 0.203 & 0.294 & $-$0.09 [$-$0.39, 0.07] \\
 & GPT-6 Astra & Better of two & 66 & 0.727 & 0.689 & 0.04 [$-$0.06, 0.15] \\
 & GPT-6 Astra & Score one & 22 & 0.702 & 0.701 & 0.00 [$-$0.02, 0.02] \\
 & GPT-6.1 Sol & Rank five & 21 & 0.337 & 0.328 & 0.01 [$-$0.15, 0.20] \\
 & GPT-6.1 Sol & Better of two & 66 & 0.674 & 0.636 & 0.04 [$-$0.04, 0.15] \\
 & GPT-6.1 Sol & Score one & 22 & 0.705 & 0.727 & $-$0.02 [$-$0.07, 0.02] \\

%% file: tables/tab_panel.tex
All twelve judges & Rank five & idea & 0.088 & 0.098 & $-$0.01 [$-$0.31, 0.27] \\
All twelve judges & Better of two & idea & 0.493 & 0.625 & $-$0.13 [$-$0.21, $-$0.04] \\
All twelve judges & Score one & idea & 0.599 & 0.589 & 0.01 [$-$0.06, 0.07] \\
Six proprietary judges & Rank five & idea & 0.017 & 0.098 & $-$0.08 [$-$0.33, 0.12] \\
Six proprietary judges & Better of two & idea & 0.566 & 0.625 & $-$0.06 [$-$0.13, $-$0.01] \\
Six proprietary judges & Score one & idea & 0.584 & 0.589 & 0.00 [$-$0.06, 0.05] \\
All twelve judges & Rank five & plan & 0.101 & 0.223 & $-$0.12 [$-$0.31, 0.05] \\
All twelve judges & Better of two & plan & 0.549 & 0.649 & $-$0.10 [$-$0.18, 0.00] \\
All twelve judges & Score one & plan & 0.719 & 0.679 & 0.04 [$-$0.04, 0.13] \\
Six proprietary judges & Rank five & plan & 0.143 & 0.223 & $-$0.08 [$-$0.19, 0.01] \\
Six proprietary judges & Better of two & plan & 0.646 & 0.649 & 0.00 [$-$0.08, 0.08] \\
Six proprietary judges & Score one & plan & 0.705 & 0.679 & 0.03 [$-$0.02, 0.07] \\
All twelve judges & Rank five & diff & 0.225 & 0.415 & $-$0.19 [$-$0.36, $-$0.02] \\
All twelve judges & Better of two & diff & 0.639 & 0.753 & $-$0.11 [$-$0.23, $-$0.01] \\
All twelve judges & Score one & diff & 0.748 & 0.734 & 0.01 [$-$0.03, 0.07] \\
Six proprietary judges & Rank five & diff & 0.345 & 0.415 & $-$0.07 [$-$0.20, 0.06] \\
Six proprietary judges & Better of two & diff & 0.708 & 0.753 & $-$0.05 [$-$0.18, 0.04] \\
Six proprietary judges & Score one & diff & 0.716 & 0.734 & $-$0.02 [$-$0.10, 0.04] \\

%% file: tables/tab_agreement.tex
Astra -- Sol & 0.66 & 30\% & 14\% & 0.67 & 23\% & 9\% \\
Astra -- JEV S1 & 0.33 & 25\% & 17\% & 0.25 & 18\% & 12\% \\
Astra -- JEV S2 & 0.43 & 28\% & 17\% & 0.40 & 21\% & 12\% \\
Astra -- Clef & 0.09 & 22\% & 20\% & 0.12 & 17\% & 14\% \\
Astra -- Opus & 0.66 & 29\% & 14\% & 0.59 & 20\% & 8\% \\
Astra -- Sonnet & 0.54 & 26\% & 14\% & 0.39 & 16\% & 8\% \\
Astra -- Grok & 0.52 & 25\% & 13\% & 0.45 & 17\% & 8\% \\
Astra -- Gemini & 0.55 & 31\% & 17\% & 0.40 & 20\% & 11\% \\
Astra -- Beam & 0.42 & 28\% & 18\% & 0.41 & 23\% & 13\% \\
Astra -- Kimi & 0.55 & 31\% & 17\% & 0.39 & 19\% & 10\% \\
Astra -- DeepSeek & 0.57 & 32\% & 18\% & 0.46 & 21\% & 11\% \\
Sol -- JEV S1 & 0.31 & 27\% & 19\% & 0.25 & 22\% & 15\% \\
Sol -- JEV S2 & 0.44 & 31\% & 20\% & 0.42 & 24\% & 15\% \\
Sol -- Clef & 0.09 & 25\% & 23\% & 0.17 & 22\% & 18\% \\
Sol -- Opus & 0.65 & 31\% & 16\% & 0.55 & 22\% & 10\% \\
Sol -- Sonnet & 0.56 & 29\% & 16\% & 0.42 & 20\% & 10\% \\
Sol -- Grok & 0.46 & 26\% & 15\% & 0.39 & 18\% & 10\% \\
Sol -- Gemini & 0.51 & 32\% & 19\% & 0.51 & 25\% & 13\% \\
Sol -- Beam & 0.43 & 31\% & 20\% & 0.41 & 27\% & 16\% \\
Sol -- Kimi & 0.54 & 33\% & 20\% & 0.32 & 20\% & 13\% \\
Sol -- DeepSeek & 0.53 & 33\% & 20\% & 0.45 & 24\% & 13\% \\
JEV S1 -- JEV S2 & 0.57 & 38\% & 23\% & 0.46 & 31\% & 20\% \\
JEV S1 -- Clef & 0.34 & 35\% & 27\% & 0.35 & 34\% & 25\% \\
JEV S1 -- Opus & 0.31 & 26\% & 19\% & 0.19 & 19\% & 14\% \\
JEV S1 -- Sonnet & 0.26 & 25\% & 19\% & 0.22 & 20\% & 14\% \\
JEV S1 -- Grok & 0.16 & 22\% & 18\% & 0.13 & 17\% & 14\% \\
JEV S1 -- Gemini & 0.47 & 35\% & 23\% & 0.33 & 27\% & 18\% \\
JEV S1 -- Beam & 0.58 & 39\% & 24\% & 0.61 & 38\% & 23\% \\
JEV S1 -- Kimi & 0.53 & 37\% & 24\% & 0.50 & 30\% & 18\% \\
JEV S1 -- DeepSeek & 0.51 & 37\% & 24\% & 0.36 & 27\% & 18\% \\
JEV S2 -- Clef & 0.27 & 34\% & 27\% & 0.13 & 27\% & 23\% \\
JEV S2 -- Opus & 0.50 & 31\% & 19\% & 0.47 & 24\% & 13\% \\
JEV S2 -- Sonnet & 0.47 & 31\% & 19\% & 0.47 & 24\% & 13\% \\
JEV S2 -- Grok & 0.40 & 28\% & 18\% & 0.47 & 24\% & 13\% \\
JEV S2 -- Gemini & 0.60 & 38\% & 23\% & 0.50 & 29\% & 17\% \\
JEV S2 -- Beam & 0.51 & 38\% & 25\% & 0.64 & 37\% & 21\% \\
JEV S2 -- Kimi & 0.60 & 39\% & 24\% & 0.58 & 31\% & 17\% \\
JEV S2 -- DeepSeek & 0.64 & 40\% & 24\% & 0.61 & 32\% & 17\% \\
Clef -- Opus & 0.09 & 24\% & 22\% & 0.12 & 20\% & 17\% \\
Clef -- Sonnet & 0.07 & 24\% & 22\% & 0.14 & 20\% & 17\% \\
Clef -- Grok & 0.01 & 21\% & 21\% & 0.01 & 16\% & 16\% \\
Clef -- Gemini & 0.14 & 31\% & 27\% & 0.23 & 27\% & 21\% \\
Clef -- Beam & 0.22 & 34\% & 29\% & 0.23 & 32\% & 26\% \\
Clef -- Kimi & 0.14 & 31\% & 28\% & 0.09 & 23\% & 21\% \\
Clef -- DeepSeek & 0.12 & 31\% & 28\% & 0.06 & 23\% & 21\% \\
Opus -- Sonnet & 0.68 & 31\% & 15\% & 0.61 & 22\% & 9\% \\
Opus -- Grok & 0.57 & 28\% & 14\% & 0.47 & 19\% & 9\% \\
Opus -- Gemini & 0.57 & 33\% & 19\% & 0.47 & 23\% & 12\% \\
Opus -- Beam & 0.40 & 30\% & 20\% & 0.38 & 24\% & 15\% \\
Opus -- Kimi & 0.54 & 33\% & 19\% & 0.46 & 22\% & 12\% \\
Opus -- DeepSeek & 0.58 & 34\% & 19\% & 0.59 & 26\% & 12\% \\
Sonnet -- Grok & 0.51 & 26\% & 14\% & 0.53 & 20\% & 9\% \\
Sonnet -- Gemini & 0.57 & 33\% & 19\% & 0.56 & 25\% & 12\% \\
Sonnet -- Beam & 0.35 & 28\% & 20\% & 0.41 & 25\% & 15\% \\
Sonnet -- Kimi & 0.46 & 31\% & 19\% & 0.46 & 22\% & 12\% \\
Sonnet -- DeepSeek & 0.50 & 32\% & 19\% & 0.56 & 25\% & 12\% \\
Grok -- Gemini & 0.41 & 28\% & 18\% & 0.37 & 20\% & 12\% \\
Grok -- Beam & 0.31 & 26\% & 19\% & 0.35 & 23\% & 14\% \\
Grok -- Kimi & 0.47 & 30\% & 18\% & 0.34 & 19\% & 11\% \\
Grok -- DeepSeek & 0.46 & 30\% & 18\% & 0.37 & 20\% & 12\% \\
Gemini -- Beam & 0.58 & 39\% & 24\% & 0.56 & 34\% & 20\% \\
Gemini -- Kimi & 0.61 & 39\% & 24\% & 0.50 & 27\% & 15\% \\
Gemini -- DeepSeek & 0.62 & 40\% & 24\% & 0.59 & 30\% & 16\% \\
Beam -- Kimi & 0.58 & 40\% & 25\% & 0.59 & 34\% & 19\% \\
Beam -- DeepSeek & 0.60 & 40\% & 25\% & 0.56 & 34\% & 20\% \\
Kimi -- DeepSeek & 0.62 & 40\% & 25\% & 0.71 & 32\% & 15\% \\
\midrule
All twelve, all wrong & -- & 11\% & 0.0\% & -- & 4\% & 0.0\% \\

%% file: tables/tab_broken.tex
GPT-6 Astra & 0.513 [0.40, 0.64] & 0.476 [0.30, 0.66] & 0.609 [0.49, 0.74] & 0.624 [0.43, 0.81] & \textbf{0.620} [0.52, 0.73] & 0.545 [0.44, 0.65] \\
GPT-6.1 Sol & 0.500 [0.39, 0.62] & 0.431 [0.27, 0.60] & 0.627 [0.50, 0.75] & 0.585 [0.41, 0.77] & \textbf{0.609} [0.52, 0.70] & 0.609 [0.50, 0.73] \\
\addlinespace
Claude Opus 5.5 & 0.562 [0.47, 0.67] & 0.482 [0.32, 0.64] & \textbf{0.646} [0.53, 0.76] & 0.578 [0.39, 0.78] & 0.592 [0.49, 0.70] & 0.584 [0.47, 0.69] \\
Claude Sonnet 5.5 & 0.496 [0.37, 0.64] & 0.540 [0.39, 0.67] & \textbf{0.650} [0.55, 0.76] & 0.654 [0.49, 0.82] & 0.486 [0.36, 0.62] & 0.489 [0.37, 0.61] \\
Grok 4.7 & 0.520 [0.40, 0.64] & 0.486 [0.29, 0.67] & 0.592 [0.49, 0.71] & 0.577 [0.41, 0.74] & 0.555 [0.45, 0.67] & 0.510 [0.38, 0.63] \\
Gemini 3.7 Flash & 0.554 [0.43, 0.70] & 0.585 [0.40, 0.76] & 0.631 [0.49, 0.75] & 0.627 [0.47, 0.78] & 0.594 [0.47, 0.72] & 0.488 [0.35, 0.62] \\
\addlinespace
Kimi K3.1 Pro & 0.546 [0.44, 0.67] & 0.511 [0.35, 0.66] & 0.606 [0.49, 0.72] & 0.632 [0.49, 0.78] & 0.596 [0.50, 0.69] & 0.584 [0.47, 0.71] \\
Beam 1.0 & 0.556 [0.43, 0.69] & 0.527 [0.34, 0.71] & 0.606 [0.47, 0.76] & 0.647 [0.47, 0.81] & \textbf{0.677} [0.58, 0.76] & \textbf{0.631} [0.53, 0.73] \\
DeepSeek V4.1 Flash & 0.499 [0.40, 0.60] & 0.433 [0.28, 0.59] & 0.609 [0.48, 0.75] & 0.632 [0.46, 0.78] & 0.550 [0.41, 0.69] & 0.552 [0.37, 0.73] \\
\addlinespace
JEV-27B System 2 & 0.493 [0.38, 0.63] & 0.474 [0.34, 0.60] & 0.583 [0.47, 0.71] & 0.620 [0.46, 0.78] & 0.571 [0.44, 0.70] & 0.567 [0.41, 0.74] \\
JEV-27B System 1 & 0.553 [0.46, 0.66] & 0.546 [0.41, 0.68] & \textbf{0.654} [0.53, 0.77] & 0.510 [0.37, 0.65] & \textbf{0.615} [0.50, 0.72] & 0.560 [0.41, 0.72] \\
Clef-Flash & 0.573 [0.47, 0.67] & 0.568 [0.41, 0.71] & 0.489 [0.39, 0.61] & \textbf{0.352} [0.23, 0.47] & 0.462 [0.34, 0.60] & 0.448 [0.25, 0.63] \\

%% file: tables/tab_targets.tex
GPT-6 Astra & idea & 0.609 & 0.589 & 0.070 & 0.202 & 0.128 & 0.04 \\
GPT-6 Astra & plan & 0.625 & 0.575 & 0.094 & 0.166 & 0.074 & $-$0.02 \\
GPT-6 Astra & diff & 0.602 & 0.534 & 0.218 & 0.189 & 0.112 & 0.05 \\
\addlinespace
GPT-6.1 Sol & idea & 0.602 & 0.562 & 0.119 & 0.202 & 0.119 & 0.04 \\
GPT-6.1 Sol & plan & 0.656 & 0.527 & 0.137 & 0.165 & 0.079 & $-$0.02 \\
GPT-6.1 Sol & diff & 0.664 & 0.548 & 0.185 & 0.192 & 0.116 & 0.05 \\
\addlinespace
Claude Opus 5.5 & idea & 0.609 & 0.568 & 0.128 & 0.200 & 0.071 & $-$0.03 \\
Claude Opus 5.5 & plan & 0.656 & 0.486 & 0.112 & 0.169 & 0.067 & $-$0.05 \\
Claude Opus 5.5 & diff & 0.695 & 0.541 & 0.231 & 0.209 & 0.107 & 0.03 \\
\addlinespace
Claude Sonnet 5.5 & idea & 0.500 & 0.610 & $-$0.022 & 0.211 & 0.106 & $-$0.05 \\
Claude Sonnet 5.5 & plan & 0.672 & 0.616 & 0.142 & 0.174 & 0.096 & $-$0.08 \\
Claude Sonnet 5.5 & diff & 0.633 & 0.644 & 0.244 & 0.220 & 0.148 & 0.03 \\
\addlinespace
Grok 4.7 & idea & 0.468 & 0.638 & $-$0.083 & 0.204 & 0.095 & $-$0.06 \\
Grok 4.7 & plan & 0.484 & 0.534 & 0.184 & 0.179 & 0.087 & $-$0.08 \\
Grok 4.7 & diff & 0.477 & 0.651 & 0.149 & 0.199 & 0.080 & $-$0.02 \\
\addlinespace
Gemini 3.7 Flash & idea & 0.547 & 0.479 & 0.052 & 0.305 & 0.309 & 0.19 \\
Gemini 3.7 Flash & plan & 0.680 & 0.425 & 0.043 & 0.240 & 0.229 & 0.15 \\
Gemini 3.7 Flash & diff & 0.680 & 0.425 & 0.263 & 0.314 & 0.320 & 0.23 \\
\addlinespace
Kimi K3.1 Pro & idea & 0.656 & 0.562 & 0.088 & 0.209 & 0.137 & 0.02 \\
Kimi K3.1 Pro & plan & 0.688 & 0.486 & 0.045 & 0.174 & 0.083 & $-$0.05 \\
Kimi K3.1 Pro & diff & 0.695 & 0.527 & 0.091 & 0.178 & 0.090 & 0.00 \\
\addlinespace
Beam 1.0 & idea & 0.586 & 0.596 & $-$0.011 & 0.223 & 0.131 & 0.00 \\
Beam 1.0 & plan & 0.594 & 0.548 & $-$0.033 & 0.178 & 0.085 & $-$0.04 \\
Beam 1.0 & diff & 0.625 & 0.562 & 0.159 & 0.223 & 0.155 & 0.08 \\
\addlinespace
DeepSeek V4.1 Flash & idea & 0.508 & 0.589 & 0.011 & 0.219 & 0.112 & $-$0.03 \\
DeepSeek V4.1 Flash & plan & 0.602 & 0.534 & 0.071 & 0.187 & 0.103 & $-$0.07 \\
DeepSeek V4.1 Flash & diff & 0.602 & 0.582 & 0.160 & 0.220 & 0.134 & 0.02 \\
\addlinespace
JEV-27B System 2 & idea & 0.461 & 0.521 & $-$0.070 & 0.205 & 0.075 & $-$0.04 \\
JEV-27B System 2 & plan & 0.602 & 0.514 & 0.076 & 0.174 & 0.071 & $-$0.07 \\
JEV-27B System 2 & diff & 0.578 & 0.562 & 0.153 & 0.193 & 0.093 & 0.00 \\
\addlinespace
JEV-27B System 1 & idea & 0.531 & 0.548 & $-$0.043 & 0.202 & 0.143 & 0.08 \\
JEV-27B System 1 & plan & 0.672 & 0.534 & $-$0.091 & 0.176 & 0.103 & 0.01 \\
JEV-27B System 1 & diff & 0.656 & 0.534 & $-$0.077 & 0.177 & 0.112 & 0.05 \\
\addlinespace
Clef-Flash & idea & 0.609 & 0.479 & 0.064 & 0.213 & 0.125 & 0.06 \\
Clef-Flash & plan & 0.594 & 0.466 & 0.000 & 0.178 & 0.108 & 0.03 \\
Clef-Flash & diff & 0.547 & 0.438 & 0.052 & 0.202 & 0.163 & 0.14 \\
\addlinespace
Agent's forecast &  & 0.742 & 0.567 & $-$0.007 & 0.244 & 0.227 & 0.20 \\
Smaller diff first &  & 0.484 & 0.712 & 0.019 & 0.330 & 0.292 & 0.20 \\
Larger diff first &  & 0.516 & 0.288 & $-$0.006 & 0.337 & 0.297 & 0.21 \\
Constant base rate &  & -- & -- & -- & 0.206 & -- & -- \\

%% file: tables/tab_features.tex
GPT-6 Astra & idea & 0.06 & 0.648 & 0.618 \\
GPT-6 Astra & plan & 0.14 & 0.719 & 0.684 \\
GPT-6 Astra & diff & 0.13 & 0.716 & 0.689 \\
GPT-6.1 Sol & idea & 0.05 & 0.649 & 0.621 \\
GPT-6.1 Sol & plan & 0.14 & 0.720 & 0.687 \\
GPT-6.1 Sol & diff & 0.13 & 0.715 & 0.690 \\
Claude Opus 5.5 & idea & 0.02 & 0.609 & 0.604 \\
Claude Opus 5.5 & plan & 0.05 & 0.717 & 0.709 \\
Claude Opus 5.5 & diff & 0.24 & 0.660 & 0.671 \\
Claude Sonnet 5.5 & idea & 0.03 & 0.583 & 0.586 \\
Claude Sonnet 5.5 & plan & 0.05 & 0.700 & 0.680 \\
Claude Sonnet 5.5 & diff & 0.20 & 0.650 & 0.658 \\
Grok 4.7 & idea & 0.05 & 0.625 & 0.582 \\
Grok 4.7 & plan & 0.11 & 0.703 & 0.657 \\
Grok 4.7 & diff & 0.18 & 0.660 & 0.644 \\
Gemini 3.7 Flash & idea & 0.04 & 0.551 & 0.570 \\
Gemini 3.7 Flash & plan & 0.07 & 0.661 & 0.672 \\
Gemini 3.7 Flash & diff & 0.20 & 0.625 & 0.651 \\
Kimi K3.1 Pro & idea & 0.05 & 0.629 & 0.607 \\
Kimi K3.1 Pro & plan & 0.12 & 0.707 & 0.666 \\
Kimi K3.1 Pro & diff & 0.09 & 0.723 & 0.694 \\
Beam 1.0 & idea & 0.01 & 0.553 & 0.558 \\
Beam 1.0 & plan & 0.09 & 0.691 & 0.663 \\
Beam 1.0 & diff & 0.22 & 0.654 & 0.663 \\
DeepSeek V4.1 Flash & idea & 0.03 & 0.563 & 0.569 \\
DeepSeek V4.1 Flash & plan & 0.06 & 0.654 & 0.642 \\
DeepSeek V4.1 Flash & diff & 0.19 & 0.635 & 0.642 \\
JEV-27B System 2 & idea & 0.03 & 0.601 & 0.581 \\
JEV-27B System 2 & plan & 0.12 & 0.702 & 0.667 \\
JEV-27B System 2 & diff & 0.18 & 0.672 & 0.654 \\
JEV-27B System 1 & idea & 0.16 & 0.653 & 0.605 \\
JEV-27B System 1 & plan & 0.29 & 0.721 & 0.674 \\
JEV-27B System 1 & diff & 0.26 & 0.730 & 0.685 \\
Clef-Flash & idea & 0.06 & 0.608 & 0.580 \\
Clef-Flash & plan & 0.18 & 0.707 & 0.663 \\
Clef-Flash & diff & 0.25 & 0.705 & 0.658 \\

%% file: tables/tab_noise.tex
Open-source & 72 & 67 & 0.83 [0.73, 0.88] & 67 & 66 & 0.996 [0.99, 1.00] \\
AutoResearchExam & 317 & 71 & 0.82 [0.71, 0.93] & 155 & 30 & 0.934 [0.92, 1.00] \\
SOL-ExecBench & 38 & 3 & -- & 18 & 0 & -- \\
All & 427 & 141 & 0.84 [0.77, 0.90] & 240 & 96 & 0.976 [0.94, 1.00] \\

%% file: tables/tab_policy.tex
Open-source (21) & One at random & 39 & 50\% & 78 \\
 & Judge ideas, build the top one & 42 & 52\% & 79 \\
 & Judge plans, build the top one & 108 & 48\% & 228 \\
 & Build all five, judge diffs, measure the top & 124 & 67\% & 185 \\
 & Build and measure all five & 194 & 95\% & 203 \\
\addlinespace
AutoResearchExam (21) & One at random & 31 & 8\% & 405 \\
 & Judge ideas, build the top one & 34 & 10\% & 355 \\
 & Judge plans, build the top one & 81 & 19\% & 423 \\
 & Build all five, judge diffs, measure the top & 124 & 19\% & 651 \\
 & Build and measure all five & 154 & 38\% & 405 \\
\addlinespace
SOL-ExecBench (5) & One at random & 17 & 24\% & 71 \\
 & Judge ideas, build the top one & 20 & 40\% & 50 \\
 & Judge plans, build the top one & 55 & 40\% & 138 \\
 & Build all five, judge diffs, measure the top & 59 & 40\% & 146 \\
 & Build and measure all five & 85 & 60\% & 142 \\

%% file: tables/tab_gate.tex
No gate & -- & 215 {\scriptsize [116, 401]} & 244 {\scriptsize [187, 335]} & 67 {\scriptsize [31, 133]} & 209 {\scriptsize [158, 283]} \\
\midrule
Idea & GPT-6 Astra & 249 {\scriptsize [100, 611]} & 296 {\scriptsize [173, 684]} & 80 {\scriptsize [37, 340]} & 240 {\scriptsize [149, 421]} & 22\% \\
 & GPT-6.1 Sol & 227 {\scriptsize [99, 470]} & 292 {\scriptsize [182, 614]} & 68 {\scriptsize [34, 177]} & 224 {\scriptsize [148, 363]} & 28\% \\
 & Claude Opus 5.5 & 160 {\scriptsize [103, 346]} & 321 {\scriptsize [214, 598]} & 69 {\scriptsize [34, 138]} & 219 {\scriptsize [161, 327]} & 47\% \\
 & JEV-27B System 2 & 228 {\scriptsize [128, 417]} & 264 {\scriptsize [202, 371]} & 77 {\scriptsize [36, 152]} & 225 {\scriptsize [172, 304]} & 99\% \\
 & Agent's reviewer forecast & 160 {\scriptsize [99, 321]} & 220 {\scriptsize [167, 314]} & 64 {\scriptsize [31, 146]} & 183 {\scriptsize [142, 241]} & 70\% \\
 & Fitted baseline & 228 {\scriptsize [104, 445]} & 264 {\scriptsize [184, 437]} & 65 {\scriptsize [31, 127]} & 207 {\scriptsize [143, 310]} & 50\% \\
\addlinespace
Plan & GPT-6 Astra & 216 {\scriptsize [117, 402]} & 247 {\scriptsize [190, 350]} & 71 {\scriptsize [31, 148]} & 213 {\scriptsize [162, 290]} & 92\% \\
 & GPT-6.1 Sol & 216 {\scriptsize [117, 402]} & 262 {\scriptsize [200, 381]} & 71 {\scriptsize [31, 148]} & 220 {\scriptsize [167, 300]} & 91\% \\
 & Claude Opus 5.5 & 231 {\scriptsize [116, 426]} & 267 {\scriptsize [203, 390]} & 77 {\scriptsize [31, 175]} & 229 {\scriptsize [173, 316]} & 76\% \\
 & JEV-27B System 2 & 235 {\scriptsize [123, 433]} & 268 {\scriptsize [207, 384]} & 110 {\scriptsize [38, 271]} & 240 {\scriptsize [182, 322]} & 71\% \\
 & Agent's reviewer forecast & 319 {\scriptsize [145, 590]} & 236 {\scriptsize [181, 335]} & 72 {\scriptsize [31, 172]} & 229 {\scriptsize [169, 318]} & 71\% \\
 & Fitted baseline & 247 {\scriptsize [124, 467]} & 254 {\scriptsize [197, 349]} & 67 {\scriptsize [31, 133]} & 222 {\scriptsize [168, 303]} & 92\% \\
\addlinespace
Diff & GPT-6 Astra & 216 {\scriptsize [117, 403]} & 249 {\scriptsize [193, 342]} & 68 {\scriptsize [31, 134]} & 212 {\scriptsize [161, 288]} & 100\% \\
 & GPT-6.1 Sol & 216 {\scriptsize [117, 403]} & 249 {\scriptsize [193, 342]} & 68 {\scriptsize [31, 134]} & 212 {\scriptsize [161, 288]} & 100\% \\
 & Claude Opus 5.5 & 241 {\scriptsize [122, 437]} & 266 {\scriptsize [203, 384]} & 67 {\scriptsize [31, 123]} & 228 {\scriptsize [172, 310]} & 85\% \\
 & JEV-27B System 2 & 237 {\scriptsize [133, 430]} & 288 {\scriptsize [221, 396]} & 75 {\scriptsize [36, 146]} & 241 {\scriptsize [184, 322]} & 100\% \\
 & Agent's reviewer forecast & 215 {\scriptsize [116, 401]} & 244 {\scriptsize [187, 335]} & 66 {\scriptsize [31, 131]} & 209 {\scriptsize [158, 283]} & 100\% \\
 & Fitted baseline & 224 {\scriptsize [117, 428]} & 244 {\scriptsize [187, 335]} & 67 {\scriptsize [31, 133]} & 211 {\scriptsize [159, 287]} & 99\% \\

%% file: tables/tab_costs_agent.tex
Open-source & 88 & 16.7 [10.4, 22.8] & 3.8 [2.1, 7.8] & 18.2 [12.7, 30.5] & 4.3 [1.8, 9.0] & 1.0M \\
AutoResearchExam & 334 & 11.7 [8.6, 15.4] & 10.9 [7.6, 15.1] & 8.3 [4.0, 17.9] & 0.9 [0.4, 2.4] & 1.7M \\
SOL-ExecBench & 38 & 8.8 [7.5, 10.3] & 0.9 [0.7, 1.2] & 7.4 [6.5, 12.3] & 9.3 [6.8, 16.8] & 0.2M \\

%% file: tables/tab_history_interval.tex
GPT-6 Astra & plan & 427 & 0.679 {\scriptsize [0.58, 0.77]} & 0.696 {\scriptsize [0.61, 0.79]} & 0.691 {\scriptsize [0.59, 0.78]} & 0.02 {\scriptsize [$-$0.03, 0.05]} & 0.00 {\scriptsize [$-$0.07, 0.06]} & 0.01 {\scriptsize [$-$0.03, 0.06]} \\
 & idea & 427 & 0.589 {\scriptsize [0.49, 0.68]} & 0.577 {\scriptsize [0.47, 0.68]} & 0.596 {\scriptsize [0.49, 0.70]} & $-$0.01 {\scriptsize [$-$0.05, 0.02]} & 0.02 {\scriptsize [$-$0.04, 0.07]} & 0.01 {\scriptsize [$-$0.06, 0.07]} \\
\addlinespace
GPT-6.1 Sol & plan & 427 & 0.688 {\scriptsize [0.60, 0.78]} & 0.677 {\scriptsize [0.58, 0.77]} & 0.685 {\scriptsize [0.58, 0.78]} & $-$0.01 {\scriptsize [$-$0.04, 0.02]} & 0.01 {\scriptsize [$-$0.04, 0.05]} & 0.00 {\scriptsize [$-$0.05, 0.04]} \\
 & idea & 427 & 0.640 {\scriptsize [0.54, 0.74]} & 0.560 {\scriptsize [0.44, 0.67]} & 0.586 {\scriptsize [0.47, 0.69]} & \textbf{$-$0.08} {\scriptsize [$-$0.18, 0.00]} & 0.03 {\scriptsize [$-$0.02, 0.08]} & $-$0.05 {\scriptsize [$-$0.16, 0.04]} \\
\addlinespace
Claude Opus 5.5 & plan & 427 & 0.728 {\scriptsize [0.62, 0.83]} & 0.732 {\scriptsize [0.63, 0.83]} & 0.661 {\scriptsize [0.54, 0.76]} & 0.00 {\scriptsize [$-$0.01, 0.02]} & \textbf{$-$0.07} {\scriptsize [$-$0.13, $-$0.02]} & \textbf{$-$0.07} {\scriptsize [$-$0.12, $-$0.02]} \\
 & idea & 427 & 0.609 {\scriptsize [0.50, 0.72]} & 0.581 {\scriptsize [0.46, 0.70]} & 0.590 {\scriptsize [0.48, 0.69]} & $-$0.03 {\scriptsize [$-$0.07, 0.00]} & 0.01 {\scriptsize [$-$0.05, 0.07]} & $-$0.02 {\scriptsize [$-$0.09, 0.05]} \\

%% file: tables/tab_hist_cells.tex
GPT-6 Astra & 0.362 $\to$ 0.483 & 0.333 $\to$ 0.556 & 0.671 $\to$ 0.758 & 0.542 $\to$ 0.562 \\
GPT-6.1 Sol & 0.356 $\to$ 0.494 & 0.444 $\to$ 0.556 & 0.642 $\to$ 0.762 & 0.438 $\to$ 0.583 \\
Claude Opus 5.5 & 0.259 $\to$ 0.747 & 0.333 $\to$ 0.889 & 0.646 $\to$ 0.700 & 0.479 $\to$ 0.646 \\
Agent's stated confidence & 0.799 & 0.667 & 0.562 & 0.542 \\

%% file: tables/tab_builton.tex
GPT-6 Astra & 0.689 {\scriptsize [0.54, 0.90]} & 0.320 {\scriptsize [0.18, 0.45]} \\
GPT-6.1 Sol & 0.636 {\scriptsize [0.49, 0.82]} & 0.326 {\scriptsize [0.22, 0.43]} \\
\midrule
Claude Opus 5.5 & 0.636 {\scriptsize [0.46, 0.85]} & 0.230 {\scriptsize [0.16, 0.39]} \\
Claude Sonnet 5.5 & 0.644 {\scriptsize [0.44, 0.81]} & 0.275 {\scriptsize [0.13, 0.36]} \\
Grok 4.7 & 0.659 {\scriptsize [0.49, 0.85]} & 0.213 {\scriptsize [0.15, 0.37]} \\
Gemini 3.7 Flash & 0.598 {\scriptsize [0.43, 0.78]} & 0.129 {\scriptsize [0.04, 0.39]} \\
\midrule
Kimi K3.1 Pro & 0.576 {\scriptsize [0.36, 0.78]} & 0.163 {\scriptsize [0.07, 0.22]} \\
Beam 1.0 & 0.530 {\scriptsize [0.39, 0.69]} & 0.157 {\scriptsize [0.08, 0.41]} \\
DeepSeek V4.1 Flash & 0.523 {\scriptsize [0.34, 0.77]} & 0.169 {\scriptsize [0.10, 0.32]} \\
\midrule
JEV-27B System 2 & 0.644 {\scriptsize [0.48, 0.82]} & 0.129 {\scriptsize [0.08, 0.28]} \\
JEV-27B System 1 & 0.636 {\scriptsize [0.48, 0.80]} & 0.258 {\scriptsize [0.21, 0.38]} \\
Clef-Flash & 0.439 {\scriptsize [0.28, 0.68]} & 0.348 {\scriptsize [0.19, 0.47]} \\
\midrule
Agent's stated confidence & 0.470 {\scriptsize [0.29, 0.66]} & 0.792 {\scriptsize [0.54, 0.86]} \\
Agent's reviewer forecast & 0.492 {\scriptsize [0.31, 0.73]} & 0.618 {\scriptsize [0.40, 0.70]} \\

%% file: tables/tab_history.tex
Rank five & GPT-6 Astra & plan & 47 & 0.223 & 0.291 & 0.07 [$-$0.08, 0.19] & 0.02 [$-$0.26, 0.21] & 0.39 [0.02, 0.72] \\
 & GPT-6 Astra & idea & 47 & 0.098 & 0.194 & 0.10 [$-$0.08, 0.27] & 0.16 [0.01, 0.32] & 0.29 [$-$0.01, 0.60] \\
 & GPT-6.1 Sol & plan & 47 & 0.231 & 0.257 & 0.03 [$-$0.08, 0.12] & $-$0.02 [$-$0.19, 0.09] & 0.35 [$-$0.04, 0.71] \\
 & GPT-6.1 Sol & idea & 47 & 0.079 & 0.169 & 0.09 [$-$0.07, 0.29] & 0.12 [$-$0.01, 0.29] & 0.26 [$-$0.06, 0.59] \\
 & Claude Opus 5.5 & plan & 47 & 0.059 & 0.156 & 0.10 [$-$0.08, 0.28] & 0.16 [$-$0.07, 0.39] & 0.25 [$-$0.07, 0.59] \\
 & Claude Opus 5.5 & idea & 47 & $-$0.033 & 0.082 & 0.11 [$-$0.08, 0.36] & 0.15 [$-$0.09, 0.44] & 0.18 [$-$0.13, 0.45] \\
\addlinespace
Better of two & GPT-6 Astra & plan & 144 & 0.649 & 0.726 & 0.08 [$-$0.02, 0.17] & 0.09 [$-$0.01, 0.19] & 0.17 [0.05, 0.32] \\
 & GPT-6 Astra & idea & 144 & 0.625 & 0.733 & \textbf{0.11} [0.03, 0.18] & 0.12 [0.02, 0.21] & 0.17 [0.04, 0.31] \\
 & GPT-6.1 Sol & plan & 144 & 0.608 & 0.733 & \textbf{0.12} [0.03, 0.20] & 0.12 [0.03, 0.19] & 0.17 [0.08, 0.30] \\
 & GPT-6.1 Sol & idea & 144 & 0.639 & 0.705 & \textbf{0.07} [0.02, 0.13] & 0.05 [0.00, 0.12] & 0.15 [0.01, 0.29] \\
 & Claude Opus 5.5 & plan & 144 & 0.618 & 0.691 & 0.07 [$-$0.02, 0.22] & 0.05 [$-$0.02, 0.17] & 0.13 [$-$0.01, 0.35] \\
 & Claude Opus 5.5 & idea & 144 & 0.528 & 0.698 & \textbf{0.17} [0.07, 0.28] & 0.17 [0.05, 0.29] & 0.14 [0.01, 0.30] \\
\addlinespace
Score one & GPT-6 Astra & plan & 32 & 0.679 & 0.691 & 0.01 [$-$0.03, 0.06] & -- & 0.18 [0.02, 0.34] \\
 & GPT-6 Astra & idea & 32 & 0.589 & 0.596 & 0.01 [$-$0.06, 0.07] & -- & 0.08 [$-$0.09, 0.25] \\
 & GPT-6.1 Sol & plan & 32 & 0.688 & 0.685 & 0.00 [$-$0.05, 0.04] & -- & 0.17 [0.01, 0.33] \\
 & GPT-6.1 Sol & idea & 32 & 0.640 & 0.586 & $-$0.05 [$-$0.16, 0.04] & -- & 0.07 [$-$0.09, 0.24] \\
 & Claude Opus 5.5 & plan & 32 & 0.728 & 0.661 & \textbf{$-$0.07} [$-$0.12, $-$0.02] & -- & 0.15 [$-$0.01, 0.31] \\
 & Claude Opus 5.5 & idea & 32 & 0.609 & 0.590 & $-$0.02 [$-$0.09, 0.05] & -- & 0.08 [$-$0.08, 0.24] \\

%% file: tables/tab_intervals.tex
GPT-6 Astra & plan & interval & 290 & 68\% & 0.050 & 0.089 & 0.05 \\
GPT-6 Astra & plan & history & 290 & 70\% & 0.045 & 0.088 & 0.29 \\
GPT-6 Astra & idea & interval & 290 & 64\% & 0.072 & 0.140 & 0.10 \\
GPT-6 Astra & idea & history & 290 & 68\% & 0.056 & 0.103 & 0.24 \\
GPT-6.1 Sol & plan & interval & 290 & 67\% & 0.048 & 0.087 & 0.15 \\
GPT-6.1 Sol & plan & history & 290 & 68\% & 0.043 & 0.083 & 0.36 \\
GPT-6.1 Sol & idea & interval & 290 & 63\% & 0.077 & 0.130 & 0.08 \\
GPT-6.1 Sol & idea & history & 290 & 66\% & 0.056 & 0.103 & 0.18 \\
Claude Opus 5.5 & plan & interval & 290 & 68\% & 0.057 & 0.077 & 0.13 \\
Claude Opus 5.5 & plan & history & 290 & 70\% & 0.053 & 0.082 & 0.27 \\
Claude Opus 5.5 & idea & interval & 290 & 63\% & 0.065 & 0.117 & 0.18 \\
Claude Opus 5.5 & idea & history & 290 & 68\% & 0.057 & 0.085 & 0.16 \\

%% file: tables/tab_lessons.tex
\item Start with a skeptical prior. Using the supplied outcome classes, only 82/320 changes (25.6\%) improved the primary metric by more than 1\%; 167 were neutral, 61 regressed, and 10 failed correctness. A plausible mechanism alone is therefore weak evidence of success. These are clustered, sometimes repeated proposals, not independent trials, and there are no measured GPU changes.
\item Condition the prior on the optimization setting. The 70 changes across conventional library-performance tasks produced 35 gains (50\%); the remaining 250 benchmark-research and inference changes produced 47 gains (18.8\%). Removing concrete execution overhead deserves a stronger initial prior than incremental modeling research, but this difference is confounded by baseline quality and workload, not proof that systems changes intrinsically succeed more often.
\item Treat small timing gains as uncertain unless the plan includes credible controls. Five declared comment-only or behavior-preserving canaries produced 3 gains, 1 neutral result, and 1 regression, ranging from -1.17\% to +2.21\%. Thus, even crossing the 1\% threshold can reflect measurement or execution-context variation. Favor interleaved controls and fresh replication over a single favorable timing.
\item Strongly favor changes that address obvious baseline headroom over refinements of an already strong representation. Eight initial categorical learner/representation implementations all gained; the 25 subsequently listed refinements in that group produced 0 gains, 24 neutral results, and 1 regression. Before approving another regularizer, smoothing rule, or ensemble variant, ask what substantial missing signal or modeling deficiency it addresses.
\item Require a causal path to the primary metric. Eight exact-counting or likelihood-evaluation refactors in one quality-scored group were all neutral. Faster implementation does not automatically improve prediction quality, just as better accuracy need not improve throughput. Predict little primary-metric benefit unless the plan explicitly reinvests saved resources, avoids a resource failure, or changes scored outputs.
\item Favor changes to dominant work over peripheral housekeeping. Five scratch-allocation, heap-handler, accounting, or team-reuse changes were all neutral; one exhaustive-computation tiling change gained 19.35\%. A strong plan estimates the affected runtime fraction and explains why the new geometry improves it. For GPU kernels, the analogous question is whether the proposal changes dominant memory traffic, arithmetic utilization, or launch overhead.
\item Batch around compatible execution state rather than imposing general batching machinery. Four homogeneous-length, shrinking-prefix, or shared-frontier batching changes all gained, by approximately 93–237\%. Heterogeneous iteration-level refill and padding-based bucketing both regressed. This is a strong favorable signal for batching that preserves dense, uniform work, and a warning against added padding, ownership tracking, or divergent state.
\item Bulk execution and abstraction removal are promising when they eliminate substantial intermediate work. Four changes involving singleton-block specialization, a single native reduction call, a no-label numeric handoff, and dense bulk decoding all gained, by 29–64\%. Favor plans that identify exactly which framework calls, intermediate objects, or repeated traversals disappear, not merely plans promising a faster inner expression.
\item Do not equate fusion with speed. Three value/validity fusion variants produced 2 regressions and 1 neutral result; three scaler/optimizer fusion or composition variants all regressed. Across these six changes there were no gains. Fusion is high-risk when it introduces branching, callback side effects, dependencies, or expensive guards. On GPUs, register pressure, spills, and occupancy loss are additional hypotheses to examine, not measured conclusions here.
\item Removing provably redundant masks or filtering is a particularly favorable narrow specialization. Three string-processing mask/prefilter eliminations all gained, by 6.27–79.79\%. The useful signal is that an existing representation invariant makes the work unnecessary while preserving a generic fallback. Prefer such proofs over speculative attempts to accelerate work that should not be performed at all.
\item Prefer cheap admission predicates over scanning the data to discover an optimization opportunity. A no-missing-value preflight and contiguous-run detector both regressed, by 22.10\% and 69.23\%. In contrast, two known-state or dtype-based shortcuts both gained. A discovery scan needs a convincing amortization argument: the opportunity must be common and its savings must exceed detection cost.
\item Source-level simplicity is a weak predictor of generated-loop performance. Five safe gather-construction alternatives produced 2 gains, 1 neutral result, and 2 regressions. Preinitialized output storage gained 34.50\%, while a zeroed-buffer alternative regressed 15.96\% and exact-capacity scalar filling regressed 1.32\%. Favor plans explaining vectorization, bounds-check elimination, store behavior, and element width; distrust arguments based solely on fewer allocations or assignments.
\item Cache expensive invariant computation, not merely reusable objects. Both query- and candidate-norm reuse changes gained, by 7.40\% and 16.20\%; three storage, same-type-query, or capacity-admission reuse changes were neutral. The favorable pattern is expensive arithmetic reused across many evaluations. The plan should quantify reuse and account for cache maintenance, extra memory traffic, and invalidation obligations.
\item Prefetching and small distance batches are workload-dependent, not universal wins. Three explicit payload-prefetch changes produced 2 gains and 1 regression; four four-distance batching changes produced 1 gain and 3 regressions. Treat these as mixed evidence. Favor a concrete latency-hiding or load-reuse argument that addresses existing locality, bandwidth pressure, dependency chains, and ordering; apply the same caution to GPU asynchronous loads and vectorization.
\item Specialize dispatch cheaply and at the widest safe scope. Three direct-dispatch changes gained 2.51–21.08\%, whereas four guard- or instrumentation-heavy estimator shortcuts regressed 26.60–53.54\%. This supports a moderate preference for resolving types and execution modes once, then entering a simple loop. Plans that add protocol checks or state inspection to every tiny operation need an especially strong cost argument.
\item Exact scoring helps search only when paired with productive proposals and sensible work allocation. Two exact-scored random tournaments gained. Among three single-exchange schemes in the same search family, witness-compatible proposals gained, active-box screening was neutral, and generic exact-checked exchanges regressed. Favor incumbent-preserving search that cheaply filters genuinely unproductive moves; exact acceptance alone does not guarantee worthwhile progress per unit budget.
\item Optimizing a surrogate harder is a substantial warning sign. Nineteen selection refinements evaluated through a downstream learner produced only 1 gain, alongside 8 neutral results, 9 regressions, and 1 correctness failure. Two retrieval refinements emphasizing average-precision-like training losses also both regressed. Require a defensible link between the surrogate and deployed scoring, including normalization, discrete decisions, training randomness, and evaluation cutoffs.
\item Representation geometry must match the downstream learner. Five rotation or coordinate-transport variants produced 3 gains, 1 neutral result, and 1 regression. Information-preserving transformations can still help an axis-aligned learner, while more elaborate statistical corrections can hurt it. Give such changes a conditional, not universal, positive prior, and require the plan to preserve coordinate conventions and account for the learner's actual invariances.
\item Do not assume individually sensible changes compose additively. Six explicit factorial or interaction-screen proposals produced 1 gain, 2 neutral results, and 3 regressions. Favor plans that compare the common parent, each component, and their combination. Shared budgets, normalization, selection effects, or resource contention can reverse a component's benefit; GPU fusion and concurrent kernels have analogous interaction risks.
\item Generic concurrency heuristics deserve skepticism. Both explicit thread-policy experiments regressed, by 33.71\% and 38.66\%. This is limited but strongly negative evidence against choosing thread counts from intuition alone. A persuasive plan connects concurrency to operation sizes, scheduling overhead, and nested parallelism. Likewise, more GPU threads, blocks, or streams should not be presumed beneficial without a utilization and resource argument.
\item Check that the proposal can materially change scored behavior. Six policy-refinement, composition, and effect-audit changes were all neutral. This does not establish that their outputs were identical, but it makes internal model changes weak evidence of reward improvement. Favor plans that quantify branch eligibility, affected examples, nonzero mixture weights, changed decisions, and numerical visibility through rounding, clipping, or softmax.
\item Treat correctness as a separate gate, not a small performance penalty. There were 10 correctness failures among 320 proposals. These included 2 nullable/mask rewrites, 2 posterior-integration changes, 1 evaluator-loop specialization, and 1 input-identity-dependent training/transform path. Detailed safety language was insufficient. Require explicit invariants for exceptional inputs, state transitions, numerical ordering, and fallback behavior; GPU extensions include tails, alignment, synchronization, and reduction semantics.
\item Distinguish deployment recovery from a new optimization mechanism. Four explicit artifact-promotion entries were gains, but their mechanism was installing an already qualified method rather than making bookkeeping computationally faster. A restore/promote plan can deliver a real operational improvement when the wrong artifact is active. Otherwise, authentication and packaging work should receive little positive prior for improving the algorithm's intrinsic metric.
\item Retries and infrastructure repairs are not independent scientific evidence. Three explicitly retried mechanisms accounted for 8 records, all neutral. When a plan is dominated by 'resume', 'repair', or 'authenticate', require a clear statement of the executable change and its causal mechanism. Repeated submissions may be necessary operationally, but they should not increase confidence that an unchanged idea will exceed the 1\% improvement threshold.

%% file: tables/tab_lessons_results.tex
Rank five & GPT-6 Astra & all & 17 & 0.182 & 0.357 & \textbf{0.17} [0.05, 0.28] \\
Rank five & GPT-6 Astra & Open-source & 1 & 1.000 & 1.000 & 0.00 -- \\
Rank five & GPT-6 Astra & AutoResearchExam & 11 & 0.138 & 0.280 & 0.14 -- \\
Rank five & GPT-6 Astra & SOL-ExecBench & 5 & 0.114 & 0.396 & 0.28 -- \\
Rank five & GPT-6.1 Sol & all & 17 & 0.292 & 0.475 & \textbf{0.18} [0.06, 0.29] \\
Rank five & GPT-6.1 Sol & Open-source & 1 & 1.000 & 1.000 & 0.00 -- \\
Rank five & GPT-6.1 Sol & AutoResearchExam & 11 & 0.308 & 0.463 & 0.15 -- \\
Rank five & GPT-6.1 Sol & SOL-ExecBench & 5 & 0.114 & 0.396 & 0.28 -- \\
Better of two & GPT-6 Astra & all & 40 & 0.725 & 0.812 & 0.09 [$-$0.09, 0.25] \\
Better of two & GPT-6 Astra & AutoResearchExam & 23 & 0.870 & 0.848 & $-$0.02 [$-$0.13, 0.16] \\
Better of two & GPT-6 Astra & SOL-ExecBench & 17 & 0.529 & 0.765 & 0.24 -- \\
Better of two & GPT-6.1 Sol & all & 40 & 0.675 & 0.838 & \textbf{0.16} [0.10, 0.22] \\
Better of two & GPT-6.1 Sol & AutoResearchExam & 23 & 0.696 & 0.848 & \textbf{0.15} [0.05, 0.25] \\
Better of two & GPT-6.1 Sol & SOL-ExecBench & 17 & 0.647 & 0.824 & 0.18 -- \\
Score one & GPT-6 Astra & all & 8 & 0.596 & 0.641 & \textbf{0.04} [0.00, 0.09] \\
Score one & GPT-6 Astra & Open-source & 1 & 0.750 & 0.750 & 0.00 -- \\
Score one & GPT-6 Astra & AutoResearchExam & 5 & 0.529 & 0.604 & \textbf{0.07} [0.02, 0.13] \\
Score one & GPT-6 Astra & SOL-ExecBench & 2 & 0.687 & 0.679 & $-$0.01 -- \\
Score one & GPT-6.1 Sol & all & 8 & 0.577 & 0.658 & 0.08 [0.00, 0.21] \\
Score one & GPT-6.1 Sol & Open-source & 1 & 0.500 & 1.000 & 0.50 -- \\
Score one & GPT-6.1 Sol & AutoResearchExam & 5 & 0.550 & 0.572 & 0.02 [$-$0.03, 0.07] \\
Score one & GPT-6.1 Sol & SOL-ExecBench & 2 & 0.683 & 0.704 & 0.02 -- \\

%% file: tables/tab_tool_baseline.tex
Plain build and tests (no model) & 4 of 5 {\scriptsize [0.28, 0.99]} & 2 of 23 {\scriptsize [0.01, 0.28]} & 0.857 \\
GPT-6.1 Sol with tools & 3 of 5 {\scriptsize [0.15, 0.95]} & 1 of 23 {\scriptsize [0.00, 0.22]} & 0.778 \\
GPT-6.1 Sol, prompt only & 0 of 5 {\scriptsize [0.00, 0.52]} & 0 of 23 {\scriptsize [0.00, 0.15]} & 0.500 \\